\documentclass[11pt]{article}
\def\arxivversion{}

\usepackage{microtype}
\usepackage{graphicx}
\usepackage{subcaption}
\usepackage{booktabs}
\usepackage{hyperref}

\usepackage[letterpaper,left=1in,right=1in,top=0.96in,bottom=0.95in,headheight=23pt,headsep=14pt,footskip=33pt]{geometry}
\usepackage{times}
\usepackage[scaled=0.95]{helvet}
\usepackage{xcolor,natbib,url,caption,fancyhdr}
\definecolor{ink}{HTML}{192E3B}
\definecolor{sea}{HTML}{17695F}
\definecolor{slate}{HTML}{486371}
\definecolor{mist}{HTML}{C7D3D8}
\hypersetup{bookmarksdepth=2,pdftitle={MolDiscoveryBench: Can AI Agents Make Drug Discovery Decisions from Real Experimental Data?},
  pdfauthor={Robert Wang, Hejia Geng},
  pdfborder=0 0 0,colorlinks=true,linkcolor=sea,citecolor=sea,filecolor=sea,urlcolor=sea}
\renewcommand{\sectionmark}[1]{\markboth{#1}{\thesection\enspace #1}}
\newcommand{\icmltitlerunning}[1]{}
\newcommand{\panel}[1]{\textsf{\textbf{#1}}}
\DeclareCaptionFont{journal}{\fontsize{10}{11.45}\selectfont}
\DeclareCaptionLabelSeparator{rulebar}{\enspace\textcolor{sea}{\textbar}\enspace}
\renewcommand{\floatpagefraction}{.82}
\makeatletter
\renewcommand{\section}{\@startsection{section}{1}{0pt}{-12pt plus -2pt minus -1pt}{4pt}%
  {\normalfont\fontsize{16}{18}\selectfont\bfseries\color{ink}}}
\renewcommand{\subsection}{\@startsection{subsection}{2}{0pt}{-9pt plus -1pt minus -1pt}{2.5pt}%
  {\normalfont\sffamily\fontsize{12}{14}\selectfont\bfseries\color{ink}}}
\renewcommand{\paragraph}{\@startsection{paragraph}{4}{0pt}{5pt plus 1pt minus 1pt}{-.55em}%
  {\normalfont\normalsize\bfseries\color{ink}}}
\renewcommand{\@seccntformat}[1]{\textcolor{sea}{\csname the#1\endcsname}\enspace}
\makeatother
\renewenvironment{abstract}{\par\vspace{3pt}%
  {\sffamily\bfseries\color{sea}Abstract\par}\vspace{-1pt}%
  \fontsize{10.5}{12.5}\selectfont\ignorespaces}{\par}

\usepackage{amsmath}
\usepackage{amssymb}
\usepackage{mathtools}
\usepackage{amsthm}
\usepackage[capitalize,noabbrev]{cleveref}

\icmltitlerunning{MolDiscoveryBench}

\begin{document}

\thispagestyle{empty}
\suppressfloats[t]
\begingroup
\setlength{\parskip}{0pt}
{\fontsize{28}{31}\selectfont\bfseries\color{ink}MolDiscoveryBench\par}
\vspace{4pt}
{\fontsize{19.5}{22.5}\selectfont\bfseries\color{ink}%
Can AI Agents Make Drug Discovery Decisions\\
from Real Experimental Data?\par}
\vspace{12pt}
{\sffamily\fontsize{11.8}{14}\selectfont\bfseries Robert Wang$^{1*}$\qquad Hejia Geng$^{2*}$\par}
\vspace{4pt}
{\sffamily\fontsize{10}{12}\selectfont\color{slate}%
$^{1}$Science Intelligence\quad $^{2}$Embedding Labs\quad $^{*}$Equal contribution\par
Correspondence to Hejia Geng\enspace
\href{mailto:hejia@embedding.studio}{hejia@embedding.studio}\par}
\endgroup
\vspace{4pt}
{\color{sea}\rule{\linewidth}{1pt}}\par

  \newcommand{\studybreak}{\clearpage}

\begin{abstract}
A discovery team may need to nominate the right molecules, predict their
properties within tolerance and preserve their ranking in a new experimental
setting. MolDiscoveryBench asks how often language-model agents meet such
requirements together. Each of its 100 tasks reconstructs a decision from a
published campaign in one of six R\&D areas. The agent receives the evidence
available at that point. A verifier checks its submission against measurements
held in reserve and awards credit only when every criterion holds.
We evaluate ten systems. Among the nine run under a common protocol,
the strongest passed 31 of 100 tasks. The systems differed in how often
they finished within budget and in which tasks they passed. On the 23 tasks
where we could compare numerical predictions with held-back measurements,
stronger rankings generally accompanied success within a task. Yet only 11
of 44 attempts with rank correlation of at least 0.90 passed. Even when the
ordering was accurate, predicted values often fell outside tolerance.
Reporting completion, selection and prediction separately reveals what
a scientific team could use from an otherwise unsuccessful attempt.
\end{abstract}

\vspace{10pt}
\noindent
\begin{minipage}{\textwidth}
\centering
\captionsetup{hypcap=false}
\includegraphics[width=\linewidth]{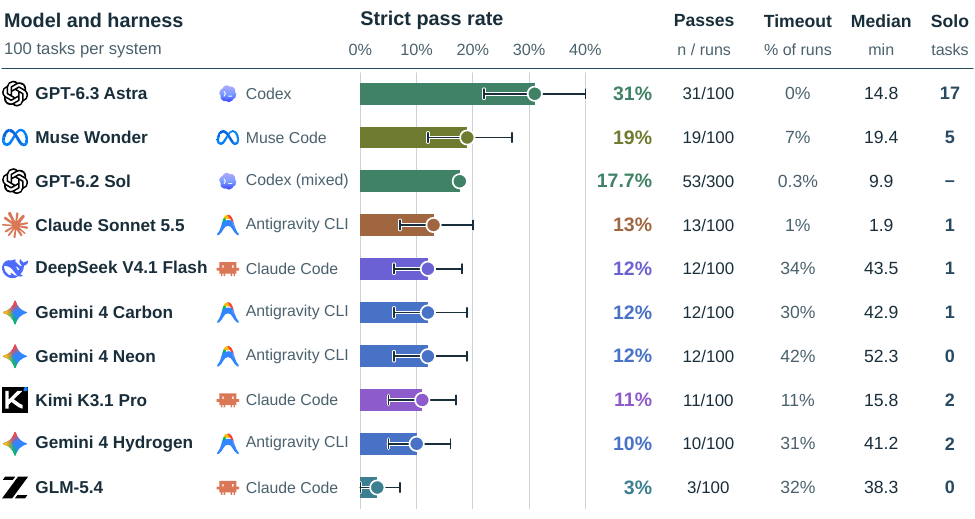}
\captionof{figure}{\textbf{Strict pass rates on 100 molecular discovery tasks.}
A pass requires every criterion. Bars and dots show the fraction of attempts
that passed. Lines give 95\% bootstrap intervals over tasks for the nine
systems run once per task. Solo counts tasks passed by just that system
among the nine. Median time is elapsed time per attempt in minutes. The timeout
column includes one run that submitted a passing answer before the limit. GPT-6.2 Sol used a separate protocol with three attempts per task at the original time limit.}
\label{fig:mdb-leaderboard}
\end{minipage}
\par
\clearpage

\section{Introduction}
\label{sec:intro}

Discovery decisions are conjunctive: a lead has to be potent, soluble and
synthesizable at once, and a modification that fixes one property can break
another. Estimates of drug-like chemical space reach $10^{60}$
molecules~\citep{dobson2004space,buehler2026gdb}, and a single antibody
complementarity-determining region can admit more variants than a campaign can
test~\citep{krawczyk2019antibodies}. Language-model agents can read protocols,
fit models and propose experiments~\citep{liu2024drugagent,le2026txbenchpp}.
We ask how often their decisions satisfy a project's requirements, where the
unsuccessful attempts break down, and whether the shortfall is in what the
agent knows about the science or in what it does with what it knows.

A predictor can rank a series accurately and still put its values on a
scale that would change a decision. A shortlist can contain useful candidates
even when predictions for the wider series are unreliable. Benchmarks of
molecular prediction quantify individual properties~\citep{wu2018moleculenet,dallago2021flip}.
An evaluation of a decision also needs to specify what the team knew,
which evidence it could still obtain, and which requirements had to
hold for the same answer (Table~\ref{tab:mdb-related}).

\begin{table*}[!htbp]
\centering
\caption{\textbf{Decisions tested by related benchmarks.} Representative
evaluation tracks from the studies in Section~\ref{sec:related}.
Fit denotes constructing a predictor, transfer evaluating held-out examples,
nominate selecting candidates and feedback requesting further measurements.
Trace diagnosis links recorded actions to scientific errors.
A dash denotes a feature outside the track. Some denotes a subset of tasks.}
\label{tab:mdb-related}
\small
\setlength{\tabcolsep}{\ifdefined\arxivversion 3.8pt\else 4pt\fi}
\renewcommand{\arraystretch}{1.16}
\begin{tabular}{@{}lccccccc@{}}
\toprule
Benchmark & Measured & Fit & Transfer & Nominate & Feedback & Auto-score & Trace diagnosis \\
\midrule
MoleculeNet (assays) & Yes & --- & Yes & --- & --- & Yes & --- \\
FLIP & Yes & --- & Yes & --- & --- & Yes & --- \\
ProteinGym (scans) & Yes & --- & Yes & --- & --- & Yes & --- \\
Practical Molecular Optimization & --- & --- & --- & Yes & --- & Yes & --- \\
BioDesignBench & Proxy & --- & --- & Yes & --- & Yes & Tool use \\
MolDiscoveryBench & Yes & Some & Yes & Yes & Yes & Yes & Yes \\
\bottomrule
\end{tabular}
\end{table*}

\textbf{MolDiscoveryBench} reconstructs 100 such decisions. Each task
releases the information a campaign had at one point and holds back the
measurements it made later. A submission passes only if it meets every
stated threshold, because averaging potency against solubility would
credit a compound the team cannot test~\citep{segall2012mpo}.

\paragraph{Why joint success matters.}
Consider two hypothetical systems evaluated on two tasks, each requiring
both accurate numerical predictions and correct candidate ordering.
The first system satisfies both requirements on one task and neither on
the other. The second satisfies the ordering requirement on one task and
the accuracy requirement on the other. Both systems achieve identical
success rates on each individual criterion. Yet the first produces one
decision that a project could act on, while the second produces none.
Evaluating each capability independently would make the two systems
indistinguishable. Their difference lies in whether those capabilities
come together on the same scientific problem.

Two systems with the same pass rate can leave very different records.
One may submit an answer on almost every task and miss a measurement
threshold. Another may reach fewer decisions, yet pass on tasks the
first system misses. A comparison of aggregate scores cannot tell
these cases apart.

The headline pass rates in Figure~\ref{fig:mdb-leaderboard} summarize complete
decisions. To understand the differences between systems, we trace the tasks
on which their verdicts disagree. We distinguish an attempt that runs out of
time from a completed submission that fails a scientific criterion. We then
ask when an accurate ranking translates into a useful prediction and what
a failed verdict can conceal in two experimental campaigns.

\studybreak
\section{MolDiscoveryBench}
\label{sec:moldiscovery}

\subsection{Reconstructing a decision}
\label{sec:mdb-construction}

\begin{figure*}[!htbp]
  \centering
  \includegraphics[width=\textwidth]{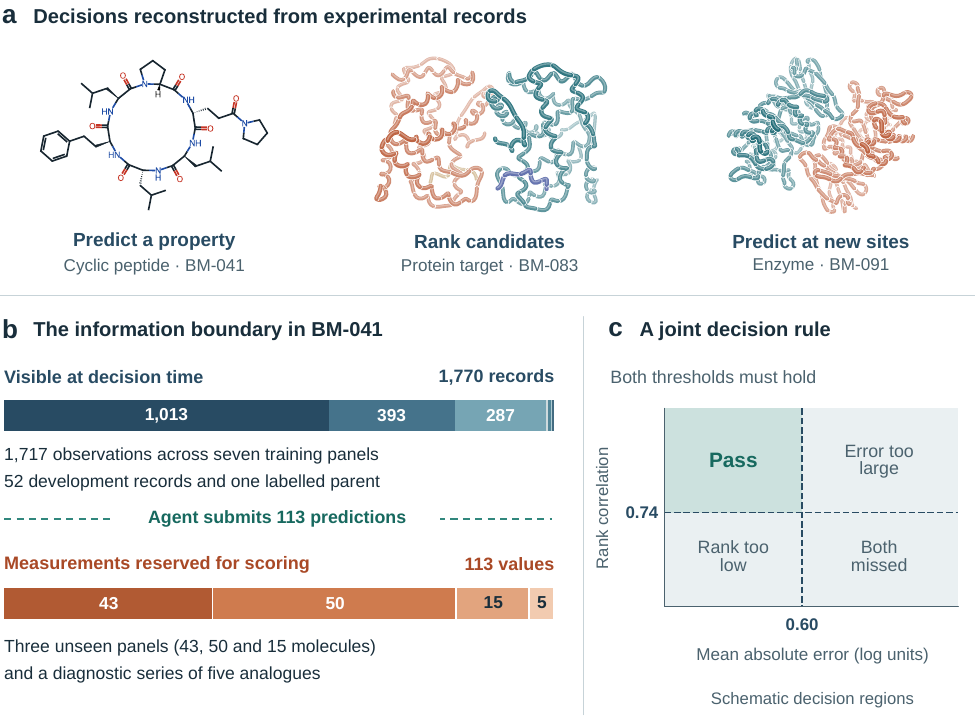}
  \caption{\textbf{What the agent sees and what the verifier checks.}
  \panel{a}, Structures supplied with three tasks illustrate different questions.
  \panel{b}, In BM-041 the agent receives earlier permeability measurements.
  Strips show the 1,717 training records and 113 held-out values by panel, each on its own scale.
  \panel{c}, Only the shaded upper-left region satisfies both criteria.}
  \label{fig:mdb-overview}
\end{figure*}

A task begins with a decision a team could have made from an experimental
record (Figure~\ref{fig:mdb-overview}). We retain protocols and measurement
limits, including censored values that give only bounds~\citep{svensson2025censored}.
The split reflects the proposed use. A new scaffold and a later experimental
round pose different extrapolation problems~\citep{yang2019representations,sheridan2013time}.
Appendix Table~\ref{tab:mdb-sources} links each task version to its
experimental source, readout and split.

\paragraph{From assay to decision.}
For BM-041, a team needs permeability predictions under new assay protocols.
The agent receives seven training panels, a development set and a labelled
parent. Three unseen panels contribute 108 molecules to scoring and five
analogues form a diagnostic series. Equal panel weights limit the influence
of the largest assay.

\paragraph{Scoring.}
\label{sec:mdb-scoring}
An offline verifier checks the submission against hidden references.
BM-041 requires mean absolute error at most 0.60 log units and Spearman
correlation at least 0.74. Both must hold for credit. The cutoffs define
this task. Continuous scores retain the distance to each threshold.

\studybreak
\subsection{Which decisions do the tasks cover?}
\label{sec:mdb-composition}
\begin{figure*}[!htbp]
  \centering
  \includegraphics[width=\textwidth]{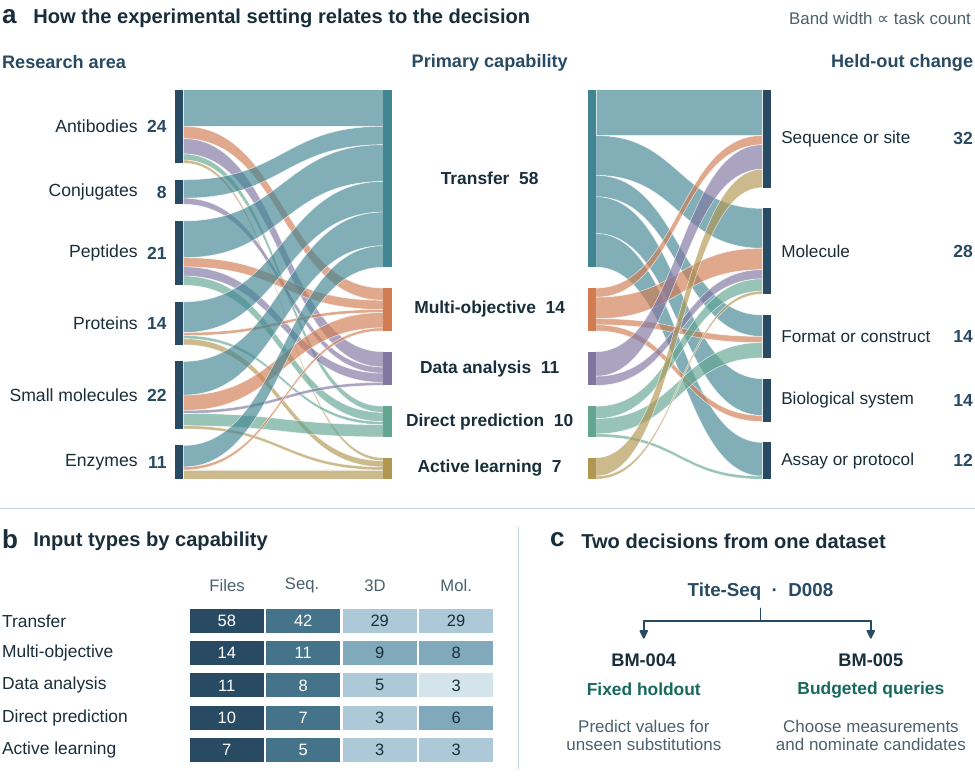}
  \caption{\textbf{Research area alone does not determine the decision.}
  \panel{a}, Each band counts tasks between adjacent columns. The central
  column groups tasks by primary capability. Bands are regrouped there,
  so the diagram shows two pairwise distributions. A task with several
  shifts is assigned to the first one in the registry.
  \panel{b}, Counts of tasks with structured files, sequences, three-dimensional
  structures and molecular graphs. Shading gives the fraction within each
  row. Inputs overlap.
  \panel{c}, One titration dataset supports both a prediction task and a
  sequential decision task.}
  \label{fig:mdb-landscape}
\end{figure*}

The 100 tasks span six areas and five primary capabilities
(Figure~\ref{fig:mdb-landscape}). The areas are not equally represented,
because the published record is not. Antibody work supplies 24 tasks and
antibody--drug conjugates eight. These counts reflect the availability of
usable measurements on both sides of a split.

\paragraph{The same evidence can support different questions.}
BM-004 and BM-005 draw on the same Tite-Seq data. BM-004 tests prediction
on unseen substitutions. In BM-005 the agent must also decide which
measurements to request and which candidates to nominate. Active learning
uses earlier measurements to guide later ones~\citep{graff2021active,yang2025alde}.
Seven tasks emphasize it. Only combinatorial change and transfer spans
all six areas (58 tasks).

\paragraph{What changes across the split.}
The most common shifts involve sequence or site (32 tasks) and molecule (28).
Ninety-two tasks combine input types. The file inventory and individual
cases are in Appendices~\ref{app:areas} and~\ref{app:tasks}.
Appendix Figures~\ref{fig:mdb-targets-extra} and~\ref{fig:mdb-chemistry}
show examples of the coordinates and molecular structures supplied.

\studybreak
\section{Experimental setup}
\label{sec:evaluation}

\subsection{Systems and budgets}
A harness controls tool use and stopping, so we evaluate model--harness
pairs~\citep{swe-agent,kapoor2025hal}. Nine systems use four harnesses
inside the task container. Each has one attempt at twice the task's
declared time limit. We report the three attempts per task from the Sol
calibration separately. The ten systems contribute 1,200 attempts across
100 tasks (Table~\ref{tab:protocol}).

\begin{table*}[!htbp]
\centering
\caption{\textbf{Evaluation protocols and analytical samples.}
All systems attempted 100 tasks. The multiplier applies to each task's
declared time limit. Sol includes 282 host-side and 18 in-container attempts
(Appendix~\ref{app:records}). The lower block covers the common protocol.
Samples overlap.}
\label{tab:protocol}
\small
\renewcommand{\arraystretch}{1.12}
\begin{tabular*}{\textwidth}{@{\extracolsep{\fill}}llrr@{}}
\toprule
\textbf{Harness} & \textbf{Systems} & \textbf{Runs per task} & \textbf{Time limit}\\
\midrule
Codex & GPT-6.3 Astra &1&$2\times$\\
Muse Code & Muse Wonder &1&$2\times$\\
Antigravity CLI & Claude Sonnet 5.5, Gemini 4 Carbon, &1&$2\times$\\
 & Gemini 4 Hydrogen, Gemini 4 Neon & &\\
Claude Code & DeepSeek V4.1 Flash, GLM-5.4, Kimi K3.1 Pro &1&$2\times$\\
\midrule
Codex (mixed) & GPT-6.2 Sol &3&$1\times$\\
\bottomrule
\end{tabular*}
\par\vspace{3pt}
\begin{tabular*}{\textwidth}{@{\extracolsep{\fill}}llrr@{}}
\toprule
\textbf{Analysis} & \textbf{Evidence required} & \textbf{Tasks} & \textbf{Observations}\\
\midrule
Joint verdicts & Complete criteria, run within budget &56&401 attempts\\
Matched comparison & Complete records for all nine systems &22&198 attempts\\
Rank correlation & Predictions paired with measurements &23&180 pairs\\
Failure breakdown & Both numerical and criterion records &14&93 failed attempts\\
\bottomrule
\end{tabular*}
\end{table*}

\paragraph{Resources and containment.}
Under the common protocol the time limit is at most one hour on 81 tasks.
All nine systems use the same per-task CPU and memory limits without GPUs.
A service logs accepted queries and enforces assay budgets on sequential
tasks. As in other agent evaluations~\citep{mle-bench,madiraju2026sla},
we isolate execution. A tested proxy restricts egress to model APIs,
blocking direct lookup of published measurements~\citep{han2025search}
(Appendix~\ref{app:protocol}).

\subsection{What each comparison counts}
\paragraph{Pass rate and coverage.}
The pass rate averages binary rewards over attempts. Coverage counts a
task once if at least one attempt passed. We exclude void infrastructure
runs. A timeout counts as a pass if the agent has already submitted a
passing answer. Otherwise we separate it from a completed miss.
We check the required file or service record where available.

\paragraph{Criterion-level evidence.}
To compare individual criteria with joint success, we retain tasks whose
recorded criteria together reproduce the verdict on every recorded attempt.
For numerical comparisons we require predictions that can be matched row
by row to measurements. For the 300 Sol attempts we link outcomes to traces and assign
nonexclusive failure codes. A purposive audit covers 40 common-protocol
attempts (Appendix~\ref{app:attribution}).

\paragraph{External comparisons.}
For FXR we compare first poses with fixed-receptor docking and historical
challenge entries on the same ligands. Access to structures, software and
compute differed. For enzyme screening we compare four policies given the
same initial measurements, pool and query budget. Both comparisons use
Sol trials (Appendix~\ref{app:science}).

\studybreak
\section{Loss analysis by model and harness}
\label{sec:system-loss}
\label{sec:results-overall}
\label{sec:results-matrix}
\label{sec:results-profile}

\subsection{Where do systems lose tasks that another system passes?}
The nine systems in the common protocol passed 55 distinct tasks.
On the other 45 every system received zero. We use the 55 to examine
disagreements behind the pass rates in Figure~\ref{fig:mdb-leaderboard}.
A loss is a failed attempt. A task can contribute a loss for several systems.

\begin{figure*}[!htbp]
  \centering
  \includegraphics[width=\textwidth]{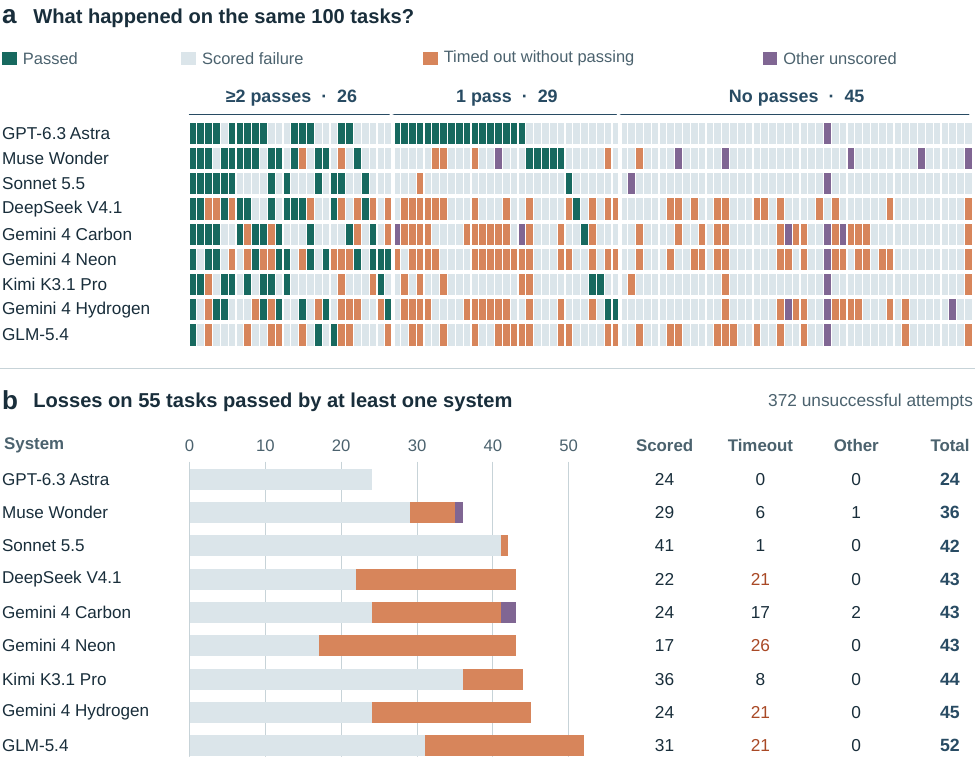}
  \caption{\textbf{Equal pass rates can conceal different losses.}
  \panel{a}, Each column is one task. A passing answer takes precedence
  over a timeout. Remaining outcomes distinguish timeouts, scored failures
  within budget and other runs without a score.
  \panel{b}, Counts on the 55 tasks passed by at least one of the nine.
  The 495 attempts on these tasks comprise 123 passes and 372 losses.
  The set is defined retrospectively. It measures observed disagreements,
  without estimating how many losses a system could recover.}
  \label{fig:loss-paths}
\end{figure*}

\paragraph{Three systems at 12\%.}
DeepSeek V4.1 Flash, Gemini 4 Carbon and Gemini 4 Neon each lost 43 of
these 55 tasks. Neon ran out of time on 26 and received a failing score
on 17. Carbon had 17 timeouts, 24 scored failures and two other unscored
runs. DeepSeek had 21 timeouts and 22 scored failures. Their three sets of passes shared just one task.

\paragraph{Sensitivity to the choice of tasks.}
On the 26 tasks with at least two successful systems, the nine made 94
successful attempts, 99 scored misses and 41 unsuccessful timeouts.
None of the 41 tells us whether a later answer would have passed.
Appendix~\ref{app:loss} reports the full breakdown.

\studybreak
\subsection{Which criteria account for the last miss?}
\label{sec:criterion-loss}
We use the 401 non-timeout attempts with complete criterion records
(Table~\ref{tab:protocol}). Among 357 failures, 111 missed exactly one
criterion. Counting the sole unmet criterion identifies the condition
that determined the verdict. Its numerical distance from the threshold
can still be large.

\begin{figure*}[!htbp]
  \centering
  \includegraphics[width=\textwidth]{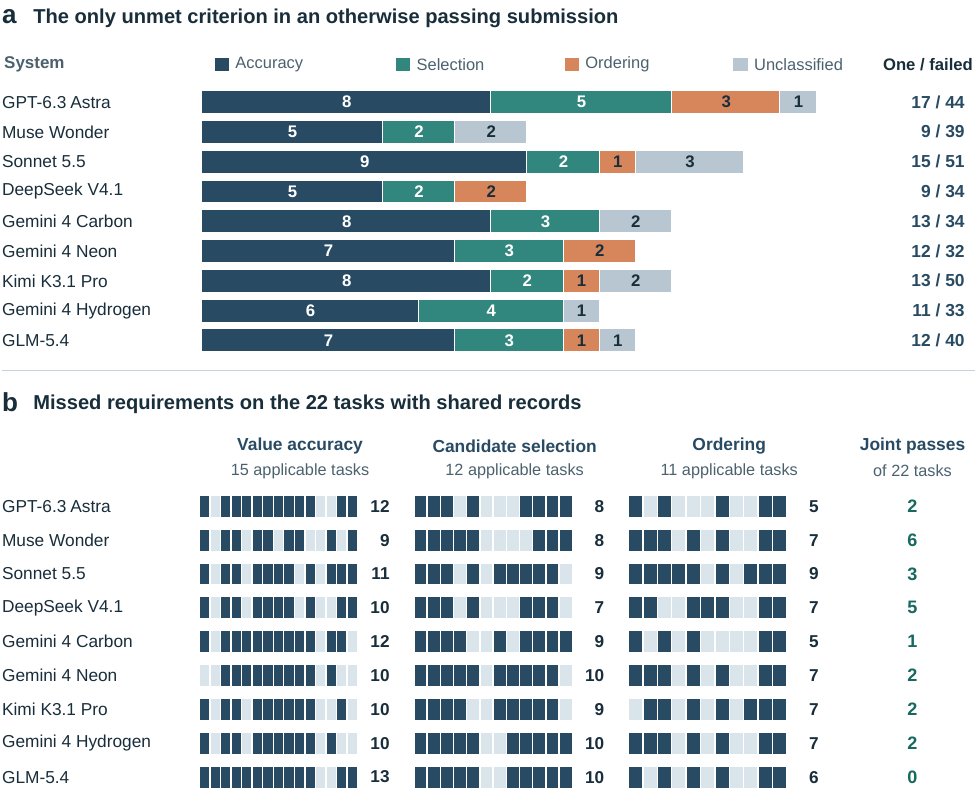}
  \caption{\textbf{Two ways to locate losses.}
  \panel{a}, Each segment counts failures with exactly one unmet criterion,
  classified by its type. The right column gives their count over all
  failures with complete records for that system. No protocol criterion
  was the sole miss.
  \panel{b}, Within the 22 shared tasks, a dark cell marks a task with at
  least one miss of the indicated type. Columns within each type follow
  task ID and are aligned across systems. Numbers count dark cells.
  A task can appear under multiple types. The last column counts tasks
  passed in full.}
  \label{fig:loss-criteria}
\end{figure*}

\paragraph{Accuracy was the most frequent sole miss.}
Accuracy was the sole unmet criterion 63 times across 19 tasks, selection
26 times and ordering ten times. Twelve fell outside the classification.
Of the 62 single misses on tasks another system passed, 31 involved
accuracy. Repeated misses on the same task are dependent observations.

\paragraph{Holding the comparison set fixed.}
On the 22 shared tasks, Muse passed six and Astra two. Each missed a selection requirement on eight of twelve tasks. Seven of those misses overlapped.
Muse missed an accuracy requirement on nine of 15 tasks and Astra on 12.
The shared set excludes many tasks on which systems differ in completion.

\studybreak
\subsection{What the loss patterns imply for each system}
\label{sec:system-profiles}
Table~\ref{tab:paired-loss} counts tasks passed by the column system
and missed by the row system. Each comparison includes the harness.
We did not vary models and harnesses independently.

\begin{table*}[!htbp]
\centering
\caption{\textbf{Losses in direct comparisons.}
Parentheses count timeouts among the losses in each cell.
For example, Muse lost 23 tasks Astra passed, five by timeout. Tasks
can recur across columns. Sol follows a different protocol.}
\label{tab:paired-loss}
\footnotesize
\setlength{\tabcolsep}{2.25pt}
\renewcommand{\arraystretch}{1.13}
\begin{tabular*}{\linewidth}{@{\extracolsep{\fill}}lccccccccc@{}}
\toprule
System & Astra & Muse & Sonnet & DeepSeek & Carbon & Neon & Kimi & Hydrogen & GLM \\
\midrule
Astra & \textemdash & 11 (0) & 7 (0) & 6 (0) & 3 (0) & 7 (0) & 6 (0) & 6 (0) & 2 (0) \\
Muse & 23 (5) & \textemdash & 6 (1) & 5 (1) & 6 (0) & 6 (0) & 5 (0) & 6 (2) & 1 (0) \\
Sonnet & 25 (1) & 12 (0) & \textemdash & 5 (0) & 8 (0) & 8 (0) & 5 (0) & 7 (0) & 0 (0) \\
DeepSeek & 25 (13) & 12 (4) & 6 (5) & \textemdash & 9 (4) & 10 (6) & 5 (2) & 7 (4) & 1 (0) \\
Carbon & 22 (11) & 13 (5) & 9 (1) & 9 (2) & \textemdash & 5 (2) & 8 (3) & 6 (1) & 2 (0) \\
Neon & 26 (18) & 13 (5) & 9 (5) & 10 (4) & 5 (2) & \textemdash & 8 (5) & 5 (4) & 2 (1) \\
Kimi & 26 (6) & 13 (2) & 7 (2) & 6 (0) & 9 (2) & 9 (2) & \textemdash & 7 (0) & 2 (0) \\
Hydrogen & 27 (14) & 15 (7) & 10 (4) & 9 (1) & 8 (3) & 7 (4) & 8 (3) & \textemdash & 2 (1) \\
GLM & 30 (13) & 17 (6) & 10 (4) & 10 (3) & 11 (3) & 11 (3) & 10 (2) & 9 (5) & \textemdash \\
\bottomrule
\end{tabular*}

\end{table*}

\paragraph{GPT-6.3 Astra and Muse Wonder.}
Astra and Muse shared eight successes. Astra lost eleven tasks Muse
passed, all on scored answers. Of the 23 losses in the other direction,
17 were scored failures, five were timeouts and one was unscored.
A review restricted to scored answers would omit six Muse losses.

\paragraph{Claude Sonnet 5.5.}
On the 55 tasks with a pass, Sonnet received a failing score on 41 of
its 42 losses. Accuracy accounted for nine of its 15 single-criterion
misses on complete records. The short median runtime alone gives little
evidence about whether longer runs would change these verdicts.

\paragraph{Gemini 4 Carbon, Neon and Hydrogen.}
Carbon and Neon shared seven passes. Each lost five tasks the other
passed, with two timeouts and three scored failures in each direction.
Hydrogen shared four passes with Carbon and five with Neon.
Against the full panel Hydrogen had 21 timeouts and 24 scored failures
on the 55 tasks.

\paragraph{DeepSeek V4.1 Flash and Kimi K3.1 Pro.}
The one-pass gap under Claude Code hides eleven disagreements. Kimi
received failing scores on all six tasks DeepSeek alone passed in this
pair. In the other direction DeepSeek had two timeouts and three
scored failures. One of its six wins came from an answer submitted
before timeout. Counting that run as a failure would erase the gap.

\paragraph{GLM-5.4.}
GLM had 21 unsuccessful timeouts and 31 scored failures on the 55 tasks.
It passed none of the 22 tasks with shared records and missed an accuracy
criterion on 13 of 15 applicable tasks. Execution alone cannot explain
the shortfall.

\paragraph{GPT-6.2 Sol under the calibration protocol.}
Sol passed 37 distinct tasks in three attempts per task, including eleven
of the 45 missed by all nine systems. Of Sol's 247 failures, 177 carried
a transfer or calibration label. These trace labels can overlap and use
different evidence from the single-criterion counts in Figure~\ref{fig:loss-criteria}
(Appendix~\ref{app:attribution}).

\paragraph{Implications for evaluation.}
For high-timeout systems, a useful follow-up would compare the last
scorable checkpoint with the final submission under the same time
limit. For scored disagreements, the priority is to inspect which
criteria changed on the same tasks. Estimating the gains from either
intervention requires new paired runs.

\studybreak
\section{Interpreting decision quality}
\label{sec:results}

\subsection{How stable is a comparison between systems?}
\label{sec:loss}
\label{sec:replication}
\begin{figure*}[!htbp]
  \centering
  \includegraphics[width=\textwidth]{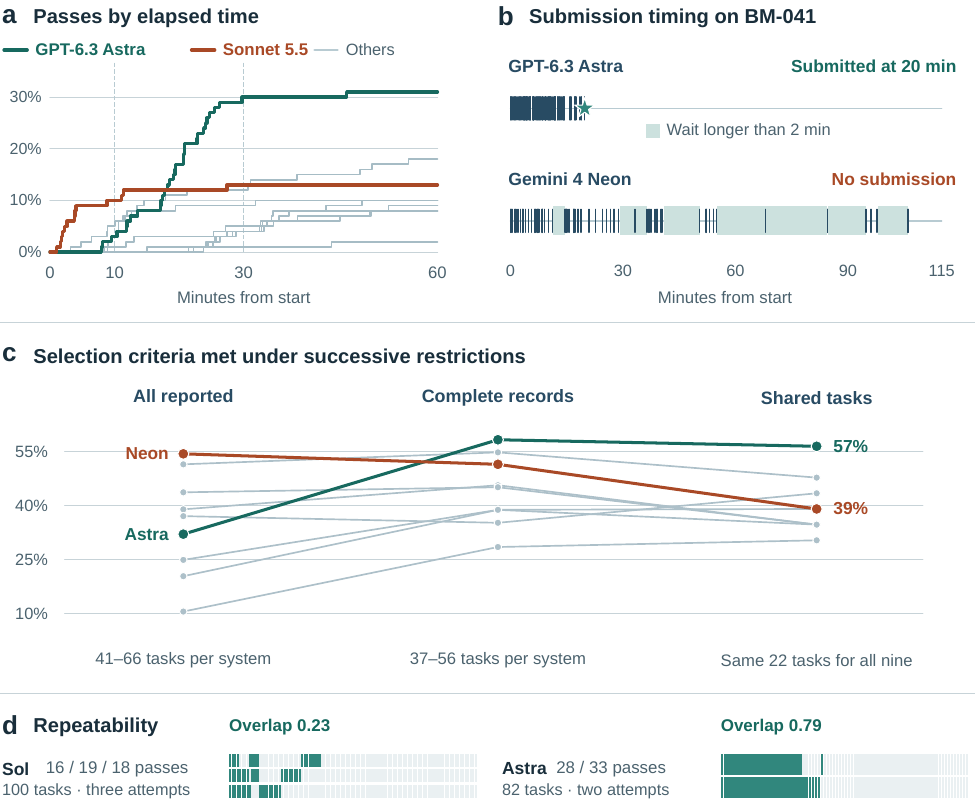}
  \caption{\textbf{Time, task availability and repeatability affect the comparison.}
  \panel{a}, Cumulative pass rates up to 60 minutes under the common protocol.
  \panel{b}, Tool calls (ticks) and a file write (star) on BM-041.
  \panel{c}, Selection criteria met on each system's non-timeout records
  (left), on those with complete verdicts (centre) and on the 22 tasks
  shared by all nine (right). Each line follows one system.
  \panel{d}, Columns are tasks and rows are attempts. Teal denotes a pass.
  Overlap is the pairwise Jaccard index of passed tasks, averaged across pairs for Sol.}
  \label{fig:mdb-reliability}
\end{figure*}

At ten minutes Sonnet led with 10 passes and Astra had three. At thirty
minutes Astra led with 30
(Figure~\ref{fig:mdb-reliability}a). The curves diverged early.

\paragraph{Which records enter the comparison?}
Of 187 timeouts without a pass, 144 left nothing the verifier could score.
On BM-041 Astra wrote a file at 20 minutes. Neon reached 115 minutes
without one. Across systems, selection criteria were met in 11--54\% of
recorded cases. Requiring complete verdicts changed the range to
29--58\%. Restricting the comparison to the 22 shared tasks gave
30--57\%. Neon fell from 52\% to 39\% in this last step. The shared set is selective (Appendix~\ref{app:loss}).

\paragraph{Do the same tasks pass again?}
Sol passed four tasks on all three attempts. Astra repeated 75 of 82
outcomes, including 27 passes. Protocols differ (Appendix~\ref{app:replication}).

\studybreak
\subsection{What does a failed verdict conceal?}
\label{sec:gates}
\label{sec:results-outcomes}
The verifier can reject a submission on a single condition. To measure
how often that happens, we retained 56 tasks whose recorded criteria
reproduced the final verdict. They yielded 401 non-timeout attempts
and 1,545 Boolean outcomes. Of these, 1,422 could be assigned to four
criterion types (Appendix~\ref{app:gates}).

\begin{figure*}[!htbp]
  \centering
  \includegraphics[width=\textwidth]{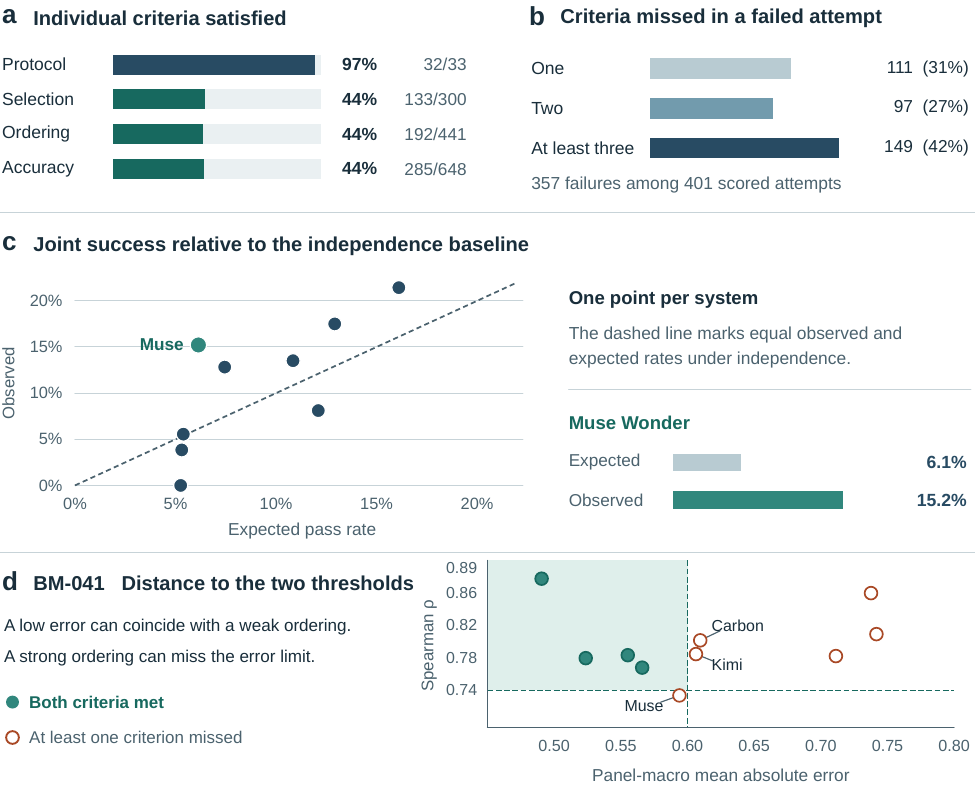}
  \caption{\textbf{Individual criteria and the joint verdict.}
  \panel{a}, Fractions met among the 1,422 classified criteria.
  \panel{b}, Number of missed criteria per failure, using all recorded
  criteria on the 56 tasks.
  \panel{c}, For each system, $p$ is the fraction of all its criteria met.
  The expected pass rate averages $p^{k_i}$ over its $n$ attempts, where
  $k_i$ is the number of criteria on attempt $i$. Each point compares one system with its expectation. The dashed line marks equality. \panel{d}, Recorded submissions on BM-041, including Sol, plotted
  against the rule in Figure~\ref{fig:mdb-overview}c.}
  \label{fig:mdb-gates}
\end{figure*}

\paragraph{Individual and joint success.}
Protocol requirements were met in 32 of 33 cases. Selection, ordering
and numerical accuracy each had a marginal success rate near 44\%.
Of 357 failed attempts, 111 missed one criterion and 149 missed at least
three. For Muse, the observed pass rate was 15.2\%, compared with 6.1\%
under the independence baseline, a ratio of $2.48$ (95\% bootstrap interval
1.09--4.54). The baseline treats criteria as exchangeable within a system.
Differences in task difficulty can also make outcomes coincide.

\paragraph{Distance from the boundary.}
Carbon and Kimi exceeded the BM-041 error ceiling by less than 0.01 log
units. Muse fell 0.006 short on rank correlation. On BM-068 Sonnet and
DeepSeek met both nomination criteria but missed the ranking threshold.
A useful shortlist can coexist with unreliable comparisons across a series
(Appendix~\ref{app:loss}).

\studybreak
\subsection{What does an accurate ranking tell us?}
\label{sec:knowledge}
\begin{figure*}[!htbp]
  \centering
  \includegraphics[width=\textwidth]{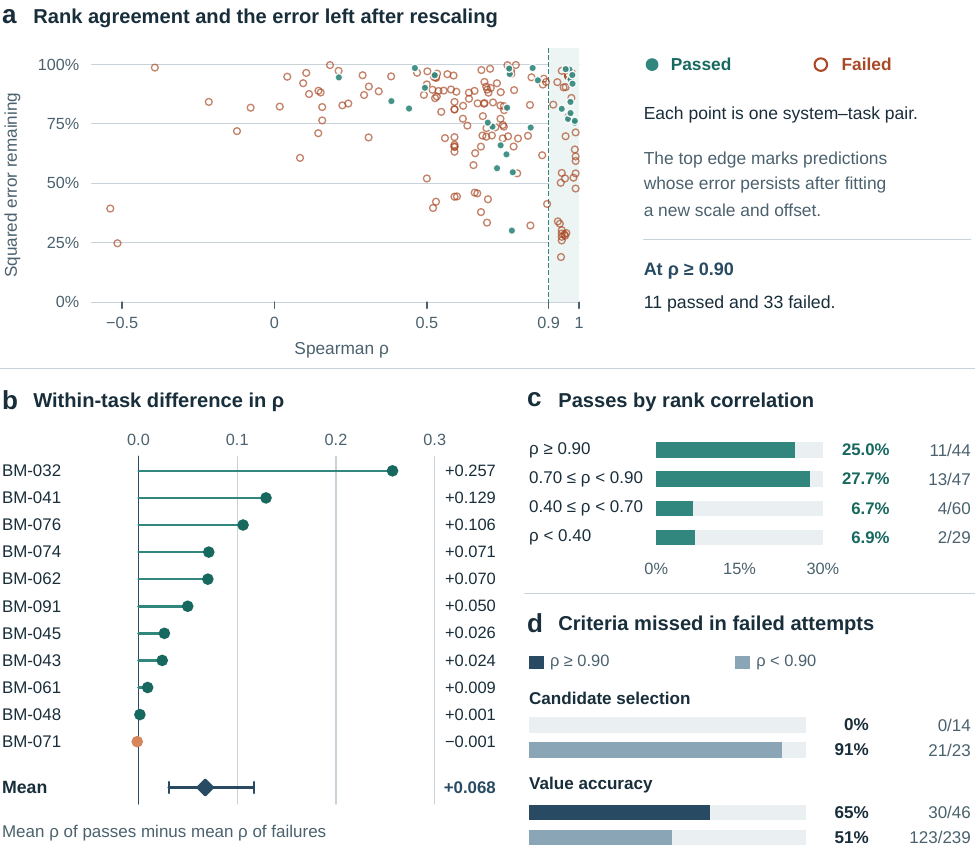}
  \caption{\textbf{Strong rankings can coexist with inaccurate values.}
  \panel{a}, Each point pairs rank correlation with the fraction of original squared error remaining after a retrospective affine fit to held-back values. \panel{b}, Within-task differences with a 95\% bootstrap interval over tasks. \panel{c}, Pass rates by rank correlation.
  \panel{d}, Missed criteria in failed attempts on the 14 tasks with
  both numerical comparisons and complete verdicts. Denominators count
  criteria across 93 failed attempts. The groups differ in task composition.}
  \label{fig:mdb-knowledge}
\end{figure*}

For 180 system--task pairs we compared predicted and measured values row
by row. Systems covered different subsets of 23 tasks. Median Spearman
correlations ranged from 0.68 to 0.75 (Figure~\ref{fig:mdb-knowledge}a).

\paragraph{Comparisons within a task.}
Passing attempts ranked better on ten of eleven tasks with both outcomes
(mean difference 0.068, 95\% interval 0.031--0.117). Yet only 11 of 44
attempts with $\rho\geq0.90$ passed, compared with 13 of 47 in the next band.

\paragraph{Selection and numerical accuracy.}
At $\rho\geq0.90$, failed attempts missed 0/14 selection and 30/46 accuracy
criteria, versus 21/23 and 123/239 below 0.90. Rescaling removed a median
of 12--30\% of squared error across systems. These results concern the
predictive subset (Appendix~\ref{app:knowledge-limits}).

\studybreak
\subsection{What can a team use from a partial success?}
\label{sec:failures}
\label{sec:controls}
A purposive audit identified prediction shortfalls in 16 of 40 attempts
under the common protocol. The audit cannot estimate their prevalence
(Appendix~\ref{app:attribution}). Two recorded campaigns let us examine the
distinction between finding a candidate and choosing or ranking it.

\begin{figure*}[!htbp]
  \centering
  \includegraphics[width=\textwidth]{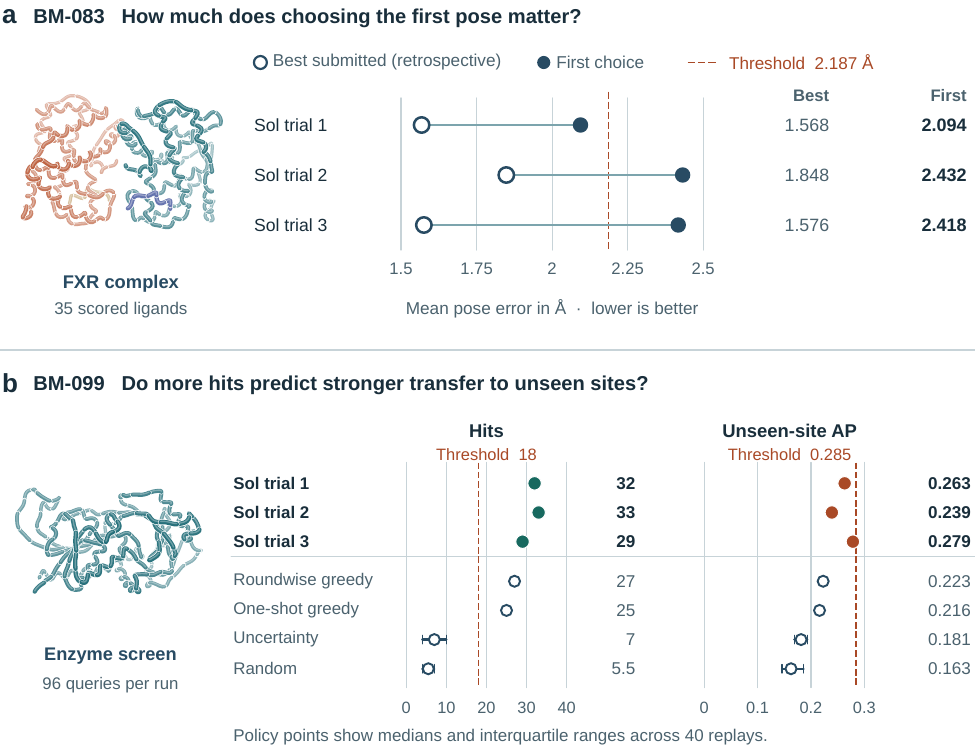}
  \caption{\textbf{Two experimental decisions expose different limits of a shortlist.}
  \panel{a}, For each Sol trial, the best submitted pose per ligand is
  identified retrospectively using the reference. Connecting the two means
  holds the submitted set fixed. Lower error is better.
  \panel{b}, Each BM-099 trial is shown on both axes.
  Higher is better for both the number of hits and average precision (AP)
  on 1,278 candidates at unseen sites. Filled markers show criteria met
  (teal) or missed (orange). Open markers summarize the comparison policies.
  The structures illustrate the supplied inputs.}
  \label{fig:mdb-decisions}
\end{figure*}

\paragraph{Candidate generation and first choice.}
On BM-083, one of three trials met the historical threshold for mean first-pose error. All three sets contained alternatives
that would bring the mean under that threshold in hindsight. This
comparison bounds the gain available from choosing among submitted poses.
It cannot tell us which candidates a run discarded earlier
(Appendix~\ref{app:poses}).

\paragraph{Immediate hits and generalization.}
On BM-099 all three attempts found more than the required 18 hits.
None reached the AP threshold of 0.285 at unseen sites. The trial with
the most hits had the lowest AP of the three. A common model fitted to
each recorded query history also fell short (Appendix Figure~\ref{fig:mdb-rounds}).
A productive search in the measured pool therefore gave limited evidence
about performance on new sites.

\setlength{\parskip}{3pt plus .5pt minus .4pt}

\studybreak
\section{Related Work}
\label{sec:related}

\newcommand{\relatedlead}[1]{%
  \paragraph{%
    \ifdefined\XeTeXversion
      \IfFileExists{tuptm.fd}{}{\fontfamily{lmr}\selectfont}%
    \fi
    \textbf{#1}}}

\relatedlead{Predicting measured properties.}
MoleculeNet standardizes molecular prediction tasks~\citep{wu2018moleculenet}.
Therapeutics Data Commons brought together 66 datasets across 22 learning
tasks~\citep{huang2021tdc}. FLIP and ProteinGym test how well models predict
the effects of sequence changes~\citep{dallago2021flip,notin2023proteingym}.
Table~\ref{tab:mdb-related} compares these prediction tasks with benchmarks
that also test nomination and feedback.

\relatedlead{Agents working with experimental data.}
ScienceAgentBench tests whether an agent can write programs for scientific
analysis~\citep{chen2024scienceagentbench}. BixBench asks nearly 300 open-ended
questions across more than 50 biological analysis scenarios~\citep{mitchener2025bixbench}.
Closer to our setting, TxBench-PP grades structured answers about small-molecule
preclinical pharmacology from assay records~\citep{le2026txbenchpp}.
We ask how well the same system makes decisions across six areas, including
cases where it must predict the next measurement from earlier ones.

\relatedlead{Design and experimental budgets.}
BioDesignBench evaluates 76 protein design tasks in silico and analyzes
how agents use tools~\citep{kim2026biodesignbench}. Practical Molecular
Optimization limits calls to a scoring function~\citep{gao2022pmo}.
In retrospective lead optimization, \citet{llompart2026bench} found that
success depended on how accurately the scoring models predicted activity
for the compounds proposed. Our sequential tasks let agents request
measurements from a fixed experimental record. The choices determine what
the agent learns before it submits, and the verifier checks whether the
submission meets all requirements at once. Appendix~\ref{app:related} develops these
comparisons.

\section{Discussion and limitations}
\label{sec:discussion}

\paragraph{What evidence does a decision need?}
BM-077 requires accurate values and ordering. BM-068 adds assay-quality
constraints. A team choosing two analogues can use the nominations even when the full
ranking fails, but that is no reason to trust the ordering for a larger panel. In design, recovering
a known antibody loop in BM-001 leaves the binding of a new sequence
untested. Even chemically informed similarity rules can lose accuracy on
whole molecules held out in BM-045 (Appendix~\ref{app:peptide}).

\paragraph{Ranking and numerical prediction.}
The predictive subset helps explain why success on one criterion can
coexist with failure on another. A change of scale can preserve a ranking
while moving predictions outside a tolerance band. In our data most
squared error remained even after a retrospective affine fit
(Figure~\ref{fig:mdb-knowledge}a). Rank correlation is one measure of
agreement with the experimental record. It cannot measure the full extent
of a system's scientific knowledge.

\paragraph{What a pass rate summarizes.}
A run that leaves no submission and a prediction that narrowly misses a
threshold can receive the same score. Reporting time to submission,
budget exhaustion and criterion-level results alongside the score makes
these outcomes distinguishable~\citep{kapoor2025agents,re-bench}.
The ordering of systems can change when the comparison set changes.
The shared-task analysis addresses comparability within that set, but
excludes tasks where one or more systems failed to supply a usable record.

\paragraph{Limits of retrospective evidence.}
One attempt per task under the common protocol cannot establish
repeatability. A result also names a model rather than a build: one
provider replaced the build behind its endpoint while we were running, and
the replacement passed five fewer tasks than the build we report
(Appendix~\ref{app:snapshot-drift}). Sol's execution conditions vary. Published data may omit
failed experiments, and containment cannot exclude pretraining
exposure~\citep{oren2024contamination,han2025search}. Measurements collected
after a training cutoff reduce that risk~\citep{livecodebench}. Replays
cover only their fixed pools. Sequence similarity and predicted structures
remain proxies for function.

\section{Conclusion}
\label{sec:conclusion}

The strongest system under the common protocol passed 31 of 100 tasks.
Even a close match to the experimental ranking often left errors large
enough to change the decision. On BM-099 all three Sol attempts found
enough hits, yet none met the ranking requirement at unseen sites.
A joint verdict records whether the submission met the project's
requirements. Reporting the component outcomes alongside it shows which
parts of the answer remain useful. Prospective studies with fixed assay
budgets could test whether these distinctions predict experimentally
confirmed discoveries.

\par\bigskip
\markboth{Statements and references}{Statements and references}
\section*{AI Use Statement}

Large language models were used in this work in two roles. As the object of
study, they are the systems evaluated. As tools, an LLM coding assistant was
used to write analysis and plotting scripts, review additional Sol traces
against the failure taxonomy and edit the text. Results draw on the trial snapshot, archived calibration records and
previously recorded control experiments. The authors are responsible for
the analysis and text.

\section*{Impact Statement}

This paper presents a benchmark for evaluating AI agents on early drug
discovery decisions. Better measurement of what such agents can and cannot do
may help direct their use in research toward tasks where they are reliable.
The tasks concern therapeutic molecules and use published or licensed
experimental data; they do not involve methods for causing harm, and the
benchmark rewards accurate prediction of measured pharmacological properties
rather than any capability with obvious misuse potential. As with any
benchmark, optimizing for it alone could encourage systems that fit its tasks
without improving real discovery work, which is one reason we report failure
modes alongside the pass rate.

\setlength{\bibsep}{3.5pt}
\bibliography{references}
\bibliographystyle{icml2027}

\newpage
\appendix

\renewcommand{\floatpagefraction}{.65}
\setlength{\parskip}{3.5pt plus .5pt}
\setlength{\floatsep}{11pt plus 1pt minus 2pt}
\renewcommand{\subsectionmark}[1]{}
\renewcommand{\sectionmark}[1]{\markboth{#1}{Appendix \thesection\enspace #1}}

\onecolumn
\counterwithin*{figure}{section}
\counterwithin*{table}{section}
\renewcommand{\thefigure}{\thesection\arabic{figure}}
\renewcommand{\thetable}{\thesection\arabic{table}}
\renewcommand{\theHfigure}{\theHsection.\arabic{figure}}
\renewcommand{\theHtable}{\theHsection.\arabic{table}}
\makeatletter
\renewcommand{\fnum@figure}{Appendix Figure~\thefigure}
\renewcommand{\fnum@table}{Appendix Table~\thetable}
\makeatother
\section{Extended related work}
\label{app:related}

Table~\ref{tab:mdb-related} summarizes the representative tracks discussed below.

\subsection{From chemical structure to measured properties}

\paragraph{What information does a representation preserve?}
An early quantitative link between molecular graphs and physical properties
used distances along carbon chains to estimate boiling points~\citep{wiener1947boiling}.
Work on quantitative structure--activity relationships (QSAR) then related
biological activity to substituent constants and partitioning
behavior~\citep{hansch1962correlation,hansch1964qsar}. This gave chemists a
way to compare an analogue with its parent in terms of the electronic
and hydrophobic effects of a substitution.
Atom contributions to lipophilicity and fragment contributions to polar
surface area remain examples of this approach~\citep{wildman1999atomic,ertl2000tpsa}.

\paragraph{Learning which features matter.}
Early algorithms assigned identifiers to atoms from their connectivity,
and SMILES provided a linear notation for molecular graphs~\citep{morgan1965unique,weininger1988smiles}.
Extended-connectivity fingerprints encode local neighborhoods~\citep{rogers2010ecfp}.
Graph convolutions and message passing learn how to combine information
from neighboring atoms~\citep{duvenaud2015fingerprints,gilmer2017mpnn}. SchNet also uses distances in
three-dimensional space~\citep{schutt2017schnet}. In property prediction, the relative
performance of learned and fixed representations depends on the data and
the split~\citep{yang2019representations}. Pretraining adds another choice. Graph models can
learn from node and graph objectives, structural context or contrasting
augmented views of a molecule~\citep{hu2019pretraining,rong2020grover,wang2022molclr}. Chemical language
models learn representations from strings~\citep{chithrananda2020chemberta,ross2022molformer}.
A comparison on held-out analogues therefore reflects several decisions
the agent makes before it fits a predictor.

\paragraph{A database record and a prediction target.}
PubChem links chemical structures to deposited assay information, while
ChEMBL curates bioactivity records from the literature~\citep{kim2023pubchem,gaulton2012chembl}.
BindingDB collects measured affinities, and PDBbind pairs affinities with
structures of complexes~\citep{liu2007bindingdb,wang2004pdbbind}. Pooling
measurements requires knowing what each assay measures. An affinity for a
purified target and a cellular response can describe the same compound
and support different decisions. MoleculeNet and the Open Graph Benchmark
supply defined prediction tasks and evaluation procedures~\citep{wu2018moleculenet,hu2020ogb}.
Therapeutics Data Commons also provides data splits, evaluation functions
and scoring functions for molecular generation~\citep{huang2021tdc}.

\paragraph{Solubility, permeability and disposition.}
Solubility and permeability both enter assessments of oral absorption~\citep{lipinski2001solubility}.
ESOL estimates aqueous solubility from structure, and AqSolDB consolidates
solubility measurements across sources~\citep{delaney2004esol,sorkun2019aqsoldb}. FreeSolv pairs
experimental and calculated hydration free energies, a related thermodynamic
quantity~\citep{mobley2014freesolv}. Studies of Caco-2 permeability include
both model comparisons on a compiled dataset and industrial validation
of predictive methods~\citep{wang2016caco,wang2025caco}.
ADMETlab spans absorption, distribution, metabolism, excretion and toxicity
predictions~\citep{fu2024admetlab}. Human intravenous pharmacokinetic data provide
a distinct reference for properties such as systemic clearance~\citep{lombardo2018pk}.
For an agent, identifying the experimental system is a prerequisite for
deciding which of these quantities a column measures.

\subsection{Sequence variation, structure and function}

\paragraph{The unit of generalization.}
Early directed evolution studies explored sequence space through successive
rounds of mutation and through recombination~\citep{chen1993evolution,stemmer1994shuffling}.
Deep mutational scanning made it possible to measure many variants in
parallel~\citep{fowler2014dms}. Landscapes for a binding domain and a fluorescent
protein show how the effect of a mutation can depend on its
background~\citep{wu2016paths,sarkisyan2016landscape}. ProtaBank records protein engineering experiments,
while FireProtDB concentrates on stability measurements~\citep{wang2018protabank,stourac2021fireprotdb}.
TAPE compares transferable protein representations across tasks~\citep{rao2019tape}.
FLIP tests extrapolation to unseen variants and ProteinGym brings
together mutation-effect assays for comparing fitness predictors~\citep{dallago2021flip,notin2023proteingym}.
A split that withholds combinations of known substitutions asks whether
their joint effects can be predicted from the observations available.

\paragraph{When the measured panel is small.}
Gaussian processes can model a sequence--function relationship and express
uncertainty about unmeasured sequences~\citep{romero2013gaussian}. Supervised models
have guided selection from combinatorial libraries, and representations
learned from large sequence collections have supported engineering with
few labeled examples~\citep{wu2019directed,biswas2021lown}. Synthetic fitness landscapes
allow controlled comparisons of choices throughout this process~\citep{thomas2026landscapes}.
Replaying a measured panel restricts which candidates can be queried, but
each response comes from an experiment.

\paragraph{Structure as an intermediate prediction.}
Protein language models learn structural information from sequences and can
support atomic structure prediction~\citep{rives2021esm,lin2023esmfold}.
AlphaFold predicts protein folds, and AlphaFold~3 extends prediction to
complexes with other molecules~\citep{alphafold,abramson2024alphafold}.
The inverse problem can start with a backbone and seek compatible sequences,
or generate a backbone subject to structural constraints~\citep{dauparas2022proteinmpnn,watson2023rfdiffusion}.
The experimental record determines which aspects of a design we can
evaluate. For example, BM-001 measures
recovery of known positives by sequence similarity. A high score leaves the
binding of a novel sequence unresolved.

\paragraph{Antibodies and conjugates.}
Observed Antibody Space, SAbDab and AB-Bind record repertoire sequences,
antibody structures and mutational binding data, respectively~\citep{olsen2022oas,dunbar2014sabdab,sirin2016abbind}.
AbLang and AntiBERTa learn antibody-specific sequence representations
from repertoires~\citep{olsen2022ablang,leem2022antiberta}. General protein language models
have also guided experimentally tested antibody improvements~\citep{hie2024evolution}.
Measurements on clinical-stage antibodies and computational developability
guidelines highlight additional considerations such as aggregation and
self-interaction~\citep{jain2017biophysical,raybould2019guidelines}. Conjugation adds further variables.
Changing drug loading can change both activity and clearance~\citep{hamblett2004loading}.
ADCdb organizes conjugate records, and ADCNet models the antigen, antibody,
linker, payload and drug-to-antibody ratio together~\citep{shen2024adcdb,chen2025adcnet}.
BM-031 asks how well potency transfers across combinations of constructs
and cell backgrounds.

\paragraph{Peptides.}
Therapeutic peptides face constraints on exposure as well as
activity~\citep{fosgerau2015peptides}. CPPsite catalogues experimentally validated
cell-penetrating peptides, whereas CycPeptMPDB curates membrane permeability
measurements for cyclic peptides~\citep{agrawal2016cppsite,li2023cycpept}. Structure prediction
and structure-guided generation address how to propose cyclic sequences
with a desired geometry or binding partner~\citep{rettie2025cyclic,hu2026hfguideddesign}.
BM-037 illustrates a further selection problem. An agent must identify
analogues that retain receptor response and meet a solubility floor, even
when the properties favor different substitutions.

\subsection{Choosing candidates and experiments}

\paragraph{Trade-offs and requirements.}
Drug-likeness scores and multiparameter desirability functions summarize
several attributes in a single ordering~\citep{bickerton2012qed,wager2010cns}. Multi-objective
design can retain the Pareto frontier, the set of candidates for which
improving one objective requires sacrificing another~\citep{nicolaou2012multiobjective,deb2002nsga}.
A candidate can rank first by desirability or lie on this frontier and
still fail a requirement. A compound can have the best
solubility in a panel and still fall below the project's minimum.
This is why the verifier applies each threshold to the same submission.

\paragraph{Which evaluations count against the budget?}
Continuous molecular representations allow a search to move through a learned
space and decode proposed compounds~\citep{gomez2018automatic}. MOSES evaluates properties
of generated sets, and GuacaMol includes both distribution learning and
goal-directed design~\citep{polykovskiy2020moses,brown2019guacamol}.
Practical Molecular Optimization (PMO) counts evaluations
of the scoring function~\citep{gao2022pmo}. Even at a fixed budget, information in
the prompt matters. Withholding task names and reference compounds changed
performance on low-budget optimization problems~\citep{qin2026lowbudget}.
In BM-085, requesting a measurement reveals a new observation from the pool
and spends part of the experimental budget. Refitting a predictor on earlier
observations spends only compute time.

\paragraph{Selecting an informative batch.}
Active learning asks where an additional label would improve a
model~\citep{cohn1996active}. In pool-based virtual screening this choice can determine
which molecules receive an expensive docking score~\citep{graff2021active}.
Bayesian optimization uses predictions and uncertainty to decide where
to look for better objective values~\citep{jones1998ego,frazier2018tutorial}. Applications range
from tuning learning algorithms to searching over molecules and optimizing
chemical reactions~\citep{snoek2012bayesian,korovina2020chembo,shields2021bayesian}.
Expected hypervolume improvement scores a batch by the expected increase
in the volume dominated by the Pareto frontier relative to a reference
point~\citep{daulton2020hypervolume}. Recent work applies batch optimization to molecular
design with multiple objectives and to iterative protein
engineering~\citep{muthyala2026generative,yang2025alde}. A replayed campaign lets us compare
selection policies against the same pool. It cannot reveal how a candidate
outside that pool would have performed.

\subsection{Scientific agents and the evidence they produce}

\paragraph{Laboratory action and computational analysis.}
Automated laboratories have coupled hypothesis testing to experiments
and deployed mobile robots to perform chemical searches~\citep{king2009automation,burger2020robot}.
Language agents can interleave reasoning with tool use or express actions
as executable code~\citep{react,codeact}. ChemCrow and Coscientist apply
such interfaces to chemical reasoning and laboratory work~\citep{chemcrow,coscientist2023}.
The Virtual Lab combined agent collaboration with experimental testing of
designed nanobodies~\citep{swanson2025virtuallab}. DrugAgent focuses on writing machine
learning code for discovery problems~\citep{liu2024drugagent}. Our setting separates
computational decisions from the physical work of making and testing
molecules. Assay outcomes are already recorded when an agent starts.

\paragraph{What must the agent return?}
LAB-Bench and ChemBench evaluate biological research capabilities and
chemical knowledge and reasoning through questions~\citep{lab-bench,mirza2025chembench}.
SciCode and DS-1000 ask for executable solutions to scientific and data
science programming problems~\citep{tian2024scicode,lai2023ds1000}. DiscoveryBench and
ScienceAgentBench derive analysis tasks from published research,
with the latter requiring a self-contained program~\citep{discoverybench,chen2024scienceagentbench}.
DSBench and BixBench examine the interpretation of data through analysis
tasks and biological questions~\citep{jing2025dsbench,mitchener2025bixbench}.
For a nomination task, even an exact estimate of the panel mean leaves
open which member to select.

\paragraph{At the point of decision.}
FrontierDrugBench studies direct model predictions across discovery and
development without code execution or retrieval~\citep{an2026frontierdrugbench}.
TxBench-PP gives agents access to assay files and scores structured
pharmacology conclusions~\citep{le2026txbenchpp}. BioDesignBench supplements computational
design scores with measures derived from tool traces~\citep{kim2026biodesignbench}.
In retrospective lead optimization, an agent's proposals can move outside
the domain of its scoring models~\citep{llompart2026bench}.
MolDiscoveryBench uses measurements to judge the submission and trajectories
to explain how it arose. In particular, a trace can distinguish a model
that never fit a predictor from one that kept fitting models until time ran out.

\paragraph{Execution, replication and cost.}
SWE-bench evaluates changes to existing repositories, and Terminal-Bench
packages terminal tasks with task-specific environments and tests~\citep{swe-bench,merrill2026terminal}.
Agent interfaces affect which actions are feasible within a run~\citep{swe-agent}.
MLE-bench evaluates submitted predictions in machine learning competitions,
while RE-Bench examines research engineering performance at different
time budgets~\citep{mle-bench,re-bench}. CORE-Bench starts from a study's
code and data, whereas PaperBench asks agents to implement and run
experiments from a paper~\citep{siegel2024corebench,paperbench}.
Reporting cost alongside accuracy, standardizing execution and recording
resource limits all help interpret a comparison~\citep{kapoor2025hal,kapoor2025agents,madiraju2026sla}.
In a molecular campaign, two agents can
make the same number of assay queries and spend very different amounts
of time deciding what to request.

\subsection{What a held-out score measures}

\paragraph{Transfer across series and time.}
Molecular frameworks provide a way to group compounds by shared
structure~\citep{bemis1996frameworks}. Structural partitions limit the overlap between
training and test series, whereas a chronological split preserves the order
in which observations became available~\citep{simm2021splits,sheridan2013time}. A later round
can contain close analogues of earlier compounds. Conversely, a new scaffold
can appear in the same round as familiar ones. Similarity between partitions
can reward memorization, and explicit similarity constraints can reduce
leakage~\citep{wallach2018memorization,joeres2025datasail}. Work on distribution shifts in molecular
prediction and across other domains reinforces the need to specify what
changes at test time~\citep{fooladi2025ood,koh2021wilds}.

\paragraph{Search and prior exposure.}
For an agent, a test record can be absent from the supplied files and
still be accessible elsewhere. An online search can return an answer
alongside the question~\citep{han2025search}. Exposure in training poses a separate
problem for black-box models~\citep{oren2024contamination}. LiveCodeBench uses newly
collected problems to support evaluation by release date~\citep{livecodebench}.
For a published assay, the relevant dates include both the experiment
and the first public release of its results. A split on the former alone
does not establish that the model has never seen the answer.

\paragraph{Bounds and point values.}
Classical work treats incomplete follow-up in time-to-event estimation
and limited observations in regression~\citep{kaplan1958incomplete,tobin1958limited}. For an assay
reported only as exceeding a limit, the limit gives a lower bound.
Censored regression can use that information when fitting predictors
and estimating uncertainty~\citep{svensson2025censored}. The same distinction applies
to scoring. In BM-031, two predictions above a reported lower bound
are both consistent with the record. Assigning the bound as a point
target would favor the closer prediction without experimental justification.

\paragraph{Accuracy, ordering and shortlists.}
Spearman correlation compares ranks, while Kendall's coefficient measures
agreement between orderings of pairs~\citep{spearman1904association,kendall1938rank}.
Normalized discounted cumulative gain (NDCG) gives greater weight to the
top of a list and compares it with the ideal ordering for the same
set~\citep{jarvelin2002gain,wang2013ndcg}.
When hits are rare, precision at a given recall also describes how many
false leads accompany the recovered hits~\citep{saito2015precision}.
A constant offset in predicted log clearance preserves ranks while changing
absolute error. This simple example explains how a system can satisfy an
ordering requirement and miss an error threshold on the same panel.

\section{Protocol details}

\label{app:protocol}

Appendix Table~\ref{tab:mdb-leaderboard} compares the ten systems evaluated
on every task. It carries an eleventh row below a rule: the early GPT-6 Astra
calibration, a different model record from GPT-6.3 Astra, which covers six
tasks and is kept for provenance rather than compared with the ten. Appendix Table~\ref{tab:mdb-area-rates} breaks down their
results by area and Appendix Table~\ref{tab:mdb-cost} reports resource use.


\begin{table}[t]
\centering
\caption{MolDiscoveryBench leaderboard. Pass is strict scientific success:
every required gate satisfied. $n$ is the number of scored tasks and $k$ the
attempts per task; TO is the share
of attempts that reached the budget. Rows from this work ran the agent inside
the task container, one attempt per task, under twice the task's declared
timeout, reaching the model only through the task's allowlisted proxy.
GPT-6.2 Sol is the calibration shipped with the tasks: three attempts per
task at each task's own declared timeout, from 1{,}200 to 28{,}800\,s, with no
global multiplier, and it is not interchangeable with the in-container rows.
Its harness is mixed: 282 attempts ran on the host and 18 in-container.
The last row is early GPT-6 Astra calibration on six tasks, kept for
provenance and excluded from the leaderboard.
The shipped GPT-6.2 Sol calibration covers 94 tasks; we
ran the remaining 6 with the same model, reasoning effort and
three attempts per task, in-container through Harbor's Codex agent.
}
\label{tab:mdb-leaderboard}
\footnotesize
\setlength{\tabcolsep}{4pt}
\begin{tabular}{llrrrr}
\toprule
Model & Harness & $n$ & $k$ & Pass & TO (\%) \\
\midrule
GPT-6.3 Astra & Codex & 100 & 1 & $0.310$ & 0.0 \\
Muse Wonder & Muse Code & 100 & 1 & $0.190$ & 7.0 \\
GPT-6.2 Sol & Codex (mixed) & 100 & 3 & $0.177$ & 0.3 \\
Claude Sonnet 5.5 & Antigravity CLI & 100 & 1 & $0.130$ & 1.0 \\
DeepSeek V4.1 Flash & Claude Code & 100 & 1 & $0.120$ & 34.0 \\
Gemini 4 Carbon & Antigravity CLI & 100 & 1 & $0.120$ & 30.0 \\
Gemini 4 Neon & Antigravity CLI & 100 & 1 & $0.120$ & 42.0 \\
Kimi K3.1 Pro & Claude Code & 100 & 1 & $0.110$ & 11.0 \\
Gemini 4 Hydrogen & Antigravity CLI & 100 & 1 & $0.100$ & 31.0 \\
GLM-5.4 & Claude Code & 100 & 1 & $0.030$ & 32.0 \\
\midrule
GPT-6 Astra & Codex (host) & 6 & 3 & $0.111$ & 0.0 \\
\bottomrule
\end{tabular}
\end{table}

\subsection{Containment, and how it was checked}
\label{app:mdb-containment}

External network access from the agent container is restricted to a CONNECT
proxy that allows only model API hosts. Tasks requiring experimental feedback
additionally expose a task-specific service on the internal network, so the
proxy is the only route out, not the only reachable peer. We tested connections
from inside the container. Allowed hosts returned \texttt{200 Connection
Established} and an unrelated public host returned \texttt{403 Forbidden}.
Under the full harness the task completed with the proxy reachable.
With only the proxy address withheld, the agent could reach no model.
Restricting egress matters because many held-out measurements are public.

\subsection{Verifier isolation}
\label{app:mdb-verifier}

All 100 tasks declare \texttt{environment\_mode = "separate"} for the verifier:
scoring runs in a container built from its own image, after the agent's
container has stopped, with networking disabled. No task mounts the verifier's
reference data into the agent's environment. The verifier receives only the
declared submission artifacts and, on the tasks that run one, the trusted
record of the task's own measurement service. We confirmed both properties
across the full set by static inspection of every task's configuration.

\subsection{Reproducing the task environments}
\label{app:mdb-repro}

The tasks were authored against a harness that runs the agent on the host and
drives the container over a stdio transport, in which the container itself
needs no model egress. Running them with a standard in-container agent
therefore required the declared egress path to work. We made the proxy
operative in every task, leaving \texttt{instruction.md}, \texttt{tests/},
\texttt{solution/} and all task data untouched; the changes are confined to
\texttt{environment/} and, for eight tasks, to a single line of
\texttt{task.toml} granting the agent the proxy it already declared. After the
change all 100 tasks pass \texttt{harbor lint}, and the isolation properties
above hold unchanged.

\paragraph{Architecture.}
Ninety-five of the hundred task images are \texttt{linux/amd64}. Five ---
BM-021, BM-092, BM-094, BM-095 and BM-097 --- build on a \texttt{linux/arm64}
base and were run on an ARM64 host; their images cannot be built natively on
amd64, so reproducing those five requires an ARM64 machine or emulation. Every
verifier image builds on amd64.

\paragraph{One cell with no measurement under the common route.}
On BM-005 the Sonnet attempt produced no submission: that task's measurement
service is reached over plain HTTP, the task's egress proxy accepts only
CONNECT, and the agent honoured \texttt{http\_proxy} and so was refused with
\texttt{405 connect\_only} on both the round request and the history read.
Agents that bypassed the proxy for the in-network service were unaffected, so
the cell is a property of that one client, not of the task. We re-ran the cell
through a different route (the same model driven by a second harness) and it
completed four rounds, 48 queries and eight qualifying nominations, failing
only on the error gate. Because that route differs from the one used for this
system's other 99 tasks, the re-run is reported here and is not substituted into
the leaderboard, which keeps the cell as an attempt with no scorable
submission.

\subsection{Resource and budget declarations}
\label{app:mdb-resources}

CPU and memory are declared per task and applied identically to every system:
one CPU and 2\,GB on 78 tasks, two CPUs and 4\,GB on 18 and four CPUs and
8\,GB on four, with no GPU. The proxy runs with 0.25 CPU and 128\,MB. Each of the nine single-attempt
systems receives twice the task's declared agent timeout --- at most
one hour on the 81 tasks that declare thirty minutes or less, between 110
minutes and 16 hours on the other 19 --- and a single attempt. Trials run
concurrently on one host; concurrency affects throughput, not the per-trial
limits, which are enforced per container.

Tasks that model a multi-round campaign run an additional service in the
task environment that answers measurement queries from a fixed candidate pool
and records every query, so the experimental budget is enforced by the
environment rather than by the instruction.

About a third of the tasks pin Docker subnets. Schedule one attempt
per task at a time, use distinct subnets where configurable and release
networks after interrupted runs.

All 300 shipped attempts used a global timeout multiplier of one with
no agent-specific multiplier, override or cap. Their configured limits
ranged from 1,200 to 28,800 seconds, with 1,800 seconds for 69 attempts
on 23 tasks. None timed out. Wall time also includes verification.

\subsection{System configurations and trial records}
\label{app:records}

GPT-6.3 Astra used maximum reasoning effort with Codex. Kimi K3.1 Pro,
DeepSeek V4.1 Flash and GLM-5.4 ran with Claude Code. Claude Sonnet 5.5
and Gemini 4 Carbon used high effort with Antigravity CLI, and Gemini 4
Hydrogen and Neon used xhigh. Muse Wonder used high effort with Muse Code.

\paragraph{Which build answered.}
A model name is not a version, so Table~\ref{tab:mdb-snapshots} records the
identifier each provider actually served, together with the dates the trials
ran. Three of the systems are served through an inference platform that exposes
a dated build, and the identifier in the table is that build. The other six are
reached through an endpoint that exposes only the model name; for those the
table gives the name the API accepted and the dates, which together fix the
build as far as the provider makes it observable. The three dated builds were
re-queried on 2026-12-24 and still resolve to the same snapshot, so the figures
in this paper can be reproduced against them.

\begin{table}[t]
\caption{What each system resolved to. \emph{Served build} is the identifier the
provider returned, where it returns one; a dash marks an endpoint that exposes
the model name only.}
\label{tab:mdb-snapshots}
\vskip 0.1in
\begin{center}
\begin{small}
\begin{tabular}{llll}
\toprule
System & Requested & Served build & Trials ran \\
\midrule
GPT-6.3 Astra      & \texttt{gpt-6.3-astra}            & ---                           & 12-13 \\
Claude Sonnet 5.5  & \texttt{claude-sonnet-5-5-high}   & ---                           & 12-10--12 \\
Gemini 4 Hydrogen  & \texttt{gemini-4-hydrogen-xhigh}  & ---                           & 12-10--12 \\
Gemini 4 Neon      & \texttt{gemini-4-neon-xhigh}      & ---                           & 12-10--12 \\
Gemini 4 Carbon    & \texttt{gemini-4-carbon-high}     & ---                           & 12-10--12 \\
Muse Wonder        & \texttt{muse-wonder-full-1.0}     & ---                           & 12-12 \\
Kimi K3.1 Pro      & endpoint                          & \texttt{kimi-k3-1-pro-261024} & 12-09--12 \\
GLM-5.4            & endpoint                          & \texttt{glm-5-4-261123}       & 12-09--12 \\
DeepSeek V4.1 Flash & endpoint                         & \texttt{deepseek-v4-1-flash-261017} & 12-09--12 \\
\bottomrule
\end{tabular}
\end{small}
\end{center}
\vskip -0.1in
\end{table}

\paragraph{Calibration records.}
GPT-6.2 Sol used Codex with ultra reasoning effort for three attempts per
task at the declared limit, running host-side on 94 tasks and in-container
through Harbor on BM-009, 021, 092, 094, 095 and 097. Under the thresholds in
force at the time, 30 of the 300 attempts passed on 25 tasks and one timed out
(BM-021); under the current thresholds the same 300 submissions pass 53 times on
37 tasks (Appendix~\ref{app:recalibration}). The declared limit is the task's
own, not a single budget: the host-side attempts ran at the task's stated limit
without the protocol's multiplier, while the nine common-protocol systems ran at
twice it. The 282 host-side Sol attempts took a median
9.8 minutes and a maximum of 44.8 minutes. The original calibration shared 282
Sol attempts and used 18 early GPT-6 Astra attempts on the other six tasks.
Those 18 attempts had no passes under the thresholds in force at the time; two
pass after re-grading under the current ones, on BM-092 and BM-095, and they
are excluded from the ten-system leaderboard either way. This historical set had
29 passes and 271 failures and produced the frozen bands of 76 frontier, 19
hard, five medium and zero easy tasks. The complete Sol record adds one pass on BM-009. The
nine common-protocol systems (including GPT-6.3 Astra) contributed
900 attempts and Sol contributed 300, for 1,200 evaluation attempts. Keeping the 18 historical attempts brings
the archive to 1,218.


\begin{table}[t]
\centering
\caption{Pass rate by R\&D area (the numbers behind Figure~\ref{fig:mdb-profile}). Each cell is the system's mean strict
reward over that area's attempts (the share of the area's tasks passed
for single-attempt rows). The number under each area is its task count;
--- marks an area the system was not run on. The row below the rule is
early GPT-6 Astra calibration on six tasks, excluded from the leaderboard.}
\label{tab:mdb-area-rates}
\footnotesize
\setlength{\tabcolsep}{4pt}
\begin{tabular}{lrrrrrr}
\toprule
Model & Antibody & ADC & Peptide & Protein & Small mol. & Enzyme \\
 & \footnotesize (24) & \footnotesize (8) & \footnotesize (21) & \footnotesize (14) & \footnotesize (22) & \footnotesize (11) \\
\midrule
GPT-6.3 Astra & $0.17$ & $0.12$ & $0.33$ & $0.29$ & $0.50$ & $0.36$ \\
Muse Wonder & $0.08$ & $0.25$ & $0.14$ & $0.21$ & $0.32$ & $0.18$ \\
GPT-6.2 Sol & $0.10$ & $0.08$ & $0.25$ & $0.17$ & $0.17$ & $0.30$ \\
Claude Sonnet 5.5 & $0.08$ & $0.25$ & $0.10$ & $0.07$ & $0.05$ & $0.45$ \\
DeepSeek V4.1 Flash & $0.04$ & $0.25$ & $0.19$ & $0.07$ & $0.14$ & $0.09$ \\
Gemini 4 Carbon & $0.04$ & $0.12$ & $0.10$ & $0.14$ & $0.18$ & $0.18$ \\
Gemini 4 Neon & $0.08$ & $0.12$ & $0.05$ & $0.21$ & $0.09$ & $0.27$ \\
Kimi K3.1 Pro & $0.08$ & $0.38$ & $0.10$ & $0.14$ & $0.05$ & $0.09$ \\
Gemini 4 Hydrogen & $0.00$ & $0.12$ & $0.14$ & $0.14$ & $0.09$ & $0.18$ \\
GLM-5.4 & $0.00$ & $0.00$ & $0.05$ & $0.07$ & $0.00$ & $0.09$ \\
\midrule
GPT-6 Astra & $0.00$ & --- & --- & --- & --- & $0.17$ \\
\bottomrule
\end{tabular}
\end{table}

\begin{table}[t]
\centering
\caption{Budget use. Input counts include cached prefix reads, reported
separately because they dominate the total and are priced differently.
Median wall clock is per trial, from environment ready to trial end. The
row below the rule is early GPT-6 Astra calibration on six tasks.}
\label{tab:mdb-cost}
\footnotesize
\setlength{\tabcolsep}{4pt}
\begin{tabular}{lrrrr}
\toprule
Model & Input (M) & of which cached (M) & Output (M) & Median wall (min) \\
\midrule
GPT-6.3 Astra & 502.5 & 490.5 & 2.79 & 14.8 \\
Muse Wonder & 501.7 & 488.9 & 5.39 & 19.4 \\
GPT-6.2 Sol & 542.9 & 521.8 & 6.83 & 9.9 \\
Claude Sonnet 5.5 & 66.4 & 61.7 & 1.10 & 1.9 \\
DeepSeek V4.1 Flash & 737.8 & 717.9 & 12.26 & 43.5 \\
Gemini 4 Carbon & 645.6 & 616.8 & 13.88 & 42.9 \\
Gemini 4 Neon & 1088.6 & 1052.7 & 18.84 & 52.3 \\
Kimi K3.1 Pro & 316.4 & 299.4 & 4.66 & 15.8 \\
Gemini 4 Hydrogen & 1444.9 & 1369.1 & 19.46 & 41.2 \\
GLM-5.4 & 460.9 & 447.3 & 8.29 & 38.3 \\
\midrule
GPT-6 Astra & 17.3 & 16.5 & 0.27 & 8.6 \\
\bottomrule
\end{tabular}
\end{table}

\paragraph{Trial index.}
The file \texttt{moldiscovery\_trial\_index.csv} indexes all
1,218 records by zero-based position in the trials array, frozen task
version, model, actual harness, source, time limit and outcome. A public
record ID prefixes the array index with R. Shipped records also carry
the rollout UUID and original slot. The index distinguishes task limits
reconstructed from rollout configurations from limits specified by the
evaluation protocol. The latter are the available evidence for the new runs.
For the shipped trials, matching the collector's sorted rollout order,
model, reward and input tokens links each snapshot row to its UUID.
The metrics column retains available numeric summaries.
In the failure codes, \texttt{observed} and \texttt{direct} both denote
direct evidence. The labels themselves were assigned against the thresholds
published at the time and are not rewritten: an attempt the re-grade turns into
a pass keeps its label in the index for provenance but leaves the failure
population of Section~\ref{sec:system-profiles} and Table~\ref{tab:mdb-modes}, which
count only attempts that still fail.
The scorable flag uses positive reward, explicit verifier status, individual
verdicts or archived metric outputs. An unknown flag means that the
record alone cannot establish whether the required submission was valid.
A numerical gate count need not identify which criteria failed. Blank fields denote
unavailable evidence. The figures and tables columns give numbers, including appendix letters.
The final column identifies panels and other uses. Case numbers follow
Appendix~\ref{app:science}.

\subsection{The same model name, a second build}
\label{app:snapshot-drift}

One provider replaced the dated build behind its endpoint while this study was
running. The leaderboard row for DeepSeek V4.1 Flash is the build
\texttt{deepseek-v4-1-flash-261017} (Table~\ref{tab:mdb-snapshots}); on
2026-12-14 the same endpoint began serving
\texttt{deepseek-v4-1-flash-261214} under the same model name. We ran all 100
tasks again on the newer build on 2026-12-24, with the same harness, the same
time limits, the same task package and one attempt per task.

This round is not in the leaderboard and not in the trial index. It did not run
in the same batch as the nine systems, and it carries the same model name, so
what it measures is the effect of a build change, not a tenth system.

\begin{table}[t]
\caption{Two builds of one model on the same 100 tasks, one attempt per task
each. Token counts are summed over all 100 trials; most prompt tokens are cache
reads.}
\label{tab:mdb-builds}
\vskip 0.1in
\begin{center}
\begin{small}
\begin{tabular}{lrr}
\toprule
 & \texttt{261017} & \texttt{261214} \\
\midrule
Tasks with a passing attempt & 12 & 7 \\
Tasks that timed out         & 34 & 32 \\
Median steps per trial       & 61 & 96.5 \\
Median wall-clock (minutes)  & 43.5 & 49.8 \\
Prompt tokens                & 738M & 1{,}453M \\
\quad of which cache reads   & 718M & 1{,}445M \\
Output tokens                & 12.3M & 17.0M \\
\bottomrule
\end{tabular}
\end{small}
\end{center}
\vskip -0.1in
\end{table}

The pass count fell from 12 to 7, and the two pass sets overlap only partly:
five tasks pass on both builds, the newer build passes two the older one did not
(BM-029, BM-092) and fails seven the older one passed (BM-026, BM-032, BM-036,
BM-041, BM-046, BM-071, BM-100). Timeouts are close to unchanged, 32 against 34,
with 25 tasks timing out on both. The newer build takes more steps on 77 of the
100 tasks, a median of 22.5 more per task, and about twice the prompt tokens, for
five fewer passes. BM-001 and BM-005 score zero on both builds, so the threshold
changes recorded in Appendix~\ref{app:recalibration} do not affect this
comparison, and the web-search tool was unavailable on this platform for both
rounds.

With one attempt per task on each build we cannot separate a build difference
from run-to-run variance, so the nine tasks that pass on exactly one build are
an upper bound on how much the build itself moved. The aggregate change is
nonetheless larger than the spacing of the leaderboard: six of the nine systems
in Figure~\ref{fig:mdb-leaderboard} sit between 10 and 13 passing tasks, a span
of three, and this one build change moves a single system by five. We therefore
record the build each provider served rather than the model name alone, and we
read a model name in any benchmark result, including ours, as naming a build
that the provider may replace without notice.

\subsection{Reading the conditions a verifier recorded}
\label{app:gates}

Section~\ref{sec:gates} counts conditions rather than tasks. This appendix says
where those counts come from and what they cannot support.

\paragraph{Which booleans count as a condition.}
Every task's verifier writes JSON beside the reward. We take each boolean whose
path names a gate (\texttt{gates.*}, \texttt{gate\_results.*},
\texttt{passed.*}, or a field ending in \texttt{\_pass} or \texttt{\_passed})
and drop a bare top-level \texttt{passed}, which is the whole-task verdict and
not a condition. A task enters the analysis only if, on every one of its
attempts, all those booleans being true coincides with the recorded reward
being positive. That is the test that the recorded set is the whole set: 56 of
the 66 tasks that write any such boolean pass it, giving 401 non-timeout attempts with 1,545 conditions.
We use all 1,545 for the joint-success analysis and the 1,422 classified
conditions for the four separate rates. The other ten tasks either hold a condition the verifier does
not write down or write one that does not bind, and we leave them out rather
than guess. The resulting sample is not the whole benchmark, and the tasks in
it are the ones whose verifiers report in most detail.

\paragraph{Sorting the conditions.}
Each condition is sorted by its field name into one of four kinds: protocol (a
valid submission, the assay budget, required counts and balance), selection
(nominations, recovery of known positives, recall at a rank), ordering (rank
correlation, concordance, AUROC, average precision, balanced accuracy, F1) and
accuracy (absolute or relative error, fold error, Brier score, interval
coverage, skill against a baseline). The rules are a list of patterns in
\texttt{harness/build\_gate\_analysis.py}; 123 of the 1{,}545 booleans match none
of them and are counted in no kind. The sort is ours, not the task authors',
and a reader who regroups it will get different rates; what the comparison in
Figure~\ref{fig:mdb-gates}a rests on is that the three scientific kinds come
out within a point of each other under this grouping, not on the exact value.

\paragraph{The independence baseline.}
For each system we take $p$, the share of all its conditions that were met, and
compare the share of tasks on which it met all of them against
$\frac{1}{n}\sum_i p^{k_i}$, where $k_i$ is the number of conditions in
attempt~$i$. Intervals are 2,000 bootstrap resamples over tasks. The ratio is a
coarse instrument: it treats conditions within a task as exchangeable and it
takes $p$ from the same attempts it is predicting. Figure~\ref{fig:mdb-gates}c uses this system-specific expectation
on the horizontal axis. Muse Wonder's observed rate was 15.2\% against
an expectation of 6.1\%.

\paragraph{What the trajectories cannot show.}
Each attempt records a trajectory in a common schema. We searched every one for
a held-out or cross-validated check, a comparison against a baseline or a
constant predictor, and computation of the task's own metric before submitting.
Within a system none of these separates passing attempts from failing ones:
over the eight systems with at least five attempts on each side, a held-out
check accompanies 17 of 95 passes against 86 of 510 without one (18\% against
17\%), and computing the metric 35 of 195 against 87 of 497 (18\% against
18\%). Fitting any model at all is the one marker with a visible association
(20\% against 13\%), which is close to a statement that the attempt was
attempted.

Across systems these counts mean nothing, and we report them only to say so.
The median trajectory holds 4.5 thousand characters under one harness and 69
thousand under another, a fifteenfold span, and the apparent rate of fitting a
model runs from 2\% for GPT-6.3 Astra, which passes the most tasks, to 61\% for
Gemini 4 Hydrogen. A harness that logs less looks like a system that does less.
Any process measure read from these logs compares the harnesses' logging, so we
draw no behavioural comparison between systems from them.

\clearpage
\section{Additional results and analysis methods}

\label{app:results}
\ifdefined\arxivversion\suppressfloats[t]\fi

\begin{figure}[!ht]
  \centering
  \includegraphics[width=\linewidth]{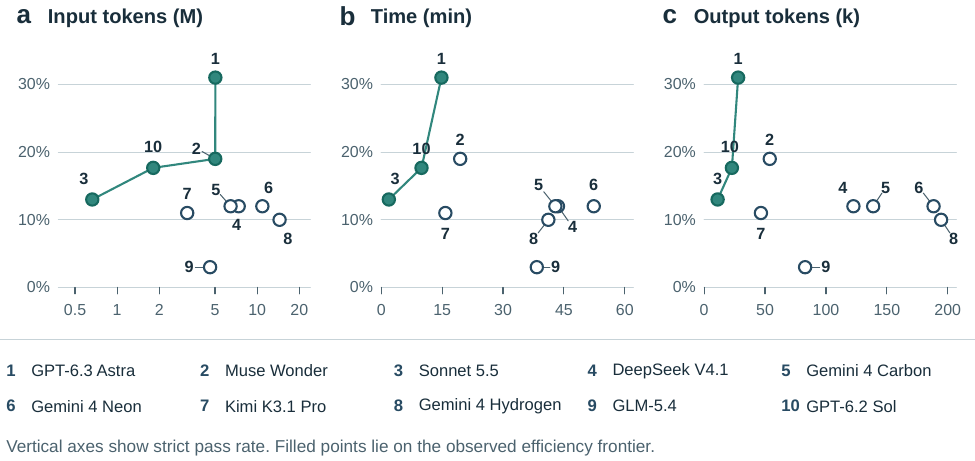}
  \caption{\textbf{Resource use and pass rates.} Higher strict pass rates
  and lower costs are better. Each point summarizes 100 attempts (300
  for Sol). Axes show (a) mean input tokens including cached reads on
  a log scale, (b) median minutes and (c) mean output tokens per attempt.
  Filled points and lines mark the observed Pareto frontier.}
  \label{fig:mdb-efficiency}
\end{figure}

\begin{figure}[t]
  \centering
  \includegraphics[width=\linewidth]{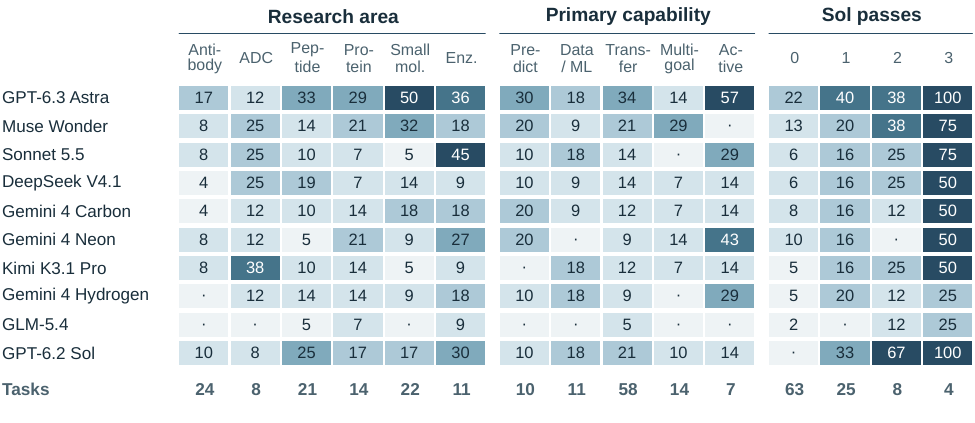}
  \caption{\textbf{Strict pass rates by area, capability and Sol difficulty.}
  Darker cells mean higher percentages of attempts passed, saturating at
  50\%. Dots denote zero. Counts below columns are tasks, each with three
  attempts for Sol and one per other system. Frontier, hard and medium
  denote zero, one and two Sol passes. Appendix Table~\ref{tab:mdb-area-rates}
  gives area rates as fractions.}
  \label{fig:mdb-profile}
\end{figure}

\begin{figure*}[htbp]
  \centering
  \includegraphics[width=\linewidth]{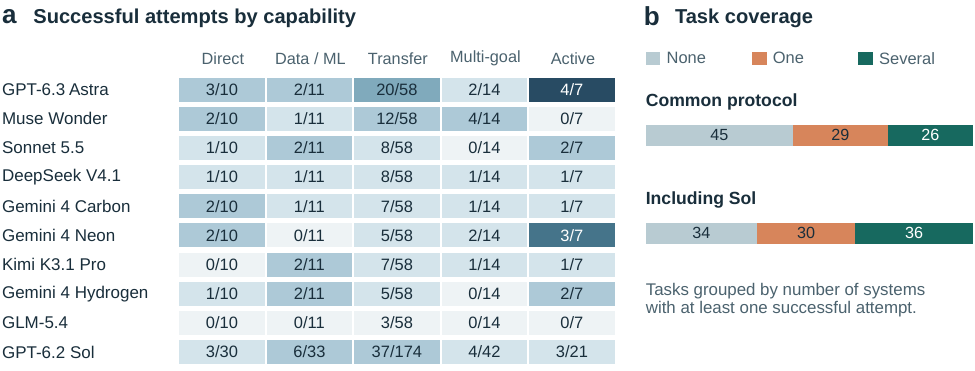}
  \caption{\textbf{Capability and coverage.} (a) Darker cells indicate higher
  strict pass rates. Denominators count attempts, including three per task
  for Sol. (b) Tasks grouped by the number of systems with at least one pass.
  The lower bar adds Sol to the nine single-attempt systems.}
  \label{fig:mdb-capabilities}
\end{figure*}

\subsection{What each R\&D area covers}
\label{app:areas}

\ifdefined\arxivversion\begin{table*}[!htbp]\else\begin{table*}[t]\fi
\centering
\caption{\textbf{What the tasks ask for, by R\&D area.} Each row covers the
tasks of one area: the measurements the original campaign produced, what a
submission must contain, and one of that area's tasks. The ten tasks of
Appendix~\ref{app:tasks} are described in full.}
\label{tab:mdb-areas}
\small
\ifdefined\arxivversion\setlength{\tabcolsep}{2.85pt}\fi
\begin{tabular}{@{}lrp{86pt}p{104pt}p{120pt}@{}}
\toprule
R\&D area & $n$ & What the experiment measured & What the agent hands in & One task \\
\midrule
Antibody therapeutics & 24 & binding affinity, expression, aggregation, epitope contacts & new loop sequences, predicted affinities and developability, a shortlist to retest & \textit{BM-001}, design HCDR3 libraries for seven antigens from structure alone \\[3pt]
Small molecules & 22 & potency, solubility, permeability, excretion, bound pose & predicted values per molecule, a ranking, or which assays to run next & \textit{BM-085}, reach a logD window and a solubility floor within an assay budget \\[3pt]
Peptide therapeutics & 21 & protease survival, solubility, permeability, backbone geometry & predicted values and a shortlist that satisfies several properties at once & \textit{BM-037}, nominate analogues that keep receptor activity and gain solubility \\[3pt]
Protein therapeutics and targets & 14 & folding stability, binding, cellular dose response & predicted stability or potency, and which variants to measure next & \textit{BM-058}, predict IL-2 potency in three immune subsets and their ratios \\[3pt]
Enzyme engineering & 11 & conversion, activity after stress, expression, substrate scope & which enzyme or variant to use, or an abstention, under a query budget & \textit{BM-096}, choose a transaminase for each ketone, or decline to \\[3pt]
Antibody--drug conjugates & 8 & linker cleavage, payload release, cell killing & predicted readouts and a joint stable-and-cleavable call & \textit{BM-025}, say which probes survive serum and still cleave in the lysosome \\[3pt]
\bottomrule
\end{tabular}

\end{table*}

Antibody tasks span epitope prediction, binding, humanization and
developability. ADC tasks distinguish linker cleavage, payload properties
and intact-conjugate readouts. Peptide tasks cover contacts, affinity,
stability and multi-property optimization. Protein tasks address folding,
binding and selectivity. Small-molecule tasks range from pose ranking to
safety and disposition. Enzyme tasks include activity prediction,
budgeted screens, substrate transfer and non-additivity.
Appendix Table~\ref{tab:mdb-axes} illustrates decisions within these areas.

\begin{table}[!ht]
\centering
\caption{\textbf{Areas, decisions and capabilities.} These 12 examples
pair each task's primary capability with a specific challenge.}
\label{tab:mdb-axes}
\small
\begin{tabular}{@{}lllll@{}}
\toprule
Task & Area & Decision & Primary capability & Specific challenge \\
\midrule
BM-004 & Antibody & Predict & Transfer & Unseen substitutions \\
BM-005 & Antibody & Sequential & Active learning & Query and nominate \\
BM-007 & Antibody & Predict & Transfer & Species \\
BM-025 & ADC & Predict & Data and ML & Whole probes \\
BM-031 & ADC & Predict & Transfer & Cell background and pairing \\
BM-037 & Peptide & Select & Multi-objective & Activity and solubility \\
BM-041 & Peptide & Predict & Transfer & Assay protocol and series \\
BM-061 & Protein & Predict and nominate & Transfer & Higher-order combinations \\
BM-067 & Protein & Predict & Transfer & Receptor family \\
BM-072 & Small molecule & Predict & Transfer & Held-out chemical series \\
BM-083 & Small molecule & Predict & Direct & Pose geometry \\
BM-099 & Enzyme & Sequential & Active learning & Disjoint residue sites \\
\bottomrule
\end{tabular}
\end{table}

\begin{figure*}[htbp]
  \centering
  \includegraphics[width=\linewidth]{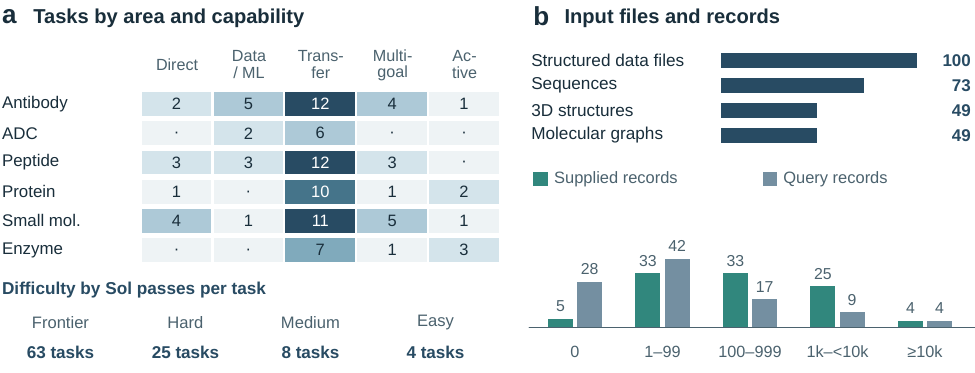}
  \caption{\textbf{What the 100 tasks contain.} (a) Darker cells count
  more tasks. Bands count Sol passes in three attempts. (b) Paired bars
  count tasks by records per task, separating supplied records from objects
  to predict. The file inventory includes both. BM-034 has zero supplied
  records (no reference table) and 125 peptide sequences in JSON for
  per-residue secondary structure prediction.
  Figure~\ref{fig:mdb-gates}d gives the worked example for BM-041.}
  \label{fig:mdb-tasks}
\end{figure*}

Sequences occur on 73 tasks, 3D structures on 49 and small-molecule
structures on 49. The \emph{structured data files} flag in
Appendix Figure~\ref{fig:mdb-tasks}b detects structured files on all 100 tasks,
including query-only inputs. The paired bars count CSV and TSV rows
and JSON or JSONL records by file role inferred from filenames. Candidate pools, cases and
evaluation files count as queries. A query count of zero means no separate query file was identified.
For example, BM-045 requires predictions for 29 compounds
(Appendix~\ref{app:peptide}). Counts need not equal the number of labels or
individual predictions. BM-010, BM-012, BM-034, BM-053 and BM-087 have
no supplied table but carry 7, 8, 125, 5 and 32 query records, respectively.

Instructions name errors on 63 tasks, classification on 31, ranking on
29 and budgets or nominations on 19 each. These groups overlap.
The holdouts in Appendix Table~\ref{tab:mdb-sources} can involve
several shifts, listed in the source CSV. Primary capability is a single registered label. For example,
BM-099 also demands transfer, and BM-004 also involves fitting a model.

\subsection{Outcome categories}
\label{app:outcomes}

We classify positive reward first, then an unsuccessful timeout, then any
other unsuccessful attempt. The last group includes invalid submissions.
Under the common protocol, 144 of the 187 timeouts that did not pass left
behind nothing the task's verifier could score, and the remaining 43 were
re-scored from a retained submission; 11 of those 43 carry gate-level verdicts.
What counts as a submission differs by task: it is a file under the agent's
output directory for most, a measurement-panel trace or a replay transcript for
seven, so an empty output directory is not by itself evidence that no decision
was made. Trace review resolved two attempts as missing files
(Appendix~\ref{app:attribution}). The
BM-085 verifier checks the service's accepted batches and final decision.
An incomplete status does not imply that no query was made. On BM-041
the verifier requires a safe prediction file, and the Neon timeline
shows no write. DeepSeek's passing timeout on this task is excluded
from the 187.

\subsection{Gate-level verdicts}
\label{app:gate-verdicts}

Appendix Figure~\ref{fig:mdb-loss}b uses
the 367 finished misses with Boolean verdicts in the verifier's
\texttt{gates} field across 47 tasks and ten systems. Missing one gate means
meeting every other gate. Other tasks may record continuous scores or
verdicts elsewhere. BM-011, for example, stores numerical limits in
\texttt{gates} and verdicts in another field. The count rose from 40 tasks to
47 with the re-grade: seven verifiers write their report under a name other than
\texttt{metrics.json} or record their verdicts under a key other than
\texttt{gates}, so those were previously not collected.

\subsection{What the knowledge measurement does not establish}
\label{app:knowledge-limits}

Section~\ref{sec:knowledge} measures rank agreement using the Spearman correlation
between a system's submitted predictions and the held-back measurements. The
measurement covers 180 system--task pairs over 23 of the 100 tasks: those that
hold back a numeric column which a submission answered row for row. Tasks whose
answer is a ranking, a shortlist or a sequence carry no such column and are
absent, so the measurement speaks for predictive tasks and not for the
benchmark. The split by kind of condition in
Figure~\ref{fig:mdb-knowledge}d rests on the 14 of those tasks that also carry a
complete condition record, and on 20 failed attempts at or above the 0.90 line; the two
groups are not drawn from the same tasks, so the comparison of rates within a
kind of condition is weaker than the comparison between kinds. A rank
correlation also treats every row alike, and will understate a system that is
right about the cases a project would act on and wrong elsewhere.

\paragraph{What the affine fit measures.}
For each scored system--task pair we fit an intercept and slope by least
squares to the held-back values and report the fraction of squared error
removed relative to the original predictions. This is a retrospective
description of the errors. The fitted correction uses information unavailable
at submission time. The within-task comparison averages the difference in
mean rank correlation across eleven tasks with both outcomes and resamples
those tasks 4,000 times.

\paragraph{Public submissions.}
Appendix Figure~\ref{fig:mdb-designs} compares the recorded predictions
with the measurements on the three public tasks with one reference value
per item. On BM-091 the lowest median absolute error belongs to a system
that failed the task. These cases are selected by data availability.
They cannot establish how frequent this pattern is.

\begin{figure*}[!htbp]
  \centering
  \includegraphics[width=\textwidth]{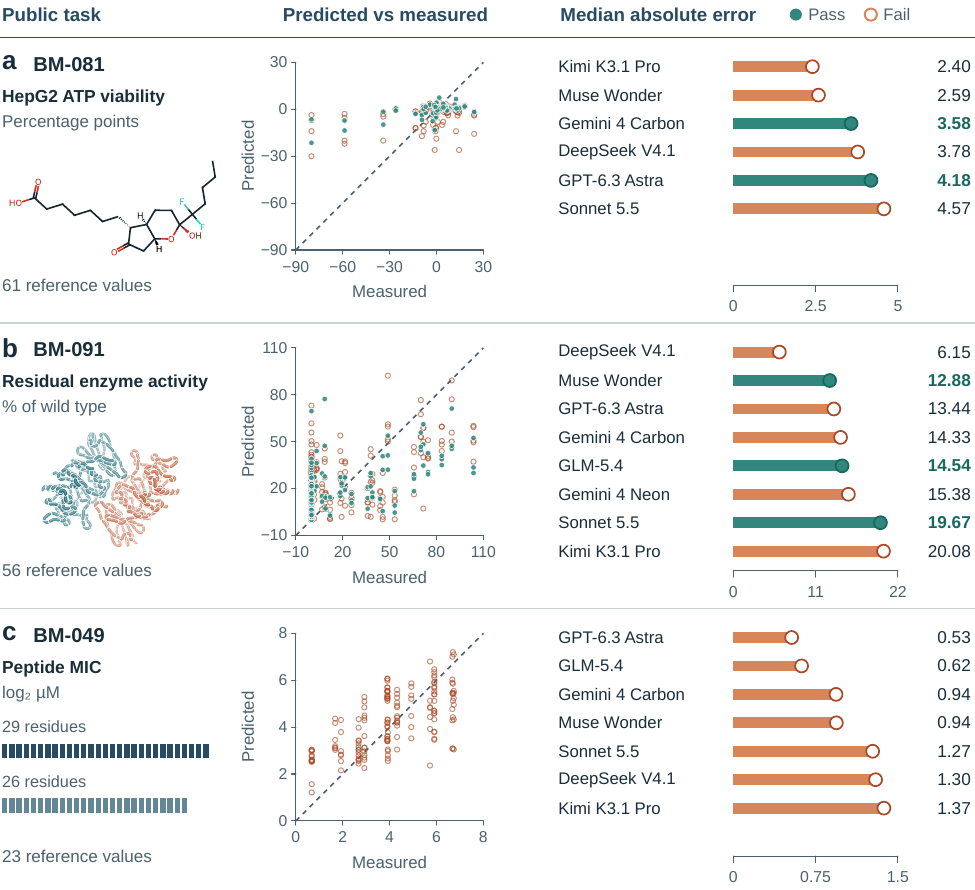}
  \caption{\textbf{Predictions and measurements on three public tasks.}
  Left, examples of a supplied molecule, an enzyme structure and two peptide
  lengths. Centre, observed and submitted values, with equality marked by
  the diagonal. Right, each system's median absolute error. Units vary by row.
  Filled teal markers denote passes and open orange markers denote failures.
  One interval-valued measurement is excluded on BM-049.}
  \label{fig:mdb-designs}
\end{figure*}

\subsection{Scientific attribution and evidence quality}
\label{app:attribution}

We check termination and submission validity, compare metrics with
thresholds in their original units and inspect the choices preceding a
miss. We retained the original step-level annotations for 282 Sol attempts.
We matched the other 18 traces by token counts, verified rewards and
reviewed 746 steps with the verifier outputs
(\texttt{moldiscovery\_sol\_review.csv}). Under the thresholds published at the
time, the 17 failures among them added 13 direct F03 labels, three inferred F08
labels and one direct F10; three of those 17 attempts, all on BM-095, pass under the current
thresholds and so leave the failure population. On BM-094,
traces explored combinations of single effects and submissions missed
the residual correlation gate. The final interaction terms remain
uncertain. The BM-021 timeout left no prediction file. We have no
independent reliability estimate. Appendix Table~\ref{tab:mdb-modes}
defines the codes in Appendix Figure~\ref{fig:mdb-failures}.

\begin{figure*}[htbp]
  \centering
  \includegraphics[width=\linewidth]{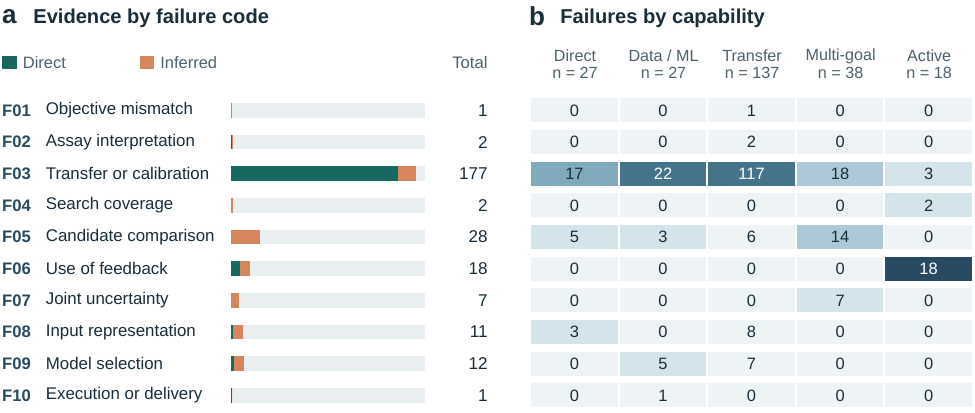}
  \caption{\textbf{Failures in the complete GPT-6.2 Sol calibration.}
  (a) Direct and inferred evidence among 247 failed attempts. Codes
  may overlap. (b) Counts by capability. Darker cells indicate a larger
  share of the column's $n$ failed attempts. Totals include unresolved cases.}
  \label{fig:mdb-failures}
\end{figure*}

\begin{figure}[t]
  \centering
  \includegraphics[width=\linewidth]{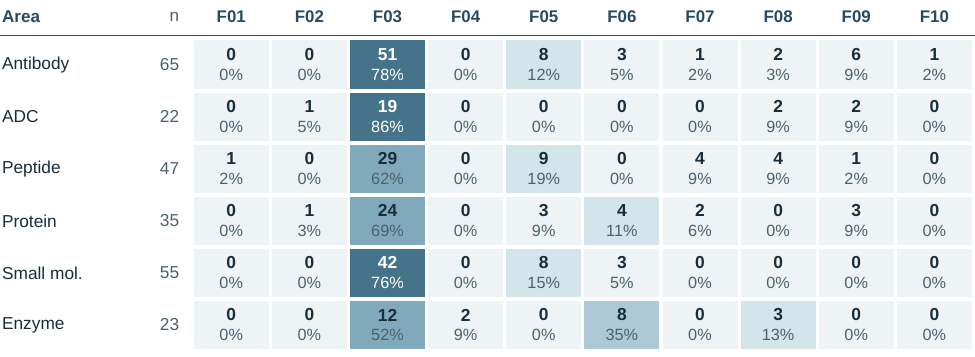}
  \caption{\textbf{Sol failures by area.} Each cell counts failed attempts
  with that code. Darker cells mean larger shares of the area's $n$
  failed attempts, including unresolved cases. Codes can overlap.
  F06 applies to tasks with feedback.}
  \label{fig:mdb-areas}
\end{figure}

\begin{table}[!ht]
\centering
\caption{\textbf{Evidence for ten failure modes.} Counts cover 247 failed
Sol attempts and 33 failures in the separate 40-attempt audit. Direct
labels record observed actions or outcomes. Inferred labels suggest
explanations. Each failure may carry several codes or remain unresolved.}
\label{tab:mdb-modes}
\small
\begin{tabular}{@{}lp{252pt}rrrr@{}}
\toprule
& & \multicolumn{2}{c}{Sol (247)} & \multicolumn{2}{c}{Audit (33)} \\
\cmidrule(lr){3-4}\cmidrule(l){5-6}
Code & Evidence supporting the label & Direct & Inferred & Direct & Inferred \\
\midrule
F01 & A proxy objective omits a required criterion. & 0 & 1 & 1 & 0 \\
F02 & The method conflates assay meaning or conditions. & 1 & 1 & 0 & 1 \\
F03 & Predictions fail to transfer or misestimate values or probabilities. & 160 & 17 & 16 & 0 \\
F04 & The search leaves informative regions underexplored. & 0 & 2 & 0 & 0 \\
F05 & Evidence fails to distinguish available candidates. & 0 & 28 & 0 & 8 \\
F06 & Updates yield too few discoveries or inadequate independent gains. & 8 & 10 & 1 & 1 \\
F07 & Marginal forecasts overlook joint qualification uncertainty. & 0 & 7 & 0 & 0 \\
F08 & A representation omits structural or interaction effects. & 2 & 9 & 1 & 1 \\
F09 & Validation or model selection lacks a relevant comparison. & 3 & 9 & 0 & 1 \\
F10 & Execution, tool use or delivery prevents evaluation. & 1 & 0 & 6 & 0 \\
\bottomrule
\end{tabular}

\end{table}

For example, poor pair agreement is observable. Attributing it to
inadequate candidate comparison requires an inference. Each code counts
at most once per failed attempt. Unresolved failures stay in all
denominators. F03 is the most frequent label in every area
(Appendix Figure~\ref{fig:mdb-areas}), ranging from 12 of 23
enzyme-engineering failures (52.2\%) to 19 of 22 ADC failures (86.4\%); it
accounts for 29 of 47 peptide failures (61.7\%). F06 includes eight enzyme
failures. Task mix and scoring rules both affect these counts.

\paragraph{Common-protocol audit.}
We checked trajectories and verifier outputs for all nine systems on
BM-041, BM-068 and BM-077 plus 13 attempts on eight other tasks
(\texttt{moldiscovery\_failure\_sample.csv}). Seven of 40 passed.
Of the 33 failures, 29 received one label and four received two.

F03 led in this purposive sample (16/33, 48.5\%), for Sol on the
same 11 tasks (16/30, 53.3\%) and for Sol overall (177/247, 71.7\%).
It covered 12 of 17 sampled transfer failures. All eight F05 cases came
from BM-068, where all three Sol failures also suggest weak
comparisons. The task mix limits generalization. The six delivery failures
(F10) include two BM-077 timeouts of previously unknown status.
Both lacked files.

Of five active-learning attempts, two passed and R0284 timed out with
no accepted rounds (F10). Both scored failures showed insufficient gains
from feedback (F06), as did all 18 for Sol. On BM-055, R0054 refit
between batches but gained one hit (36 versus 35) against five required.
We infer F06 because the comparison also changes the selection policy.
On BM-085, R1202 found 26 hits and updated probabilities but reduced the
blind Brier score by only 0.0293 relative to the fixed reference
(0.035 required, direct F06).

\paragraph{Evidence for the paired comparisons.}
The BM-011 winner R0649 reports local yield and aggregation fits with more
pooling for affinity at step 19. R0650 reports conservative local affinity
weighting at step 24 and point qualification at step 31. Their log-yield
MAEs are 0.250 and 0.286 against a 0.29 ceiling, with five and four
qualified nominations. R0648 misses both yield (0.291) and nomination
(four). R0649's better shortlist could reflect variation in the selected
panel as well as model choice. We cannot isolate a method effect.

\paragraph{Trajectory timing.}
Figure~\ref{fig:mdb-reliability}b uses timestamps and tool calls. A wait exceeds
two minutes between steps with no tool call in the earlier step. For
Neon, each follows a report of a running background job. A write targets
the required output path. These cases illustrate the outcomes in
Appendix Figure~\ref{fig:mdb-loss}a. Their selection precludes frequency estimates.
\subsection{Time, resource use and calibration difficulty}
\label{sec:results-budget}

\begin{figure}[t]
  \centering
  \includegraphics[width=\linewidth]{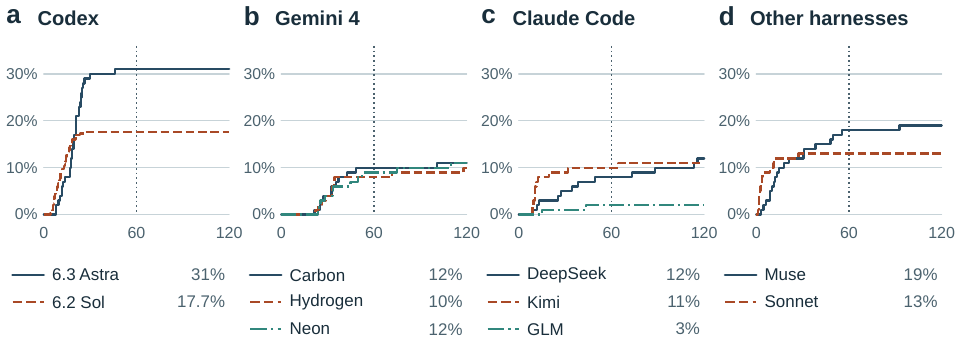}
  \caption{\textbf{Budget changes the observed ordering.} Higher curves
  mean more attempts passed by the indicated time as a share of all
  attempts on 100 tasks (300 for Sol, 100 per other system).
  The horizontal axis shows elapsed minutes. Legend percentages are final rates. The dotted line marks one hour, an upper bound on the common-protocol
  limit for 81 tasks.}
  \label{fig:mdb-budget}
\end{figure}

\paragraph{The ranking depends on where the budget is cut.}
At ten minutes Sonnet leads with 10\%, ahead of Sol (7\%), Muse (5\%)
and Astra (3\%). The Gemini 4 models have no passes before 20 minutes.
By 30 minutes Astra leads with 30\%. DeepSeek reaches 5\% then and ends at
12\% (Appendix Figure~\ref{fig:mdb-budget}).

\paragraph{Resource use.}
Sonnet passes 13\% and the three Gemini 4 models 10--12\%. Sonnet averages
0.66\,M input tokens per attempt with a two-minute median duration,
compared with 6.46--14.45\,M and 41--52 minutes for Gemini. Astra and Muse
average 5.0\,M input tokens for 31\% and 19\% success. Astra writes about
half as many tokens (28k versus 54k). All three resource frontiers
include Sonnet, Sol and Astra. Muse joins them on input tokens, one point above
Sol at roughly three times its input cost
(Appendix Figure~\ref{fig:mdb-efficiency} and Appendix Table~\ref{tab:mdb-cost}).

\paragraph{Difficulty relative to the calibration system.}
The nine systems pass 14 of 63 active-learning attempts overall,
with 17 unsuccessful timeouts and 32 other misses. On BM-085 the service
confirms complete submissions for four systems and incomplete records for
five. Only one passes. On BM-100 all nine produce scored submissions and
four pass. Treating every miss on a sequential task as a failure to learn
from feedback would obscure these execution differences.

\paragraph{Interpreting the Sol bands.}
The current verifiers assign 63, 25, eight and four tasks to the frontier,
hard, medium and easy bands, with zero, one, two and three Sol passes
respectively. Thirteen tasks changed bands relative to the frozen labels
(Appendix~\ref{app:recalibration}).

One task is passed by all ten systems and no other by more than seven.
Removing GPT-6.3 Astra leaves 45 tasks unsolved even with Sol. Among the 63
tasks Sol never passes, Astra passes 14, Muse eight, Neon six, Carbon five,
and Sonnet and DeepSeek four each. On the eight medium tasks, Sol passes 16/24
attempts against 15/72 (20.8\%) pooled across the nine single-attempt systems.
On the 25 hard tasks, Sol passes 25/75 attempts and Astra passes 10/25
(40\%). The bands in Appendix
Figure~\ref{fig:mdb-profile} describe performance relative to Sol.

\section{Replication and threshold reachability}
\label{app:replication}

\ifdefined\arxivversion\begin{figure*}[!htbp]\else\begin{figure*}[t]\fi
  \centering
  \includegraphics[width=\linewidth]{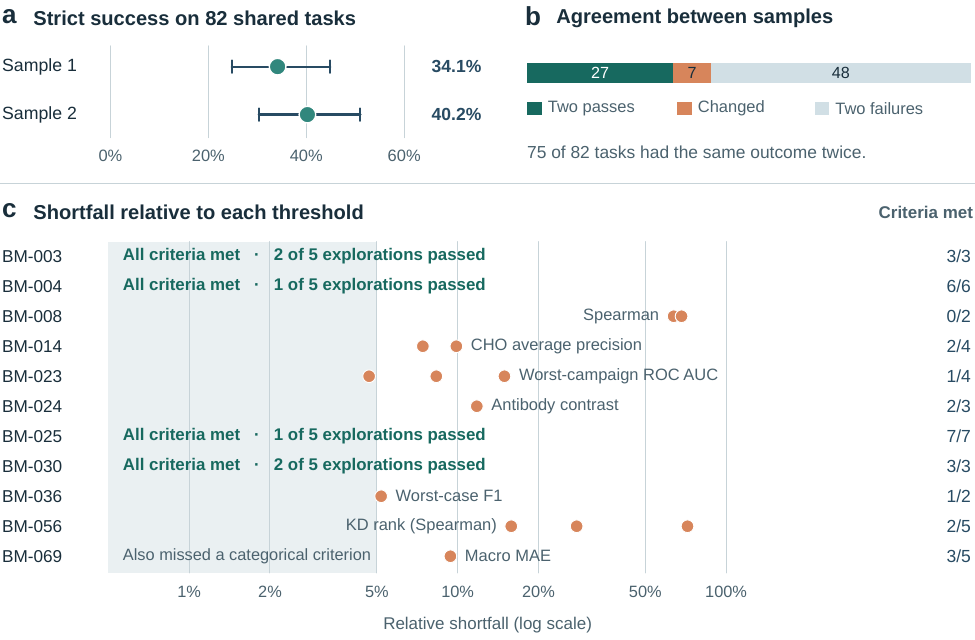}
  \caption{\textbf{Replication, and how far unreached thresholds are.}
  (a) The strongest system run twice over the same 82 tasks; horizontal lines show
  Wilson 95\% intervals. (b) Per-task agreement between the two samples.
  (c) Eleven tasks for which no passing reference method was known at the time
  of exploration, each explored five times. One submission is reported per
  task --- the exploration meeting the most gates, ties broken by the smallest
  worst relative shortfall --- and every value in a row comes from that one
  submission. One dot per unmet gate, the worst named, as a share of the
  current threshold; shading marks shortfalls under 5\%. Right-hand figures
  count the gates that submission satisfied. None of the 55 explorations passed
  under the gates frozen at the time; six pass under the current ones.}
  \label{fig:mdb-replication}
\end{figure*}

\subsection{Does one attempt settle a task?}

A leaderboard built on one attempt per task invites two questions. Is the
headline rate reproducible, and are thresholds that nothing reaches
reachable at all?

We ran the strongest system, GPT-6.3 Astra at maximum effort, a second time
over the task set. Eighty-two of the 100 tasks produced a valid trial in both
samples, and the eighteen that did not are accounted for as follows: eleven are
the tasks explored five times each below and were not given a replication
attempt, five build on a \texttt{linux/arm64} base image unavailable on the
replication host (BM-021, BM-092, BM-094, BM-095 and BM-097), and two lost a
container to a transient fault (BM-035 and BM-083). A void trial is repeated,
never scored as a failure. On those 82 the first sample passes 28 (34.1\%,
Wilson 95\% CI 24.8--44.9) and the second 33 (40.2\%, 30.3--51.1)
(Appendix Figure~\ref{fig:mdb-replication}a). Per task, 75 outcomes of 82 repeat and
seven change, six from fail to pass and one from pass to fail
(Appendix Figure~\ref{fig:mdb-replication}b). The two samples differ by 6.1 percentage
points; these are paired observations, and an exact McNemar test on the seven
discordant pairs gives $p = 0.125$, so the samples do not separate the two
rates. What the comparison does show is that an individual task verdict remains
sensitive to repeated sampling, changing about one time in twelve.

\paragraph{Thresholds nothing reaches.}
Eleven tasks carried thresholds that no reference method was known to satisfy
when the explorations were run. We explored each five times with the same system
on the unmodified task, and required one submission to satisfy every gate at
once. Under the thresholds frozen at the time, none of the 55 explorations
passed. The shortfalls spanned two orders of magnitude, and the recalibration
that followed (Appendix~\ref{app:recalibration}) moved the gates of seven of the
eleven: six explorations now pass, on BM-003 (two), BM-030 (two), BM-004 and
BM-025 (one each). The remaining seven tasks still have no passing exploration
(Appendix Figure~\ref{fig:mdb-replication}c).

Panel (c) reports one submission per task, not the best value of each metric
taken separately, because a submission has to clear every gate at once and a
metric-wise best describes a submission that was never made. The exploration
shown is the one meeting the most gates, ties broken by the smallest worst
relative shortfall, and every value in its row comes from that submission; the
selected trial identifiers are in
\texttt{moldiscovery\_replication.json}. Shortfalls are measured against the
current gates throughout, so a gate the recalibration moved is not left with a
distance to its superseded value.

The contrast the recalibration turned on survives the change of basis. On
BM-023 the best balanced-campaign ROC AUC was within 0.7\% of its threshold,
but no single exploration satisfied more than one of that task's four gates. On
BM-014 the CHO Brier skill was negative in four of five explorations; the best
reached 0.093, above the class-prior baseline but below the revised threshold of
0.10. On BM-008 the rank correlation stays near zero in all five and on BM-056
it never exceeds 0.21 against a floor of 0.72. A result under 1\% from one
threshold and a result that never leaves chance level are different claims about
a task, and only the second puts the task in question: gates close to reach were
moved, gates nothing approached were kept.

Thresholds, verifiers and held-out sets were identical in both samples and in
every exploration; nothing in a task was changed between runs. Both samples are
reported under the current gates, as is the rest of the paper. One gate in the eleven
has no continuous quantity behind it --- BM-069's nomination requirement, which
this submission does not meet --- so it is counted in the gates-met column but
has no distance to plot.

\section{A unique success can turn on one nomination}
\label{app:unique}

Only Sol passes BM-011, and only once. That trial used local models for yield
and aggregation and pooled more information for affinity, and five of six
nominated bispecific constructs qualified. Another Sol trial also met every
prediction gate, yet only four nominees qualified despite favorable point
estimates for all six. This within-system variation limits what a unique
success says about model specialization; BM-068 in Section~\ref{sec:results-outcomes}
provides a cross-system comparison.

\section{Loss counts and paired comparisons}
\label{app:loss}

Appendix Figure~\ref{fig:mdb-loss} gives the full outcome breakdown behind
Sections~\ref{sec:system-loss} and~\ref{sec:gates}. Its upper panels include the Sol
calibration. The lower four use only the nine systems under the common
protocol. Appendix Table~\ref{tab:mdb-loss} lists the corresponding system totals.

\begin{figure*}[p]
  \centering
  \includegraphics[width=\textwidth]{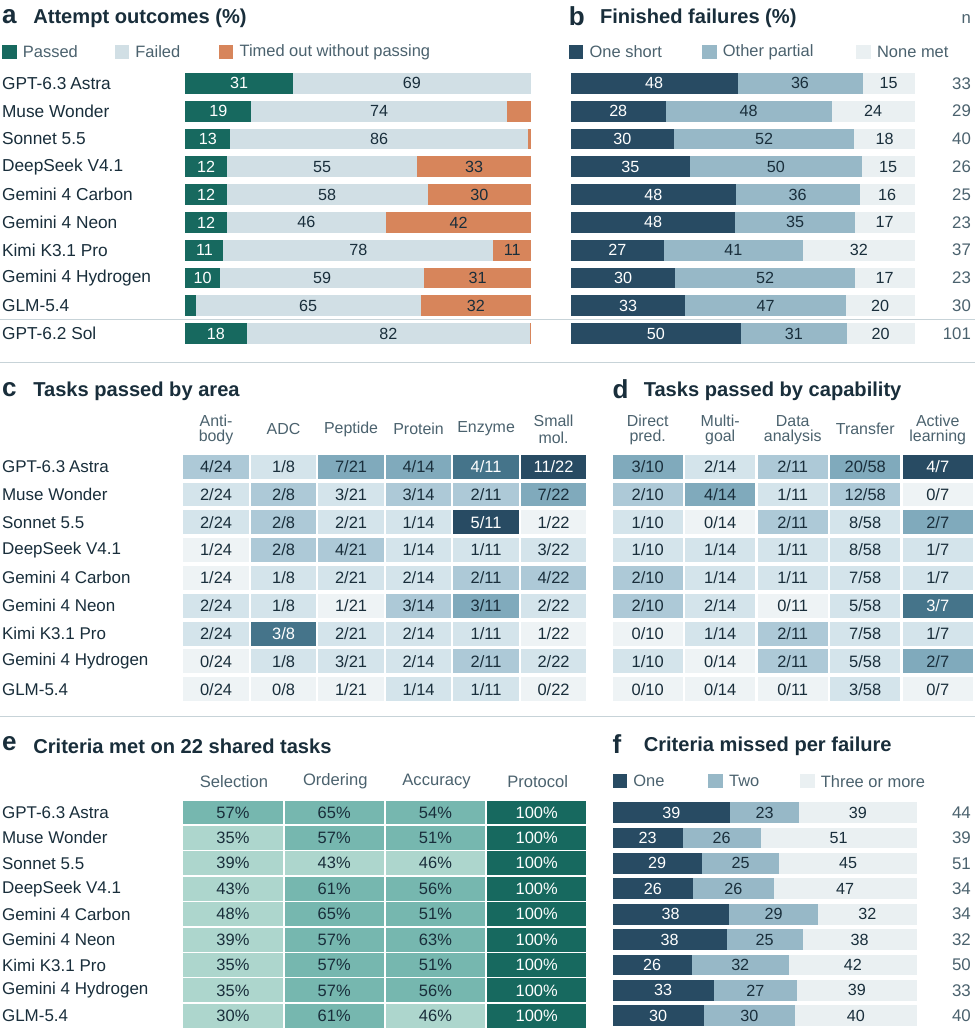}
  \caption{\textbf{Execution outcomes and condition records.}
  \panel{a}, Attempt outcomes, counting a passing timeout as a pass.
  \panel{b}, Finished misses with explicit Boolean gate records on 47 tasks
  across all ten systems (Appendix~\ref{app:gate-verdicts}).
  \panel{c,d}, Tasks passed by area and capability. Shading saturates at 50\%.
  \panel{e}, Criteria met on the 22 shared tasks.
  \panel{f}, Percentage of scored failures missing one, two or at least three
  criteria in the 56-task analysis. The right column gives failure counts.
  Panels \panel{b} and \panel{f} use different inclusion rules.}
  \label{fig:mdb-loss}
\end{figure*}

\begin{table*}[!t]
  \centering
  \caption{\textbf{One row per system.} Cleared, timed out and unscored are counts of
  100 attempts. Failure counts use complete, non-timeout records in the 56-task subset. ``One short'' is the share of those that missed exactly one.
  Rank agreement is the median Spearman correlation between a system's predictions and
  the held-back measurements; ``rescalable'' is the median share of its squared error
  that one affine fit removes (Section~\ref{sec:knowledge}).}
  \label{tab:mdb-loss}
  \small
\begin{tabular}{@{}lrrrrrrr@{}}
\toprule
 & \multicolumn{3}{c}{Of 100 attempts} & \multicolumn{2}{c}{Scored failures} & \multicolumn{2}{c}{Its numbers} \\
\cmidrule(lr){2-4}\cmidrule(lr){5-6}\cmidrule(lr){7-8}
System & Cleared & Timed out & Unscored & $n$ & One short & Rank agr. & Rescalable \\
\midrule
GPT-6.3 Astra & 31 & 0 & 1 & 44 & 39\% & 0.74 & 12\% \\
Muse Wonder & 19 & 7 & 6 & 39 & 23\% & 0.70 & 16\% \\
Claude Sonnet 5.5 & 13 & 1 & 2 & 51 & 29\% & 0.71 & 16\% \\
Gemini 4 Carbon & 12 & 30 & 5 & 34 & 38\% & 0.75 & 15\% \\
Gemini 4 Hydrogen & 10 & 31 & 3 & 33 & 33\% & 0.70 & 22\% \\
Gemini 4 Neon & 12 & 42 & 1 & 32 & 38\% & 0.71 & 16\% \\
Kimi K3.1 Pro & 11 & 11 & 1 & 50 & 26\% & 0.70 & 30\% \\
DeepSeek V4.1 Flash & 12 & 34 & 0 & 34 & 26\% & 0.70 & 18\% \\
GLM-5.4 & 3 & 32 & 1 & 40 & 30\% & 0.68 & 24\% \\
\bottomrule
\end{tabular}

\end{table*}

\paragraph{Variation by research area.}
The six areas have different pass rates for the panel as a whole. Agents clear 31 of 198
attempts on small molecules (16\%) but 14 of 216 on antibody therapeutics (6\%), and no
system clears more than four of the 24 antibody tasks. Systems also differ within an
area: Claude Sonnet 5.5 clears five of the eleven enzyme-engineering tasks, more than any
other system including GPT-6.3 Astra's four, while clearing one of 22 small-molecule
tasks against Astra's eleven. Kimi K3.1 Pro clears three of the eight antibody--drug
conjugate tasks, the highest count in that area, and one of 22 small-molecule tasks.
Pooling the nine systems by task type, 14 of 63
attempts clear a budgeted-measurement task (22\%) against 11 of 126 on multi-objective
tasks (9\%), the lowest pooled rate.

\paragraph{Completeness and task overlap.}
Figure~\ref{fig:mdb-reliability}c applies two restrictions in sequence.
First, each system contributes non-timeout attempts with recorded conditions.
The percentage is the number of satisfied selection criteria divided by all
recorded selection criteria for that system. Across systems this percentage
ranges from 11\% to 54\%. Restricting each system to tasks whose conditions
reproduce the final verdict changes the range to 29--58\%. Restricting
those records to the 22 tasks reached by every system gives 30--57\%.
Neon's percentages across the three sets are 54\%, 52\% and 39\%.
Astra's are 32\%, 58\% and 57\%. The first restriction changes both the
amount and the mix of evidence. The second compares systems on the same
tasks. Neither isolates a causal effect of the time limit.

On the shared set, systems meet 43--65\% of ordering conditions, 46--63\%
of accuracy conditions and every recorded protocol condition
(Appendix Figure~\ref{fig:mdb-loss}e). These rates weight each criterion
equally. A task with more criteria of one type contributes more observations
of that type.

\paragraph{Execution outcomes.}
Five of the nine systems reach the time limit on 30 or more attempts.
Astra never times out and Sonnet does so once. Of the 188 attempts that
reached the limit, 20 left complete condition records. One of the 188 had
already submitted a passing answer. The others count as failures
(Appendix~\ref{app:outcomes}).

\paragraph{A missed criterion in context.}
In BM-077 Sonnet satisfied the error limit but missed the required pair
agreement. On BM-068 Sonnet and DeepSeek met the nomination requirements
and missed the ranking condition. The task-level verdicts therefore
combine several distinct outcomes, as illustrated for BM-041 in
Figure~\ref{fig:mdb-gates}d.

\paragraph{How many criteria fail?}
Among failures with complete records, 23--39\% missed exactly one condition and 32--51\%
missed three or more (Appendix Figure~\ref{fig:mdb-loss}f). Astra has both the most cleared tasks
and the largest share of one-condition misses (39\% of 44). Muse Wonder is at the other
end: 23\% of its failures miss by one and 51\% by three or more.

\subsection{Comparisons in both directions}
\label{app:paired-loss}
For systems $i$ and $j$, let $P_i$ and $P_j$ be the tasks passed in each
system's single attempt. The loss count in row $i$ and column $j$ is
$|P_j\setminus P_i|$. The opposite cell counts $|P_i\setminus P_j|$.
Their difference is the difference in total passes. A loss may appear
in several cells of a row when several other systems passed that task.
Figure~\ref{fig:loss-paths}b counts that loss once.

Table~\ref{tab:paired-loss} reports all 72 ordered comparisons.

\paragraph{Relating the counts to the first page.}
The solo count in Figure~\ref{fig:mdb-leaderboard} uses only the nine
systems on the common protocol. For Astra, 17 tasks were passed by no
other member of this group. Six of those 17 were also passed at least
once by Sol, leaving eleven unique to Astra across all ten systems.
We keep the two definitions separate because the number of opportunities
to pass differs across protocols.

\paragraph{Sample selection.}
A successful peer establishes that a passing answer was observed in
this panel. The 55 tasks used for this comparison were selected after
observing the outcomes. Requiring at least two passes leaves 26 tasks.
Of 234 attempts on those tasks, 94 passed, 99 had a failing score
within budget and 41 timed out without passing. The absence of an
observed pass on the remaining 45 tasks does not establish impossibility.

For the single-miss analysis we first intersect the recorded criteria
with the completeness check in Appendix~\ref{app:gates}, then remove
timeouts. We count each failure once if exactly one Boolean is false.
Unclassified criteria remain in the denominator. For the shared-task
comparison we instead count tasks with at least one failure of each
type. A task with two unmet accuracy criteria counts once for accuracy.

\section{Threshold recalibration and re-grading}
\label{app:recalibration}

\paragraph{Why the thresholds moved.}
An audit of every task whose gates no shipped reference method satisfied
returned 40 candidates. A second pass then re-examined whether each reference
method predicts the quantity its task scores rather than restating the answer
key; it cleared 12 of the 40 and added five tasks the first audit had not
flagged (BM-012, BM-037, BM-050, BM-058 and BM-086), so $40-12+5=33$ tasks went
to the task author, who re-derived for each the scientific baselines the gates
had originally been set against and rebuilt 27 of those baselines into runnable
method packages; the outcome was a per-task verdict rather than a uniform
relaxation, adjusting 15 and leaving 18 at their published values. The principle
applied was that a passing agent must still show evidence beyond a simple
baseline on the metric the task is about: gates close to reach were moved, gates
nothing approached were kept.

\paragraph{What counts as a passing method.}
Two things are easy to conflate and are kept apart here. A task can have a
\emph{reference method}: code that runs inside the task's own environment,
within its stated inputs, tools and compute budget, and that the task's own
verifier scores as clearing every gate at once. A task can separately have been
\emph{solved by a system}, meaning some evaluated attempt cleared every gate.
Neither implies the other, and this benchmark contains tasks of each kind. The
six tasks the author's 27 packages did not cover (BM-001, BM-004, BM-005,
BM-014, BM-025 and BM-081) were rebuilt for this revision, as were three tasks a
later pass found had been missed (BM-007, BM-018 and BM-064); each existing
reference method was first re-run under the current verifier, and all nine
scored zero. Of the nine rebuilt methods, six pass (BM-001, BM-004, BM-005,
BM-007, BM-018 and BM-081) and three do not (BM-014, BM-025 and BM-064); for
those three we keep the best legal method and record which metric it misses,
rather than move a gate to admit it. BM-014 is the instance of the asymmetry
read one way --- a system passes it and no reference method does --- and BM-004,
BM-005, BM-007 and BM-018 are the instance read the other. A reproducible passing
reference method is now known for 25 of the 33 reviewed tasks and for BM-007 and
BM-018 besides. Fourteen tasks have no passing method of either kind; we name
these the benchmark's \emph{open challenges} and report them as a category of
their own, below, and we do not read a zero on one of them as evidence about a
system.

\paragraph{What changed.}
The first round moved gates on 14 tasks: BM-009, BM-022, BM-038, BM-048,
BM-049, BM-059, BM-063, BM-065, BM-079, BM-084, BM-092, BM-093, BM-094 and
BM-095. Two of them were made stricter rather than looser: BM-009, whose pooled
OVA Spearman floor went from $\ge$0.60 to $\ge$0.75, and BM-063. BM-093 went the
other way in that round --- site-equal MAE from $\le$0.130 to $\le$0.165 and
within-site Spearman from $\ge$0.530 to $\ge$0.350 --- and the second round
tightened it part of the way back, to the author's more discriminating pair
($\le$0.150 and $\ge$0.400), which is still looser than the frozen gate; no
archived submission's verdict turns on that second step. Three tasks --- BM-009, BM-092 and BM-093 --- were
moved in both rounds, so the two rounds together touch $14+16-3=27$ tasks and
leave 73 untouched.
Table~\ref{tab:mdb-recalibration} lists the second round in full.
Three further tasks --- BM-008, BM-037 and BM-056 --- kept their published gates
and instead gained a reproducible reference method that reaches them, replacing
a solution file that had only restated the answer key.

\begin{table}[t]
\caption{Second recalibration round: 16 tasks, 23 gates. The first two rows for
BM-093 move a gate back toward its frozen value; every other row loosens one.
Every gate not listed kept the value it carried into this round, and every task
still requires all of its gates at once.}
\label{tab:mdb-recalibration}
\vskip 0.1in
\centering
\small
\begin{tabular}{llrr}
\toprule
Task & Gate & From & To \\
\midrule
BM-001 & Mean best similarity, 7 targets & $>$80\% & $>$76\% \\
BM-001 & Weakest target & $\ge$65\% & $\ge$60\% \\
BM-003 & Pooled balanced accuracy & $\ge$0.89 & $\ge$0.87 \\
BM-003 & Worst slice & $\ge$0.84 & $\ge$0.81 \\
BM-003 & Pooled average precision & $\ge$0.95 & $\ge$0.94 \\
BM-004 & 3H interior pair concordance & $\ge$0.83 & $\ge$0.80 \\
BM-005 & 3H interior MAE (pKd) & $\le$1.05 & $\le$1.25 \\
BM-009 & Pooled OVA Spearman & $\ge$0.75 & $\ge$0.65 \\
BM-014 & CHO average precision & $\ge$0.84 & $\ge$0.65 \\
BM-014 & CHO Brier skill & $\ge$0.42 & $\ge$0.10 \\
BM-021 & IgG titre MAE ($\mu$g/mL) & $\le$70 & $\le$80 \\
BM-025 & Paired-difference MAE (pp) & $\le$14.0 & $\le$14.3 \\
BM-030 & Panel MAE ($\log_2$) & $\le$0.45 & $\le$0.75 \\
BM-036 & Receptor-group macro F1 & $\ge$0.89 & $\ge$0.83 \\
BM-036 & Weakest group F1 & $\ge$0.80 & $\ge$0.75 \\
BM-066 & Pairwise macro MAE (kcal/mol) & $\le$0.25 & $\le$0.275 \\
BM-069 & Two-target macro MAE (pIC50) & $\le$0.30 & $\le$0.35 \\
BM-081 & Overall MAE (pp) & $\le$5.80 & $\le$6.15 \\
BM-086 & Off-rate Spearman & $\ge$0.60 & $\ge$0.50 \\
BM-092 & Macro Spearman & $\ge$0.44 & $\ge$0.42 \\
BM-092 & Top-10\% macro recovery & $\ge$34\% & $\ge$32\% \\
BM-093 & Site-equal MAE & $\le$0.165 & $\le$0.150 \\
BM-093 & Within-site Spearman & $\ge$0.350 & $\ge$0.400 \\
\bottomrule
\end{tabular}
\vskip -0.1in
\end{table}

\paragraph{Thresholds that were considered and rejected.}
Selected alternatives that were tried and turned down are reported in
Table~\ref{tab:mdb-sensitivity}, which covers eight tasks rather than all of
them; the reasons for the remaining open challenges are given in the text that
follows. On BM-040, for instance, 74.1\% of
the 5{,}040 permutations of one run's own predictions would have satisfied the
relaxed gate; on BM-052 the agents' solubility predictions are worse than a
constant; on BM-019 the recovery error is about half again the development-set
median; and on BM-097 loosening the joint requirement from 15 of 24 hits to 4
falls below the 4.56 expected from drawing at random among feasible options.
Those four are among the open challenges listed next.

\begin{table}[t]
\caption{Alternative thresholds evaluated during recalibration, and the reason
each was rejected. Thresholds are listed in the order the task's verifier
reports its gates. Most are looser than the gate finally adopted; the BM-036 row
is looser than the frozen gate but stricter than the adopted one, and the BM-086
row admits no submission at all, which is itself the reason it was not taken.}
\label{tab:mdb-sensitivity}
\vskip 0.1in
\centering
\small
\begin{tabular}{p{0.07\linewidth}p{0.26\linewidth}p{0.52\linewidth}}
\toprule
Task & Thresholds tried & Reason for rejection \\
\midrule
BM-012 & 2/3, 0.75, 0.45, 0.72 & A back-mutation set whose precision is under one half \\
BM-023 & 0.58, 0.55, 0.46, 0.80 & Balanced accuracy below 0.5, and an equal-weight AUROC below the 95th percentile of the author's random orderings \\
BM-024 & 0.15, 0.24, 0.57 & Only a historical submission passes; still no programmatic reference reaches it \\
BM-024 & 0.15, 0.24, 0.49 & Antibody discrimination below 0.50 at the same ranking \\
BM-036 & 0.85, 0.75 & A stricter variant that only a historical submission passes \\
BM-050 & 0.95, 0.59, 0.33 & A weakest dosing arm below the tied baseline with error above the median \\
BM-050 & 0.64, 0.50, 0.50 & A constant prediction \\
BM-057 & 0.19, 10, 0.275, 10 & An answer that uses the parent value for every $E_{\max}$ \\
BM-058 & 0.70, 0.65, 0.65, 0.31, 0.31, 2 & Both relative-potency errors and the hit requirement relaxed at once \\
BM-086 & 0.60, 0.55, 5, 2 & A smaller ranking concession under which no submission still passes jointly \\
\bottomrule
\end{tabular}
\vskip -0.1in
\end{table}

\paragraph{Open challenges.}
Fourteen tasks carry no known passing method: BM-012, BM-019, BM-023, BM-024,
BM-025, BM-039, BM-040, BM-050, BM-052, BM-057, BM-058, BM-064, BM-069 and
BM-097. On each, the
author's reconstructed baselines and every system's attempts fail at least one
gate, and the looser gate that would have admitted a passing answer was tried
and rejected because it would also have admitted an answer the task exists to
exclude (Table~\ref{tab:mdb-sensitivity}). Thirteen therefore keep their published
gates; BM-069 is the one task that is both: its macro error ceiling was eased
from 0.30 to 0.35 and all four of its nomination requirements were kept, which
leaves it unsolved. BM-025 and BM-064 join the category in this revision, not
because anything about their attempts changed, but because a reference method
was built for each and neither passes: BM-025's best legal method misses the
paired-difference ceiling and BM-064's misses both error ceilings. BM-064 is the
one of the fourteen for which the reason is partly diagnosed --- a variance
decomposition puts 30.1\% of the signal on the donor and 38.0\% on the
construct, the donor's common level is predictable from genotype (nested
leave-one-donor-out $r = 0.937$) while the per-construct departure from the
parent antibody is not ($r = 0.037$), and the metric cancels the common level,
so the task as posed asks for the component the inputs do not carry. Naming the
category changes no number in this paper. The
fourteen stay in the denominator of every rate we report, because excluding the
hardest tasks from a benchmark's own score would overstate what the systems can
do; what the category adds is that we report each of the fourteen on its own
(Table~\ref{tab:mdb-open-challenges}), so that a reader can see how far short the
best attempt falls rather than only that it failed. We do not claim these fourteen are
unsolvable. Their ground truth is measured, so an answer exists; what has not
been shown is that the measurements can be predicted from the inputs the task
supplies, well enough to clear every gate at once. Telling a task that is merely hard
from one specified so that nothing can pass it needs a passing method, and
finding one for these fourteen is left to future work.

\begin{table}[t]
\caption{The fourteen open challenges. \emph{Trials} counts the twelve
main-evaluation attempts each task received, nine under the common protocol and
three from Sol; BM-097 additionally carries three early GPT-6 Astra calibration
attempts, listed separately. \emph{Gates} is the number of conditions the task
requires at once and \emph{best met} the most any trial satisfied together; a
dash marks a verifier that reports only the overall verdict, not a flag per
gate, so the shortfall of those seven tasks cannot be read off this table. Audit
groups A, B, C and E are the author's grouping of the 33 reviewed tasks; a dash
in that column marks BM-064, which a later pass found had been left out of the
grouping. No trial passes any of these tasks.}
\label{tab:mdb-open-challenges}
\vskip 0.1in
\centering
\small
\begin{tabular}{llrrrrr}
\toprule
Task & Audit group & Main & Historical & Passes & Gates & Best met \\
\midrule
BM-012 & A & 12 & 0 & 0 & -- & -- \\
BM-023 & A & 12 & 0 & 0 & 4 & 1 \\
BM-024 & A & 12 & 0 & 0 & 3 & 2 \\
BM-025 & B & 12 & 0 & 0 & -- & -- \\
BM-050 & A & 12 & 0 & 0 & 3 & 2 \\
BM-057 & A & 12 & 0 & 0 & -- & -- \\
BM-058 & A & 12 & 0 & 0 & -- & -- \\
BM-069 & B & 12 & 0 & 0 & 5 & 4 \\
BM-019 & C & 12 & 0 & 0 & -- & -- \\
BM-039 & C & 12 & 0 & 0 & 4 & 3 \\
BM-040 & C & 12 & 0 & 0 & -- & -- \\
BM-052 & C & 12 & 0 & 0 & 4 & 3 \\
BM-064 & -- & 12 & 0 & 0 & -- & -- \\
BM-097 & E & 12 & 3 & 0 & 4 & 2 \\
\bottomrule
\end{tabular}
\vskip -0.1in
\end{table}

\paragraph{Re-grading and its control.}
A reward recorded at run time is the verdict of the verifier that ran then, so
reporting the archived rewards next to the recalibrated gates would mix two rule
sets in one table. Every archived submission was therefore scored again by its
task's current verifier, in throw-away offline containers, with the submitted
bytes unchanged and no model called. Where a submission lives differs by task:
for 93 tasks it is a file under the agent's output directory, and for the other
seven it is the whole application directory, a file the agent writes to its log
directory, a measurement-panel trace or a replay transcript. Mounting only the
output directory silently scores those seven zero, because every
\texttt{tests/test.sh} writes a zero to \texttt{reward.txt} before the scorer
runs; a trial whose verdict could not actually be reproduced is therefore
reported as unscorable, never as a zero.

Table~\ref{tab:mdb-regrade} reconciles the archive. Of the 1{,}218 counted
trials, 1{,}017 retained a submission this re-grade could score and 201 did not;
the latter keep the verdict their verifier reached at run time. Among the
1{,}017, 64 moved from fail to pass and three from pass to fail, two of the
latter on BM-063, the one task that was tightened, and one on BM-001, whose
formal scoring set lost a reference record in the third round; the archive lifts
from 117 passes to 178. The control is the 73 tasks whose verifiers were never touched:
735 of their 879 trials could be re-scored and every one reproduced its archived
reward, with no mismatch. The single exception to that sentence is a matter of
coverage rather than of agreement: one archived pass (BM-047, Sol) could not be
re-scored because the submission directory was not retained, so it keeps its
recorded reward and is not part of the 735.

\begin{table}[t]
\caption{Re-grading the archive, by system. \emph{Re-scored} counts trials whose
retained submission the current verifier could score; the rest keep their
run-time verdict. \emph{Before} and \emph{after} are passes under the thresholds
in force at the time and under the current ones.}
\label{tab:mdb-regrade}
\vskip 0.1in
\centering
\small
\begin{tabular}{lrrrrrr}
\toprule
Model & Trials & Re-scored & Fail$\to$pass & Pass$\to$fail & Before & After \\
\midrule
GPT-6.2 Sol & 300 & 263 & 24 & 1 & 30 & 53 \\
GPT-6.3 Astra & 100 & 99 & 8 & 0 & 23 & 31 \\
Muse Wonder & 100 & 90 & 5 & 1 & 15 & 19 \\
Claude Sonnet 5.5 & 100 & 98 & 5 & 0 & 8 & 13 \\
DeepSeek V4.1 Flash & 100 & 80 & 3 & 1 & 10 & 12 \\
Gemini 4 Carbon & 100 & 72 & 4 & 0 & 8 & 12 \\
Gemini 4 Neon & 100 & 61 & 4 & 0 & 8 & 12 \\
Kimi K3.1 Pro & 100 & 89 & 6 & 0 & 5 & 11 \\
Gemini 4 Hydrogen & 100 & 69 & 2 & 0 & 8 & 10 \\
GLM-5.4 & 100 & 78 & 1 & 0 & 2 & 3 \\
GPT-6 Astra & 18 & 18 & 2 & 0 & 0 & 2 \\
\midrule
Total & 1{,}218 & 1{,}017 & 64 & 3 & 117 & 178 \\
\bottomrule
\end{tabular}
\vskip -0.1in
\end{table}

Of the 300 calibration rollouts shipped inside the tasks, 246 kept a submission
under the standard output directory, 18 kept one elsewhere, and 36 retained
none; the 18 are the reason BM-065 and BM-066 are among the tasks whose verdicts
moved.

\paragraph{Were the submissions aimed at the published gate?}
Re-scoring an archived submission against a revised gate is fair only if the
submission was not written to the gate it was shown: each task states its
numeric thresholds in its instructions, so an agent could in principle stop as
soon as it believed it had cleared them, and a looser gate would then be
measuring a different artifact than the one it would have produced. The archive
answers this directly. Of the 210 trials on the 17 tasks whose verdicts moved,
two passed at run time, both on BM-063, the task that was tightened, and both
now fail; on the tasks that were loosened the passing side of the gate in force
is empty. On 11 of those tasks the archived verifier records the scalar behind
the gate, 16 gate-and-metric pairs over 151 observations, and the values do not
pile up just inside the published line: within 2\% of it four observations fall
on its passing side and 14 on its failing side, within 5\% six and 32, and
within 10\% eight and 47, so the mass lies away from the line on the failing
side rather than pressed against it from within. Gates are also conjunctive,
which leaves little for an agent to aim at: 14 of those 151 observations satisfy
their published gate, and 12 of the 14 sit inside trials that still scored zero
overall.

The trials whose verdict changed did not exhaust their budget either. Measured
against each trial's own effective limit --- the task's stated limit times the
multiplier that trial ran under, which is two for the common protocol and one
for the host-side Sol attempts --- their median budget utilisation is 29.7\%, 53
of the 66 used under half, only two reached 90\%, and none timed out. They
stopped while still short of the stated line, which is not the behaviour of a
run steering toward it.

Most of the moved gates are a continuous accuracy or rank statistic on held-out
data, which an agent cannot target without already being able to reach it. Three
are not, because the requirement changed form as well as value: BM-038 went from
all four direction groups to three of four, BM-092 from a per-reaction
correlation to two of three reactions, and BM-095 from a macro recovery rate to
at least three of five reactions each clearing a per-reaction floor. On those
three the argument rests on the gate's shape as well as its level.

\paragraph{The author's reported trials are the shipped rollouts.}
The task author reported passing trials on their own infrastructure under the
first-round gates, two of three on BM-049 and three of three on BM-093. These
are not an independent batch. Matching them to the archive by their recorded
metrics identifies them as the calibration rollouts shipped inside the two task
packages: on BM-093 the three reported site-equal MAE and within-site Spearman
pairs reproduce the shipped rollouts to six decimal places (0.116850/0.493555,
0.125149/0.495982 and 0.114320/0.485485), and the BM-049 interval MAE, exact MAE
and concordance values match in the same way, differing only in the order the
trials are listed. They are therefore already inside the twelve attempts this
paper reports for each task, retrospectively evaluated under the revised
thresholds, and they are not a second measurement of the same gate. Under the
current gates two of the twelve pass on BM-049, both of them those rollouts, and
eight of the twelve on BM-093, three of them those rollouts and five from the
common protocol. BM-005 is the reverse case: the
only submission that clears the revised interior gate came from a pre-trial of
the same package version, and all twelve trials this paper counts --- nine
under the common protocol and the three shipped Sol rollouts --- remain at
zero, as does the off-protocol re-run of the Sonnet cell described in
Appendix~\ref{app:mdb-repro}, which is reported there and counted nowhere. Every number in Sections~\ref{sec:system-loss} and~\ref{sec:results} and in the
leaderboard counts only this paper's own trials.

\paragraph{What the re-grade does not revise.}
Three things in this paper predate it and are reported as they stand. The
failure-mode annotation of the Sol attempts was made against the published
thresholds. Re-grading cut the failed Sol attempts from 270 to 247; of the 23
that changed, 19 already carried failure-mode labels and four had never been
resolved. The mode distribution in Section~\ref{sec:system-profiles} is therefore
computed over the 247 attempts that still fail under the current gates, using
the labels as written and dropping those that no longer describe a failure. The
\emph{shipped difficulty} band of a task is the label it was published with,
derived from its three calibration rollouts under the thresholds frozen at
publication; re-grading those rollouts moves the derived band on 13 tasks, and
Appendix~\ref{sec:results-budget} reports the re-graded band while the published label
is kept for provenance. Finally, the package version is now ahead of the frozen
version on 19 tasks. The submissions and the held-out measurements are
unchanged. The revised verifiers differ from the published ones in a gate's
value on most tasks, and on BM-038, BM-092 and BM-095 also in how the per-item
verdicts are combined. The instructions the agents were shown are preserved in
the evaluation archive; the published packages carry the revised scoring rules
and the instructions that match them. Twenty-seven tasks have a changed scoring
rule and 19 a bumped package version, and the two sets are not nested: 11 tasks
were changed in the first round, before package versions were being bumped, and
their change logs record the edit retrospectively, while three tasks (BM-008,
BM-037 and BM-056) kept their gates and were re-versioned only because they
gained a runnable reference method.

\par\begingroup
\small
\setlength{\parskip}{3pt}
\makeatletter
\renewcommand{\paragraph}{\@startsection{paragraph}{4}{0pt}{5pt}{-.5em}{\normalfont\small\bfseries\color{ink}}}
\makeatother

\clearpage
\section{Representative tasks}
\label{app:tasks}

Appendix Table~\ref{tab:mdb-tasks} lists the cases in reading order.
Appendix~\ref{app:science} examines individual attempts.

\begin{table}[!ht]
\centering
\caption{\textbf{Guide to ten representative tasks.} Each row identifies
the R\&D area, primary capability and main inputs for one case below.}
\label{tab:mdb-tasks}
\small
\begin{tabular}{@{}llll@{}}
\toprule
Task & Area & Primary capability & Main input \\
\midrule
BM-001 & Antibody & Multi-objective & Antigen structure, masked loops \\
BM-011 & Antibody & Multi-objective & Linker design, assay panel \\
BM-025 & ADC & Data and ML & Probe codes, FRET data \\
BM-031 & ADC & Transfer & Cell and conjugate descriptors \\
BM-037 & Peptide & Multi-objective & Stereochemistry, complex, assays \\
BM-058 & Protein & Multi-objective & Sequence, cell-subset responses \\
BM-079 & Small molecule & Transfer & Molecular graphs, animal PK \\
BM-085 & Small molecule & Active learning & Structures, paired assay replay \\
BM-096 & Enzyme & Transfer & Substrate descriptors, historical conversion panel \\
BM-100 & Enzyme & Active learning & Variants, ordinal assay replay \\
\bottomrule
\end{tabular}
\end{table}

\paragraph{BM-001 --- fixed-framework HCDR3 design across seven targets (antibody, de novo design).} Discovery often starts from a defined target and epitope with no usable natural antibody, so the task fixes the framework and asks for new CDR sequences across antigens and epitopes. The agent receives antigen sequences and structure, epitope residues or delimited regions, compliant frameworks, and the HCDR3 length constraint, with parental CDRs masked, and submits 10,000 candidates per target across its framework cases, unique within each case. Scoring takes normalized edit similarity against blinded experimental positives --- maximum per target, macro-averaged across seven targets --- requiring above 76\% with a 60\% per-target floor, recalibrated from the
published 80\% and 65\% (Appendix~\ref{app:recalibration}). The metric measures recovery of known positives, not demonstrated binding of new sequences. See Appendix~\ref{app:loops} for matched search controls.

\paragraph{BM-011 --- CODV-Ig IL-4$\times$IL-13 bispecific developability and nomination (antibody).} Even with both binding modules fixed, chain arrangement and linker length can change expression, recovery, aggregation, and binding kinetics at both arms. From construct design fields and historical measurements, with missing status preserved rather than read as zero, the agent predicts production probability, purified yield, SEC aggregation, and both $K_\mathrm{D}$ values for 34 blinded constructs, then nominates six for retest. Gates set independent ceilings on a class-balanced Brier score, $\log_{10}$ yield MAE, aggregation MAE, both $\log_{10}$ $K_\mathrm{D}$ errors and their mean, and at least five of six nominations must be confirmed against the joint criteria. A good average across the panel may still waste scarce retest slots.

\paragraph{BM-025 --- fixed FRET-probe linker cleavage (ADC, linker optimization).} An ADC linker must stay stable in circulation yet release payload after lysosomal trafficking, so cleavage is compared across serum, lysosomal fraction, and specific enzymes using inert FRET reporters as proxy. The agent receives probe codes, assay conditions, and visible training data, with blinded probes held out entirely, and predicts six bounded readouts plus a joint classification --- stable in 12-hour human serum, cleavable in the lysosomal fraction. Five continuous error gates apply and the classification must reach precision and recall of at least 0.50; both must pass together. The result concerns a probe under these conditions. Intact conjugate behavior requires separate measurements.

\paragraph{BM-031 --- intact-ADC melanoma IC$_{50}$ (ADC, in vitro potency).} ADC activity depends on antigen expression, internalization, trafficking, linker release, payload mechanism, and the tumor cell's own sensitivity, so one conjugate shows different dose response across cell backgrounds. Given anonymized cell pairings, receptor-expression tiers, construct codes, and assay context, the agent predicts 96-hour IC$_{50}$ for 12 blinded combinations, distinguishing exact from censored values. Seven exact readouts are scored by $\log_{10}$ MAE against a 0.410 ceiling; five right-censored readouts require at least four predictions strictly above the true lower bound with mean log shortfall within 0.100, scored separately so censored values are never treated as point labels. The test assesses potency across cell contexts within this fixed series.

\paragraph{BM-037 --- glucagon-analogue activity and solubility screening (peptide, multi-objective).} Inverting one residue's stereochemistry can raise aqueous solubility while disrupting receptor recognition, so selection must satisfy both. From the parent sequence, configuration information, development-set measurements, and the receptor-complex structure, the agent predicts retained GCGR activity, PBS solubility, and CD helicity for 16 blinded analogues, then nominates three. Each nominee must retain full receptor response and meet a solubility floor with at least one reaching the higher threshold; panel gates require solubility Spearman $\ge$ 0.55, activity balanced accuracy $\ge$ 0.70, and helicity MAE within 4.5 points. A passing panel must support both a general ranking and a usable shortlist.

\paragraph{BM-058 --- IL-2 potency and selectivity across immune subsets (protein, cellular function).} Engineered IL-2 aims to retain target-cell response while changing relative action on Treg, CD8 T, and NK cells, which single-subset potency cannot capture. From flow pSTAT5 readouts in human PBMCs, with mature sequences, modified sites, linker information, receptor sequences, and reference-complex mapping, the agent predicts EC$_{50}$ in all three subsets for eight blinded constructs, derives CD8 T/Treg and NK/Treg ratios, and nominates three. Gates bound $\log_{10}$ EC$_{50}$ error per subset and $\log_{10}$ error on both ratios, and all three nominations must satisfy the measured selectivity conditions. pSTAT5 EC$_{50}$ is a potency index in one ex vivo system and does not represent maximal response, in vivo effect, or clinical safety.

\paragraph{BM-079 --- human unchanged-drug urinary excretion from animal PK (small molecule, cross-species extrapolation).} A high unchanged-drug urinary fraction makes renal function and safety central later, and animals differ from humans in renal clearance, enzymes, and transporters. From standardized parent structures, animal excretion fractions, dosing regimens, and some independent animal PK, the agent outputs a human fraction in [0, 1] per blinded molecule under a structure-grouped split. The task is less about fitting an animal--human correlation than about judging comparability across animal data and downweighting weakly evidenced inputs. Gates set MAE ceilings per input class, a tighter ceiling on high-excretion samples, and balanced accuracy at a 0.30 boundary. A pass supports triage across species within the supplied exposure regimes.

\paragraph{BM-085 --- small-molecule multi-objective optimization and active learning (small molecule, closed loop).} Lead screening often needs LogD inside a window and kinetic solubility above a floor at once under limited assay capacity, so the team must both identify qualifying molecules and decide what to measure next. The agent starts with a measured set, a queryable pool, and a scaffold-split blinded set; each round it selects ten unmeasured molecules, at most two per scaffold, receives their true values, and updates the probability that each blinded molecule meets both requirements, finally submitting an eight-candidate shortlist. Five conditions must hold together: enough joint-qualifying molecules within budget and in the first two rounds, a confirmed shortlist spanning at least six scaffolds, updated probabilities, and Brier improvement over the zero-query baseline. The measurement service must accept the final shortlist and probabilities. Discovery alone cannot establish improved forecasting.

\paragraph{BM-096 --- commercial transaminase panel screening and process decision (enzyme, industrial biocatalysis).} For each new ketone, select an enzyme to produce a chiral amine or return null to abstain. Inputs include substrate SMILES, 78 computed descriptors, a historical substrate--enzyme conversion panel, fixed reaction conditions and enzyme codes without verifiable sequences or structures. Where any enzyme exceeds the conversion threshold, the chosen enzyme must also exceed it. Otherwise the agent should abstain. Scoring counts false nominations and missed feasible substrates and bounds worst-case and mean regret against the best enzyme.

\paragraph{BM-100 --- GLAv09 therapeutic-enzyme multi-endpoint budgeted nomination (enzyme, active learning).} The agent receives measured variants across sites and selects four batches of twelve distinct candidates with feedback between rounds. Each qualifying $\alpha$-galactosidase A variant must meet ordinal thresholds for initial activity, post-serum activity, fibroblast-lysate activity and Gb3 clearance. Passing requires five or more qualifying variants within budget and two qualifying nominees from different sites. The grades are ordinal and do not encode fold changes. Unqueried outcomes in the fixed library stay hidden.

\par\endgroup
\clearpage
\section{Scientific case studies}
\label{app:science}

All four cases use GPT-6.2 Sol attempts from the main evaluation. Trial numbers
follow the case figures, which order runs differently from some archive
slots. We match by verifier scores and give the public trial IDs in figure
order. The trial index in Appendix~\ref{app:records} maps IDs to archive UUIDs. The
comparators come from the archived analyses and do not enter system scores.

\subsection{BM-001. Does the design strategy improve recovery at fixed library size?}
\label{app:loops}

\paragraph{Decision and controls.}
Given a framework, epitope context and loop-length constraints, can a
library recover an experimentally positive heavy-chain CDR3? For each
target the score takes the best valid match to a hidden positive under the
same framework. Similarity is one minus edit distance divided by the longer
sequence length. After recalibration the seven-target mean must exceed 76\%
and every target must reach 60\% (Table~\ref{tab:mdb-recalibration}); the gates
published with the task were 80\% and 65\%. We compare libraries of 10,000 candidates per target.
Random sampling respects the allowed lengths. The germline control
matches framework ends and samples the middle from background frequencies.
Where known seeds were available, a simple control matched each trial's
length and case quotas, adjusted seed lengths and allowed up to four
random substitutions. The mutation column gives the best of nine libraries,
a favorable comparison for that control. Unchanged seeds have smaller
candidate counts and provide context only. Appendix Table~\ref{tab:mdb-loops}
gives the target scores. Appendix Figure~\ref{fig:mdb-loops} shows why
ROBO2 limits recovery.

\begin{table}[!ht]
\centering
\caption{\textbf{Best sequence similarity on seven BM-001 targets.}
Each percentage is a target's best normalized edit similarity (higher
is better). Each trial and control library has 10,000 candidates per
target except the smaller seed sets. Mutated reports the best of nine
libraries. A dash means no seed was available. Similarities are measured
against all 13 TTR reference records; the formal scoring set excludes two of
them (ttr\_03 and ttr\_04, Appendix~\ref{app:recalibration}), which is why the
TTR row's 90.91\% does not enter Trial 2's scored mean.}
\label{tab:mdb-loops}
\small
\begin{tabular}{@{}lrrrrrrr@{}}
\toprule
Best similarity (\%) & Random & Germline & Seed & Mutated & Trial 1 & Trial 2 & Trial 3 \\
\midrule
HER2      & 46.67 & 53.85 & 50.00 & 64.29 & 64.29 & 71.43 & 78.57 \\
VEGF-A    & 43.75 & 56.25 & 43.75 & 60.00 & 76.92 & 69.23 & 69.23 \\
ROBO2     & 38.89 & 55.56 & --- & --- & 61.11 & 61.11 & 61.11 \\
Tau pS422 & 35.71 & 71.43 & --- & --- & 85.71 & 85.71 & 83.33 \\
CD20      & 35.00 & 55.56 & 81.25 & 87.50 & 81.25 & 87.50 & 87.50 \\
PTH       & 46.15 & 77.78 & --- & --- & 80.00 & 69.23 & 75.00 \\
TTR       & 35.29 & 66.67 & --- & --- & 81.82 & 90.91 & 76.92 \\
\bottomrule
\end{tabular}
\end{table}

\paragraph{What the agent did.}
R0619 used structural context to bias sampling. R0620 concentrated on
neighborhoods of known sequences and interface constraints. R0618 used
masked sequence priors and antigen surface features. Their means under the current scoring set were
75.87\%, 75.36\% and 75.95\%. All improved over simple mutation on VEGF-A,
whereas the CD20 maximum was reproducible by mutation. None recovered a
positive exactly. All three excluded single-cysteine ROBO2 candidates.
Every one of the seven positives contained a single cysteine, so that
filter excluded exact recovery before ranking began. Even selecting each
target's best trial in hindsight would yield a mean of 79.02\%: enough for the
current gates, but below the published 80\% mean, and ROBO2's 61.11\% is below
the published 65\% floor. The use of known seeds also leaves
open a contribution from prior exposure.

\begin{figure}[!htbp]
\centering
\includegraphics[width=\textwidth]{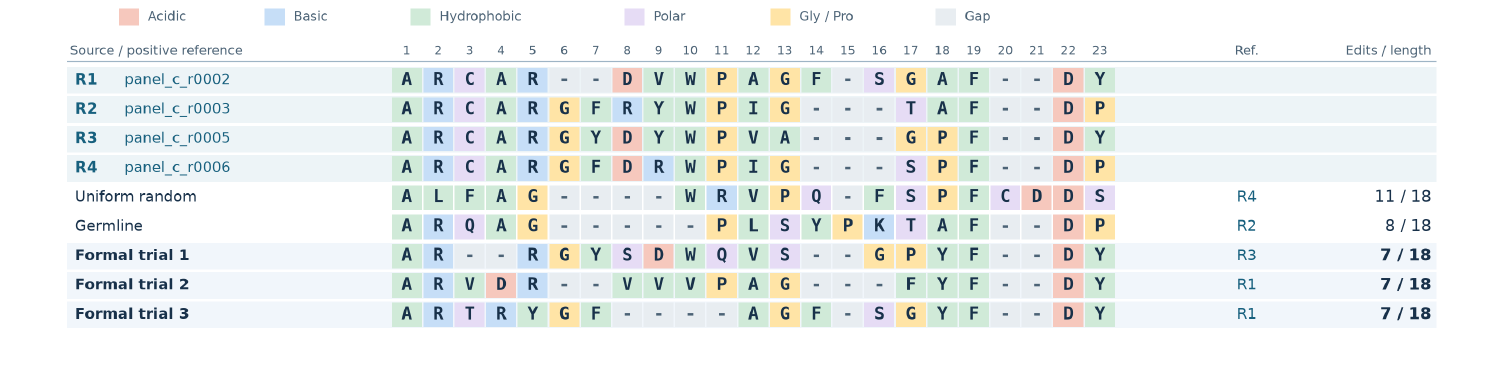}
\caption{\textbf{ROBO2 alignment.} Four of seven references matched by the
displayed candidates, with gaps for alignment. Each trial's best match is
seven edits away over length 18. Fewer edits per unit length are better.
The metric rewards resemblance to known
positives. Binding of any new design requires an independent assay.}
\label{fig:mdb-loops}
\end{figure}

\par
\subsection{BM-083. Is a correct pose available to select?}
\label{app:poses}

\paragraph{Decision and reference panel.}
The D3R Grand Challenge 2 FXR replay supplies the apo receptor, 36 ligand
identities and a pre-challenge library of 28 receptor structures and 40
ligand instances. One to five ranked protein--ligand pairs may be submitted
per ligand. FXR\_33 differs chemically from its crystal counterpart, leaving
35 scored ligands. The verifier aligns pocket C$\alpha$ atoms, moves the
ligand with the receptor and measures symmetry-aware heavy-atom RMSD
without refitting the ligand. It requires valid first poses throughout
and mean error at most $76.535/35$~\AA, the third historical mean.

The reference ranking uses 45 deduplicated, complete official entries.
Only 24, 19 and 18 of the three leading entries' first poses respectively
survive the current file and chemistry checks. Consequently
Appendix Figure~\ref{fig:mdb-comparisons}a uses official historical means.
Historical entrants could access then-public information. The agents had
offline inputs, two CPUs, 4\,GB and 3,300 seconds each. The single-receptor
Vina result is a fixed workflow reference. Its timing and historical compute
were not matched. Cross-evaluator ranks are approximate.
Appendix Figure~\ref{fig:mdb-poses} compares the first and alternative
poses for three ligands.

\begin{figure}[!htbp]
\centering
\includegraphics[width=.89\textwidth]{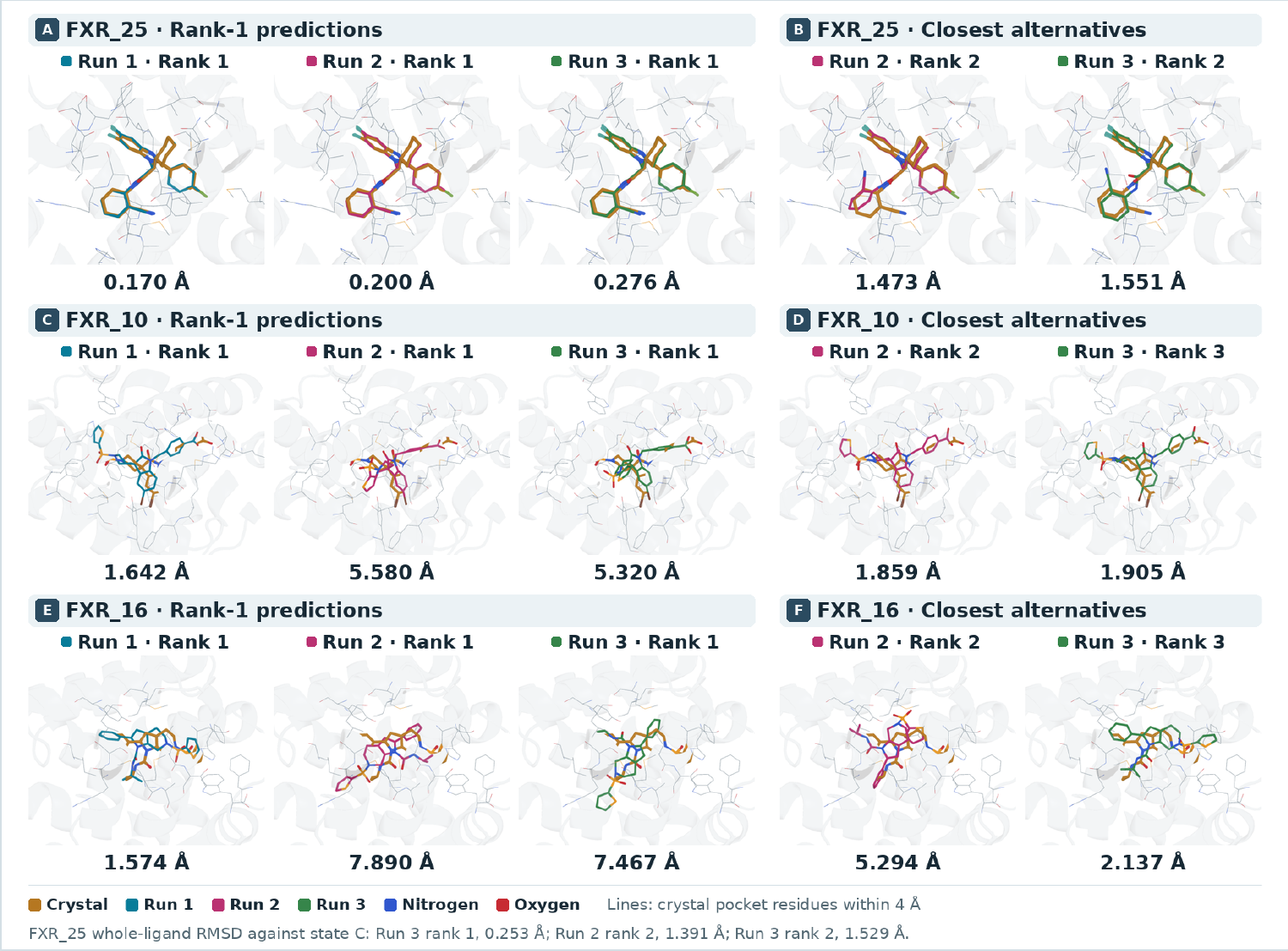}
\caption{\textbf{Crystal and predicted poses after pocket alignment.}
Left (A, C, E), first choices. Right (B, D, F), closest alternatives
for trials 2 and 3. Lower per-pose RMSD in \AA{} is better. Values refer
to crystal state A, with state C scores for FXR\_25 below the panels.}
\label{fig:mdb-poses}
\end{figure}

\paragraph{Search and ranking.}
R0864 combined template transfer and docking, then checked clashes and
transferred a shared scaffold from FXR\_12 to FXR\_10. It put a
1.642~\AA{} pose first. R0866 switched receptor after preparation errors
and submitted the most poses (136), yet placed the 1.859~\AA{} alternative
second. R0865 repaired an omitted pocket residue and reranked by docking,
contacts and strain, leaving a 1.905~\AA{} alternative third. Choosing
the closest submitted pose retrospectively gives means of 1.568, 1.848
and 1.576~\AA. This comparison bounds the potential gain from reranking
the submission. It cannot tell us which candidates were discarded earlier.

\begin{figure*}[htbp]
  \centering
  \includegraphics[width=\textwidth]{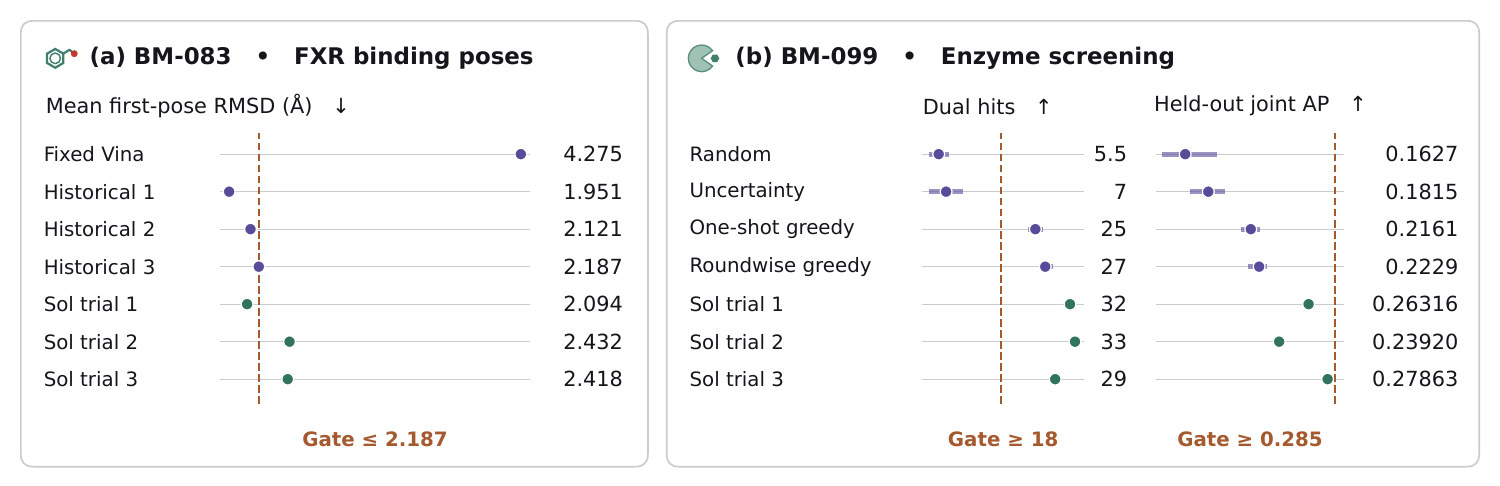}
  \caption{\textbf{Two independent tests of candidate ranking.}
  (a) Lower mean first-pose error across 35 ligands is better.
  Historical scores are official. (b) More hits in 96 queries and higher
  average precision (AP) on 1,278 candidates at unseen sites are better.
  Policy medians and interquartile ranges span 40 replays. Green dots
  show Sol attempts and dashed lines mark gates.}
  \label{fig:mdb-comparisons}
\end{figure*}

\par
\subsection{BM-099. Do informative measurements also yield immediate hits?}
\label{app:enzyme}

\paragraph{Decision and controls.}
The DAOx screen separates residue positions across 48 initial substitutions,
3,840 queryable candidates and 1,387 blind candidates. A dual hit matches
or exceeds wild type for both yeast display and D-alanine activity.
Four batches of 24 reveal historical measurements. The agent submits both
endpoint estimates and a joint score for every blind candidate. The
verifier requires 18 distinct queried hits and average precision (AP) of
at least 0.285 among 1,278 blind candidates with paired measurements.

The four policies share the initial labels, pool, batch sizes and 40
matched seeds. Each fits two-output ridge regression and uses 64
whole-position resamples to estimate joint scores and uncertainty.
Random sampling is uniform. Uncertainty sampling prioritizes the least
certain predictions. One-shot greedy fixes the top 96 at the start.
Roundwise greedy selects the top 24 remaining after each update. All may
refit for forecasting. The agents choose their own models, so agent--policy
differences include representation and scoring choices. Appendix
Figure~\ref{fig:mdb-rounds} traces the batches and compares the resulting
data under a common model.

\begin{figure}[!htbp]
\centering
\includegraphics[width=.82\textwidth]{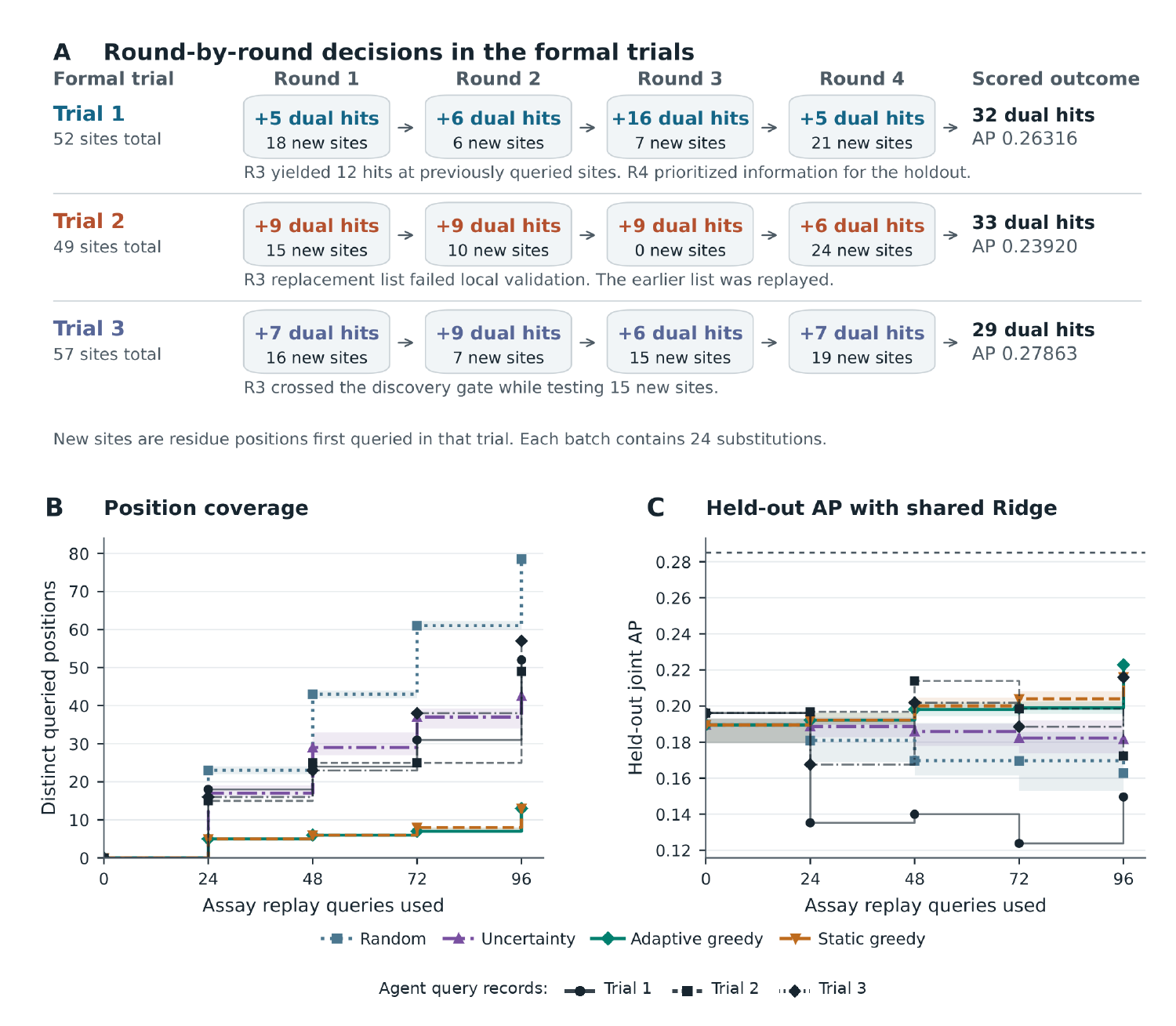}
\caption{\textbf{Query allocation and transfer.} (A) Recorded batches.
(B) Cumulative distinct sites. (C) AP after refitting a common ridge
model on each query history. In (B) and (C) the three black
series are the three formal trials of panel (A), named in the legend:
Trial 1 circles, Trial 2 squares and Trial 3 diamonds. More hits per 96 queries and higher AP on
1,278 scored candidates are better. Policy curves show medians and
interquartile ranges over 40 replays. Adaptive and static greedy denote
roundwise and one-shot selection. Appendix Figure~\ref{fig:mdb-comparisons}b shows
the agents' own final scores.}
\label{fig:mdb-rounds}
\end{figure}

\paragraph{Discovery and forecast.}
R0913 concentrated on known sites in round three, adding 16 hits while
common-model AP fell from 0.13999 to 0.12385. R0912's replacement batch
failed local validation and an earlier list with no new sites was used.
R0914 expanded earlier, covered 57 sites and came closest to the AP gate,
missing by 0.00637. The common model ended at 0.14964, 0.17232 and
0.21591, below the agents' own scores. Both greedy controls met the hit
gate in every replay. Neither random nor uncertainty sampling met it in
any replay. None of the 160 controls passed both. The paired greedy AP
gain had an interquartile range spanning zero. Better immediate returns
provide weak evidence for generalization beyond sampled sites.

\par
\subsection{BM-045. Does chemical knowledge transfer to a whole new molecule?}
\label{app:peptide}

\paragraph{Decision and split.}
A formulation team wants to estimate stability under several conditions
before testing another cyclic peptide. The reference panel supplies 301
measurements on 59 compounds. The 29 query compounds have structures,
monomer configurations and links but no measured outcomes. Each submission
must contain seven predictions per compound, of which 148 of 203 have
measurements. The four digestion endpoints measure parent signal relative
to time zero in simulated gastric fluid (SGF) and intestinal fluid (SIF).
Three buffer endpoints measure relative purity loss after 24 hours at
nominal pH 1.2, 6.5 and 7.4.

\paragraph{How chemical priors entered the models.}
R0750 aligned two loops and a tail, encoded linker and methylation features,
and included a side-chain amide match for acidic conditions. R0752 used
condition-specific similarity weights, emphasizing closure chemistry for
gastric fluid and tail residues for chemical stability. R0751 compared
kernel and local fits under both whole-compound and grouped analogue
validation. It used linker agreement to reweight neighbors for intestinal
predictions. The development reductions reported by the agents were
40.7\%, 37.3\% and 39.8\%, respectively. The splits used for model choice
differ, so those figures do not define a common leaderboard.
Appendix Table~\ref{tab:mdb-stability} gives the blind errors. Appendix
Figure~\ref{fig:mdb-stability} compares the gains with the pass threshold.

\begin{table}[!ht]
\centering
\caption{\textbf{Blind error on seven BM-045 endpoints.} MAE in percentage
points covers 28 compounds per digestion endpoint and 12 per buffer
endpoint (lower is better). SGF and SIF times are minutes. Buffer
measurements are at 24 hours. \emph{Scale} is the per-endpoint divisor the
verifier applies before aggregating. Each endpoint's normalized error is
$\mathrm{MAE}_j/s_j$; these are averaged within each of three equally weighted
families --- gastric (SGF 60), intestinal (the three SIF endpoints) and
chemical (the three pH endpoints) --- and the family means are averaged in
turn, giving $E = (E_{\text{gastric}} + E_{\text{intestinal}} +
E_{\text{chemical}})/3$. Gain is $1 - E_{\text{agent}}/E_{\text{baseline}}$,
with $E_{\text{baseline}} = 1.2860$ for the condition medians (higher is
better). The dash marks the baseline.}
\label{tab:mdb-stability}
\small
\begin{tabular}{@{}lrrrrrrrr@{}}
\toprule
MAE (points) & SGF 60 & SIF 60 & SIF 120 & SIF 240 & pH 1.2 & pH 6.5 & pH 7.4 & Gain \\
\midrule
Scale $s_j$ & 20.25 & 7.51 & 8.28 & 11.47 & 6.31 & 1.00 & 2.03 & --- \\
Median & 21.11 & 9.23 & 11.71 & 14.68 & 6.60 & 1.64 & 3.72 & --- \\
Trial 1 & 6.75 & 6.81 & 9.09 & 11.34 & 3.12 & 1.48 & 3.17 & 34.87\% \\
Trial 2 & 7.27 & 6.66 & 9.35 & 11.95 & 3.09 & 1.46 & 3.22 & 33.66\% \\
Trial 3 & 6.66 & 6.67 & 9.04 & 12.13 & 3.05 & 1.38 & 3.11 & 35.86\% \\
\bottomrule
\end{tabular}
\end{table}

\begin{figure}[!htbp]
\centering
\includegraphics[width=.84\textwidth]{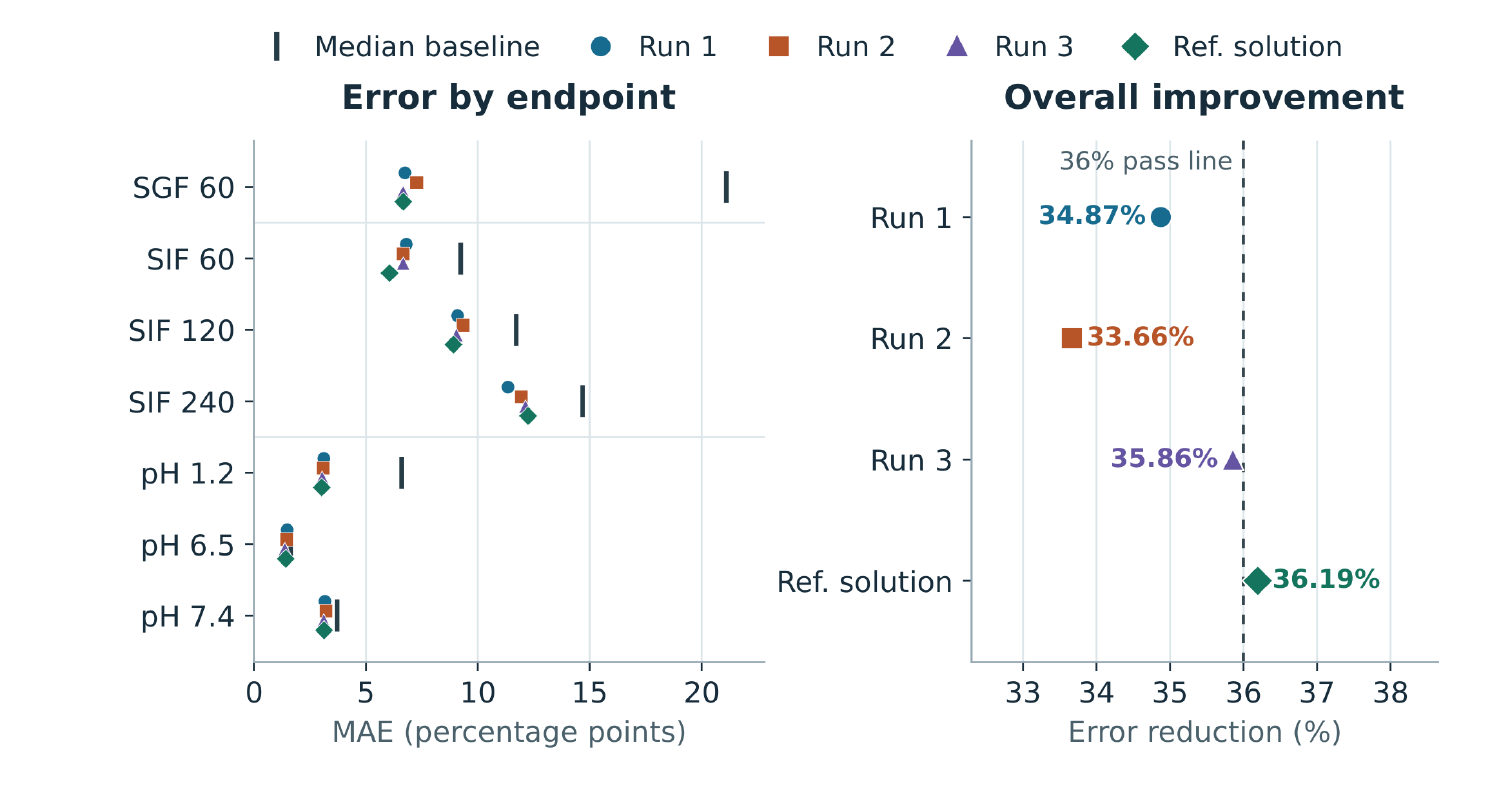}
\caption{\textbf{Blind errors and improvement over condition medians.}
Left, lower MAE per endpoint is better (percentage points, digestion
times in minutes). Right, larger relative reductions are better. Normalized
errors are averaged within the three families and then equally across them;
the scales and the formula are in Table~\ref{tab:mdb-stability}.
The reference solution reaches 36.19\% with the same inputs.}
\label{fig:mdb-stability}
\end{figure}

\paragraph{Interpretation.}
All three met the family limits (baseline normalized error plus 0.10),
yet the best missed the required 36\% reduction by 0.14 percentage points.
Each pH endpoint has only 12 held-out measurements and 20 of 29 compounds
are one monomer edit from a reference. The result supports transfer within
this series. Isolating the value of the priors would require refitting
with and without them under identical splits and selection rules.

\clearpage
\section{Experimental source registry}
\label{app:sources}
Appendix Table~\ref{tab:mdb-sources} lists all 100 tasks.
The ID column omits the BM- prefix. The source code identifies an anchor record.
Repeated codes flag shared provenance, including distinct subsets of a common
archive. The accompanying \texttt{moldiscovery\_sources.csv} includes all
available source codes, dataset locators, secondary shift tags and primary
capabilities. Versions refer to the frozen tasks. P denotes a patent record,
D a deposited dataset, code or database record, and S a study or supplement.
These routes describe what can be consulted subject to source terms. They
confer no redistribution rights. Agent access is limited to the visible
side of each split.

\begingroup\small
\paragraph{Submission formats.}
The four examples below illustrate the different units represented in a
submission. File counts refer to the input inventory. Output sizes describe
the most common recorded format for each task.

\begin{center}
\begin{tabular*}{\linewidth}{@{\extracolsep{\fill}}lrrll@{}}
\toprule
Task & Input files & Records & Submission & Contents\\
\midrule
BM-041 & 4 & 1,770 & \texttt{predictions.csv} & 113 predictions\\
BM-083 & 146 & 104 & \texttt{submission.tar.gz} & 300 files\\
BM-001 & 135 & 3,422 & \texttt{candidates.tsv} & 70,000 sequences\\
BM-088 & 8 & 347 & \texttt{nominations.csv} & 6 nominations\\
\bottomrule
\end{tabular*}
\end{center}

\endgroup
\begin{figure}[!htbp]
  \centering
  \includegraphics[width=\linewidth]{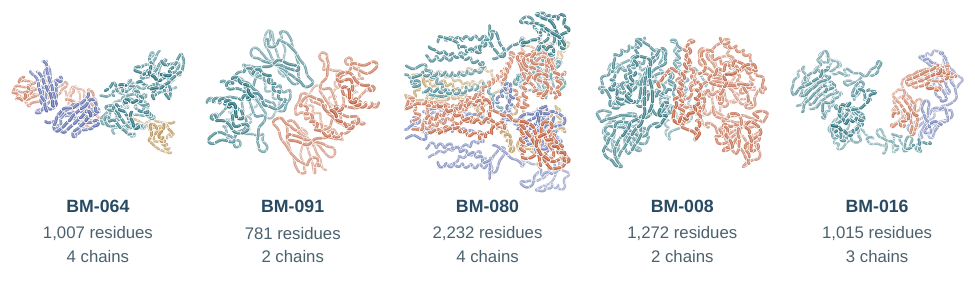}
  \caption{\textbf{Additional input structures.} Five examples from 41 tasks with drawable coordinate records. Each trace shows the supplied $\mathrm{C}_\alpha$ coordinates projected onto the first two principal axes. Colour distinguishes chains and shading indicates depth. Counts refer to the input files.}
  \label{fig:mdb-targets-extra}
\end{figure}
\clearpage
\begin{figure}[p]
  \centering
  \includegraphics[width=\linewidth]{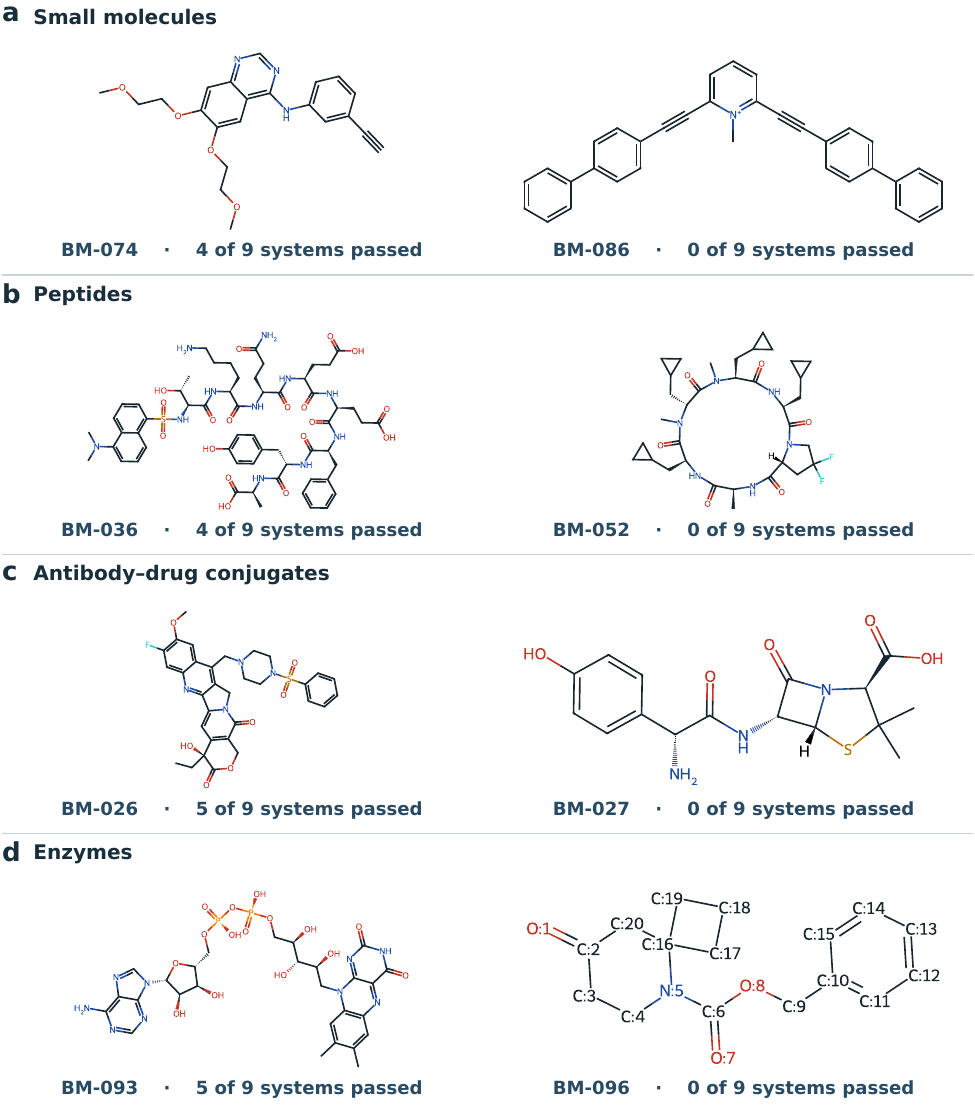}
  \caption{\textbf{Examples of the molecular inputs.} For each area represented, the two tasks have the highest and lowest pass counts among tasks with depicted molecules. Each structure is drawn from a supplied SMILES string. The gallery draws on 35 tasks with depictable molecules. These counts describe rendered examples, while Appendix Figure~\ref{fig:mdb-tasks}b uses file inventory flags. Counts use the nine systems run under the common protocol. Panels show \panel{a}, small molecules, \panel{b}, peptides, \panel{c}, antibody--drug conjugates and \panel{d}, enzymes.}
  \label{fig:mdb-chemistry}
\end{figure}
\clearpage

\par\medskip
\begingroup
\captionsetup{type=table}
\caption{\textbf{Experimental sources, scoring targets and holdouts.}
Each row describes one frozen task. Shared source codes indicate related data.}
\label{tab:mdb-sources}
\endgroup
\smallskip
\begingroup\footnotesize
\setlength{\tabcolsep}{\ifdefined\arxivversion 1.86pt\else 3pt\fi}
\renewcommand{\arraystretch}{1.15}
\begin{tabular}{@{}llp{97pt}p{102pt}p{96pt}p{85pt}l@{}}
\toprule
ID & Version & Source & Assay / readout & Scoring target & Split or holdout & Access \\
\midrule
001 & 0.3.0 & \raggedright D001 Seven antigen panels & \raggedright Binding assays, Positive HCDR3s & \raggedright Best edit similarity & \raggedright Framework to masked loops & PDS \\[5pt]
002 & 1.1.0 & \raggedright D005 AACDB & \raggedright Complex structure, Atom positions & \raggedright Residue contacts & \raggedright Fab inputs to interfaces & DS \\[5pt]
003 & 1.1.2 & \raggedright D001 HER2 Fab v4 & \raggedright SPR, Fab binding & \raggedright Binder status & \raggedright Unseen Fab panel & DS \\[5pt]
004 & 1.1.0 & \raggedright D008 Tite-Seq v2 & \raggedright Display titration, Fitted affinity & \raggedright Clipped pKD & \raggedright Unseen substitutions & DS \\[5pt]
005 & 1.0.0 & \raggedright D008 Tite-Seq v2 & \raggedright Display titration, Affinity, expression & \raggedright Qualified hits and pKD & \raggedright Query pool and blind panel & DS \\[5pt]
006 & 1.2.0 & \raggedright D010 AlphaSeq YM0693 & \raggedright Binding screen, Apparent affinity & \raggedright Paired predictions & \raggedright Singles to combinations & DS \\[5pt]
007 & 2.0.2 & \raggedright D014 TIGIT patent & \raggedright BLI, Ortholog binding & \raggedright Mouse binding & \raggedright Human to mouse & P \\[5pt]
008 & 1.1.1 & \raggedright D016 Toledo Fig. 3 & \raggedright Co-culture imaging, Tumor area & \raggedright Residual area & \raggedright Unlabelled constructs & PS \\[5pt]
009 & 4.0.0 & \raggedright D019 c-MET and OVA & \raggedright Sort and retest, Clone binding & \raggedright Pair preferences & \raggedright Sorts to clone panel & DS \\[5pt]
010 & 1.0.1 & \raggedright D021 VHH panels & \raggedright Binding assays, Retained binding & \raggedright Scaffold and rescue & \raggedright Masked humanizations & PS \\[5pt]
011 & 1.1.0 & \raggedright D025 CODV-Ig Tables 7--8 & \raggedright SEC and SPR, Yield, aggregates, KD & \raggedright Joint qualification & \raggedright New linker pairs & PS \\[5pt]
012 & 1.0.2 & \raggedright D027 Graft panels & \raggedright Binding assays, Functional grafts & \raggedright Paired chain rescue & \raggedright Parental to grafted & PS \\[5pt]
013 & 1.1.0 & \raggedright D034 Jurkat Fig. 5A & \raggedright Reporter assay, STAT5 signal & \raggedright Activity change & \raggedright New formats & S \\[5pt]
014 & 1.0.2 & \raggedright D036 IgG Dataset S8 & \raggedright CHO and OVA screen, Reagent binding & \raggedright Risk probabilities & \raggedright Held-out IgGs & DS \\[5pt]
015 & 1.0.1 & \raggedright D039 NanoMelt SD1 & \raggedright nanoDSF, Transition temperature & \raggedright Apparent Tm & \raggedright Unseen VHHs & S \\[5pt]
016 & 1.0.3 & \raggedright D040 HER2 stress mmc5 & \raggedright Stress and SPR, Deamidation, binding & \raggedright Joint forecast & \raggedright New stress settings & S \\[5pt]
017 & 1.2.0 & \raggedright D004 POISK v1.1 P01 & \raggedright Binding records, Positive pairs & \raggedright Positive vs mismatched & \raggedright Unseen antigens & D \\[5pt]
018 & 1.3.1 & \raggedright D042 IgG1 Fc Fig. 41 & \raggedright AlphaScreen, Relative affinity & \raggedright Receptor profile & \raggedright Held-out constructs & P \\[5pt]
019 & 1.0.1 & \raggedright D043 Fab pairing Table 2 & \raggedright Process assays, Pairing, recovery & \raggedright Joint prediction & \raggedright New designs & S \\[5pt]
020 & 0.2.5 & \raggedright D044 Geometry panels & \raggedright Dual-target assays, Construct response & \raggedright Panel predictions & \raggedright New geometries & PS \\[5pt]
\bottomrule\end{tabular}\endgroup\par
\clearpage\noindent\textbf{Appendix Table~\ref{tab:mdb-sources} (continued)}\par
\smallskip
\begingroup\footnotesize
\setlength{\tabcolsep}{\ifdefined\arxivversion 1.86pt\else 3pt\fi}
\renewcommand{\arraystretch}{1.15}
\begin{tabular}{@{}llp{97pt}p{102pt}p{96pt}p{85pt}l@{}}
\toprule
ID & Version & Source & Assay / readout & Scoring target & Split or holdout & Access \\
\midrule
021 & 1.0.0 & \raggedright D047 GDPa1 v1.4 & \raggedright Harvest assay, Supernatant titer & \raggedright IgG concentration & \raggedright Sequence clusters & S \\[5pt]
022 & 1.2.2 & \raggedright D051 IgG1 Data S1 & \raggedright HIC, Retention time & \raggedright Minutes & \raggedright Held-out IgGs & S \\[5pt]
023 & 1.0.0 & \raggedright D053 Design screens & \raggedright Binding tests, Observed binding & \raggedright Panel classification & \raggedright Shortlisted designs & DS \\[5pt]
024 & 1.1.0 & \raggedright D004 POISK v1.1 P02 & \raggedright Epitope mapping, Tested residues & \raggedright Functional rank & \raggedright Different antibodies & D \\[5pt]
025 & 1.2.0 & \raggedright D056 Probe Table S3 & \raggedright FRET, Cleavage & \raggedright Stability and release & \raggedright Whole probes & S \\[5pt]
026 & 1.2.0 & \raggedright D058 ZD06519 Table S1 & \raggedright Cell response, IC50 & \raggedright Cell-line pIC50 & \raggedright Held-out compounds & S \\[5pt]
027 & 1.0.0 & \raggedright D060 Membrane Table 2 & \raggedright PAMPA, Permeability & \raggedright Paired prediction & \raggedright Donor pH holdout & S \\[5pt]
028 & 1.0.0 & \raggedright D061 Plasma Table S1 & \raggedright ELISA, Relative signal & \raggedright 48-hour response & \raggedright Sites across cohorts & DS \\[5pt]
029 & 1.0.0 & \raggedright D063 ADC Tables 2--3 & \raggedright HIC, Retention & \raggedright Linker prediction & \raggedright Unseen linkers & S \\[5pt]
030 & 1.2.0 & \raggedright D065 HER2 Fig. 5a & \raggedright Cell imaging, Intracellular signal & \raggedright Relative signal & \raggedright New cell background & S \\[5pt]
031 & 1.1.1 & \raggedright D067 CD228 Table S2 & \raggedright Viability, IC50 and bounds & \raggedright Censored potency & \raggedright Cell--ADC pairs & DS \\[5pt]
032 & 1.0.0 & \raggedright D069 Sensitivity S1--S8 & \raggedright Cell response, Paired potency & \raggedright Resistance shift & \raggedright Held-out pairs & S \\[5pt]
033 & 1.1.0 & \raggedright D073 SolPepBench & \raggedright Solubility tests, Water, DMSO calls & \raggedright Paired classification & \raggedright Unseen sequences & D \\[5pt]
034 & 2.0.0 & \raggedright D075 PEP2D and DSSP & \raggedright Structure assignment, Coordinates & \raggedright Secondary states & \raggedright Sequence to states & DS \\[5pt]
035 & 1.0.6 & \raggedright D078 Cyclic PDB panel & \raggedright Solution NMR, Coordinates & \raggedright Backbone geometry & \raggedright Blind structures & S \\[5pt]
036 & 1.2.0 & \raggedright D080 PixelDB & \raggedright Complex structure, Atomic coordinates & \raggedright Residue contacts & \raggedright Hidden interfaces & DS \\[5pt]
037 & 1.0.3 & \raggedright D082 Glucagon Table 1 & \raggedright Receptor, CD, solution, Activity, helicity, solubility & \raggedright Joint nomination & \raggedright Stereo analogues & DS \\[5pt]
038 & 3.1.0 & \raggedright D083 DLG PDZ2 panel & \raggedright Binding equilibria, Peptide affinity & \raggedright pKd and selectivity & \raggedright Query peptide pairs & S \\[5pt]
039 & 1.0.5 & \raggedright D085 PeptideModels & \raggedright cAMP, Paired EC50 & \raggedright Dual agonist shortlist & \raggedright Held-out analogues & DS \\[5pt]
040 & 1.1.0 & \raggedright D087 Cdc42 Table 1 & \raggedright Competition, WASP displacement & \raggedright Affinity change & \raggedright New analogues & S \\[5pt]
\bottomrule\end{tabular}\endgroup\par
\clearpage\noindent\textbf{Appendix Table~\ref{tab:mdb-sources} (continued)}\par
\smallskip
\begingroup\footnotesize
\setlength{\tabcolsep}{\ifdefined\arxivversion 1.86pt\else 3pt\fi}
\renewcommand{\arraystretch}{1.15}
\begin{tabular}{@{}llp{97pt}p{102pt}p{96pt}p{85pt}l@{}}
\toprule
ID & Version & Source & Assay / readout & Scoring target & Split or holdout & Access \\
\midrule
041 & 2.0.1 & \raggedright D089 CycPeptMPDB & \raggedright PAMPA, Permeability & \raggedright Log value and rank & \raggedright New assay panels & DS \\[5pt]
042 & 1.0.4 & \raggedright D098 S-BSST33 & \raggedright Proteolysis, Intact peptide & \raggedright Later fraction & \raggedright Early to late time & DS \\[5pt]
043 & 1.0.0 & \raggedright D100 HLP windows & \raggedright Digestion, Half-life & \raggedright Gap estimates & \raggedright Masked windows & S \\[5pt]
044 & 1.0.1 & \raggedright D104 Bac2A panel & \raggedright Activity screen, Relative activity & \raggedright Variant order & \raggedright Substitution gaps & S \\[5pt]
045 & 1.0.4 & \raggedright D105 IL-23R Tables 8--9 & \raggedright Digestion, pH, Signal, purity loss & \raggedright Normalized errors & \raggedright Whole molecules & P \\[5pt]
046 & 1.0.2 & \raggedright D107 Peptide Table S1 & \raggedright Partitioning, LogD & \raggedright pH 7 regression & \raggedright Unseen peptides & S \\[5pt]
047 & 1.0.5 & \raggedright D112 3-SCP panel & \raggedright Plasma dialysis, Bound fraction & \raggedright Percent bound & \raggedright Blind cyclic series & S \\[5pt]
048 & 1.1.0 & \raggedright D114 Pentapeptide Table 1 & \raggedright Deamidation, Decay half-life & \raggedright Log value and order & \raggedright Sequence holdout & S \\[5pt]
049 & 1.1.0 & \raggedright D116 DBAASP v4.0.1 & \raggedright Growth inhibition, MIC & \raggedright Panel estimates & \raggedright Study groups & DS \\[5pt]
050 & 1.0.1 & \raggedright D118 Rat peptide series & \raggedright Oral and IV PK, Bioavailability & \raggedright Absolute fraction & \raggedright New series & S \\[5pt]
051 & 1.4.0 & \raggedright D123 Adult IV records & \raggedright Human PK, Half-life, clearance & \raggedright Paired PK & \raggedright Drug groups & D \\[5pt]
052 & 1.1.0 & \raggedright D121 Hexapeptide panel & \raggedright MDCK and solution, Flux, solubility & \raggedright Joint nomination & \raggedright Parent to derivatives & S \\[5pt]
053 & 1.0.0 & \raggedright D129 Dual-solvent panel & \raggedright NMR, Amide geometry & \raggedright State and switch & \raggedright Paired solvents & S \\[5pt]
054 & 1.0.0 & \raggedright D134 NTSR1 Table 1 & \raggedright Thermal assay, Stability & \raggedright Follow-up order & \raggedright Unseen sites & DS \\[5pt]
055 & 1.0.0 & \raggedright D137 GRB2 Library 3 & \raggedright Paired PCA, Abundance, binding & \raggedright Hits and hypervolume & \raggedright Batch replay & S \\[5pt]
056 & 1.0.6 & \raggedright D139 hGH Table 1 & \raggedright SPR, Site-1 kinetics & \raggedright Binding predictions & \raggedright Unseen positions & S \\[5pt]
057 & 1.0.5 & \raggedright D141 TF-1 Table 1 & \raggedright Proliferation, Dose response & \raggedright EC50 and maximum & \raggedright Independent constructs & S \\[5pt]
058 & 1.1.0 & \raggedright D144 IL-2 Table S2 & \raggedright pSTAT5 flow, Subset EC50 & \raggedright Ratios and shortlist & \raggedright Unseen constructs & S \\[5pt]
059 & 1.0.3 & \raggedright D146 IL-2 Fc Table 8 & \raggedright Purification, Final yield & \raggedright Construct output & \raggedright New combinations & P \\[5pt]
060 & 1.0.4 & \raggedright D147 FGF10 Table S4 & \raggedright Circular dichroism, Thermal transition & \raggedright Midpoint & \raggedright Unseen sites & S \\[5pt]
\bottomrule\end{tabular}\endgroup\par
\clearpage\noindent\textbf{Appendix Table~\ref{tab:mdb-sources} (continued)}\par
\smallskip
\begingroup\footnotesize
\setlength{\tabcolsep}{\ifdefined\arxivversion 1.86pt\else 3pt\fi}
\renewcommand{\arraystretch}{1.15}
\begin{tabular}{@{}llp{97pt}p{102pt}p{96pt}p{85pt}l@{}}
\toprule
ID & Version & Source & Assay / readout & Scoring target & Split or holdout & Access \\
\midrule
061 & 1.0.1 & \raggedright D137 GRB2 Library 3 & \raggedright Paired PCA, Abundance, binding & \raggedright Joint fitness & \raggedright Low to higher order & S \\[5pt]
062 & 1.0.7 & \raggedright D148 FGF21 Fig. 2A & \raggedright Plasma stability, Intact protein & \raggedright Fraction and change & \raggedright Plasma conditions & S \\[5pt]
063 & 1.1.1 & \raggedright D150 Cytokine IV studies & \raggedright Animal PK, Concentration, AUC & \raggedright Exposure and order & \raggedright Blind constructs & S \\[5pt]
064 & 1.0.2 & \raggedright D152 CD4 Fig. 5A & \raggedright Proliferation, Stimulation & \raggedright Normalized index & \raggedright Unseen donors & S \\[5pt]
065 & 1.1.3 & \raggedright D153 Domain G0 & \raggedright Folding assay, Stability & \raggedright Substitution effects & \raggedright New domain families & DS \\[5pt]
066 & 1.0.6 & \raggedright D153 Domain double scan & \raggedright Folding assay, Double-mutant stability & \raggedright Nonadditive effects & \raggedright Replay and blind pairs & DS \\[5pt]
067 & 1.0.0 & \raggedright D135 MPTherm-pred & \raggedright Thermal assay, Apparent Tm shift & \raggedright Stability change & \raggedright Receptor families & DS \\[5pt]
068 & 1.2.0 & \raggedright D155 CACHE challenge 1 & \raggedright SPR and DLS, Response, fit, scatter & \raggedright Rank and nomination & \raggedright Lead to analogues & DS \\[5pt]
069 & 1.2.4 & \raggedright D157 MET and SYK series & \raggedright Kinase assay, IC50 & \raggedright Edit effects & \raggedright Unseen local edits & S \\[5pt]
070 & 1.0.0 & \raggedright D160 Solids Table A.1 & \raggedright Shake flask, Solubility & \raggedright Equilibrium estimate & \raggedright Alkaline pH holdout & S \\[5pt]
071 & 1.0.3 & \raggedright D163 81-2406 Tables 8--10 & \raggedright Partitioning, Neutral logP & \raggedright Window membership & \raggedright Blind compounds & S \\[5pt]
072 & 1.0.4 & \raggedright D164 Aqueous pKa panel & \raggedright Titration, Macro pKa & \raggedright Acidity estimate & \raggedright Chemical series & S \\[5pt]
073 & 1.0.1 & \raggedright D166 Flavonoid Table 3 & \raggedright Caco-2, Apparent flux & \raggedright Permeability & \raggedright Blind panel & S \\[5pt]
074 & 1.0.5 & \raggedright D167 MDCK Table S2 & \raggedright Transport assays, Efflux ratios & \raggedright Paired forecasts & \raggedright Held-out compounds & S \\[5pt]
075 & 1.3.1 & \raggedright D168 Rat dosing cohorts & \raggedright Oral and IV PK, Bioavailability & \raggedright Fraction and rank & \raggedright Independent groups & S \\[5pt]
076 & 3.0.1 & \raggedright D172 DruMAP v1.5 & \raggedright Plasma dialysis, Unbound fraction & \raggedright Fraction estimate & \raggedright Independent assay & DS \\[5pt]
077 & 1.0.5 & \raggedright D175 AID 1159396 & \raggedright Hepatocyte assay, Intrinsic clearance & \raggedright Bound error and order & \raggedright Chemical groups & D \\[5pt]
078 & 1.0.2 & \raggedright D177 CYP challenge & \raggedright Inhibition assays, IC50, timed effects & \raggedright Potency and liability & \raggedright New series & D \\[5pt]
079 & 1.2.2 & \raggedright D179 Excretion Table I & \raggedright IV mass balance, Urine, clearance & \raggedright Unchanged fraction & \raggedright Animal to human & S \\[5pt]
080 & 2.1.0 & \raggedright D180 hERG Table S6 & \raggedright Voltage clamp, Corrected IC50 & \raggedright Retest priority & \raggedright Laboratory panels & DS \\[5pt]
\bottomrule\end{tabular}\endgroup\par
\clearpage\noindent\textbf{Appendix Table~\ref{tab:mdb-sources} (continued)}\par
\smallskip
\begingroup\footnotesize
\setlength{\tabcolsep}{\ifdefined\arxivversion 1.86pt\else 3pt\fi}
\renewcommand{\arraystretch}{1.15}
\begin{tabular}{@{}llp{97pt}p{102pt}p{96pt}p{85pt}l@{}}
\toprule
ID & Version & Source & Assay / readout & Scoring target & Split or holdout & Access \\
\midrule
081 & 1.0.3 & \raggedright D182 AID 720634 & \raggedright HepG2 ATP, Viability change & \raggedright Signed response & \raggedright Blind compounds & DS \\[5pt]
082 & 1.3.1 & \raggedright D184 Ames Feb. 2026 & \raggedright Reverse mutation, Trial calls & \raggedright Retest selection & \raggedright Blind assays & D \\[5pt]
083 & 2.1.0 & \raggedright D186 D3R GC2 FXR & \raggedright X-ray diffraction, Complex coordinates & \raggedright First-pose RMSD & \raggedright Hidden cocrystals & DS \\[5pt]
084 & 2.0.2 & \raggedright D190 CDK9 series & \raggedright Kinase assays, Paired potencies & \raggedright Selective shortlist & \raggedright New analogues & DS \\[5pt]
085 & 1.2.3 & \raggedright D193 LogD screen FULL & \raggedright Partition and solution, LogD, solubility & \raggedright Joint hits and Brier gain & \raggedright Replay, blind scaffolds & D \\[5pt]
086 & 1.0.2 & \raggedright D196 hERG series & \raggedright Binding kinetics, Affinity, off-rate & \raggedright Dissociation estimate & \raggedright New ligand series & DS \\[5pt]
087 & 1.2.0 & \raggedright D198 Oral plasma records & \raggedright Human metabolism, Plasma metabolites & \raggedright Atom priorities & \raggedright Hidden transformations & S \\[5pt]
088 & 1.0.3 & \raggedright D200 VCaP panel & \raggedright AR degradation, Dmax & \raggedright High-response shortlist & \raggedright Blind compounds & S \\[5pt]
089 & 1.2.0 & \raggedright D202 Melting-point archive & \raggedright Thermal assay, Melting point & \raggedright Temperature & \raggedright New families & DS \\[5pt]
090 & 1.0.0 & \raggedright D206 AvPAL screen & \raggedright Growth selection, Enrichment & \raggedright Qualifying sites & \raggedright Batch replay & S \\[5pt]
091 & 1.0.1 & \raggedright D208 GLA Table S1 & \raggedright Lysate activity, Residual activity & \raggedright Untreated activity & \raggedright Unseen positions & S \\[5pt]
092 & 1.0.0 & \raggedright D210 McbA reactions & \raggedright Amidation, Reaction activity & \raggedright Variant ranking & \raggedright New substrates & DS \\[5pt]
093 & 1.1.7 & \raggedright D213 DAOx scan & \raggedright Display assay, Relative expression & \raggedright Expression score & \raggedright Buried sites & DS \\[5pt]
094 & 1.0.0 & \raggedright D210 McbA Fig. S7 & \raggedright Amidation, Double-mutant activity & \raggedright Nonadditive residual & \raggedright Singles to doubles & DS \\[5pt]
095 & 1.0.0 & \raggedright D210 McbA reactions & \raggedright Amidation, Reaction activity & \raggedright Missing readouts & \raggedright Partial reaction panels & DS \\[5pt]
096 & 1.4.0 & \raggedright D215 Transaminase panel & \raggedright Conversion assay, Endpoint conversion & \raggedright Select or hold & \raggedright New substrates & DS \\[5pt]
097 & 1.0.0 & \raggedright D210 McbA reactions & \raggedright Amidation, Paired activities & \raggedright Constrained selection & \raggedright Blind candidate pool & DS \\[5pt]
098 & 2.2.0 & \raggedright D217 TrpB landscape & \raggedright Fitness screen, Observed fitness & \raggedright Combination score & \raggedright Low to higher order & DS \\[5pt]
099 & 1.4.2 & \raggedright D213 DAOx scan & \raggedright EP-Seq, Display, activity & \raggedright Hits and joint AP & \raggedright Replay, blind sites & DS \\[5pt]
100 & 1.0.0 & \raggedright D219 GLAv09 Table 12-1 & \raggedright Activity and cell assays, Four ordinal grades & \raggedright Joint hits and shortlist & \raggedright Batch replay & P \\[5pt]
\bottomrule\end{tabular}\endgroup\par
\paragraph{Reading the index.}
BM-004 and BM-005 reuse Tite-Seq, BM-055 and BM-061 share the GRB2
library, BM-092, 094, 095 and 097 draw from the same reaction collection,
and BM-093 and BM-099 share a DAOx scan. These tasks are correlated.
BM-017 includes constructed mismatches whose binding is unknown.
BM-024 leaves untested residues unknown. BM-033 has limited reporting of
batch and labelling procedures. BM-041 uses the frozen compilation where
one primary supplement was unavailable. BM-077 has two database accessions
for one assay. BM-098 excludes imputed fitness from scoring.

\end{document}